\documentclass[11pt]{article}
\usepackage[a4paper,margin=1in]{geometry}
\usepackage[T1]{fontenc}
\usepackage{lmodern}
\usepackage{amsmath,amssymb,amsthm,mathtools}
\usepackage{comment}
\usepackage{booktabs}
\usepackage{graphicx}
\usepackage{subcaption}
\usepackage{mathrsfs}
\usepackage{enumitem}
\usepackage{xcolor}
\usepackage[colorlinks=true,linkcolor=blue,citecolor=blue,urlcolor=blue]{hyperref}
\newtheorem{theorem}{Theorem}[section]
\newtheorem{proposition}[theorem]{Proposition}
\newtheorem{corollary}[theorem]{Corollary}
\newtheorem{lemma}[theorem]{Lemma}
\theoremstyle{definition}
\newtheorem{assumption}[theorem]{Assumption}
\newtheorem{remark}[theorem]{Remark}
\newcommand{\R}{\mathbb R}
\newcommand{\E}{\mathbb E}
\newcommand{\Pp}{\mathbb P}
\newcommand{\Law}{\mathcal L}
\newcommand{\Lip}{\operatorname{Lip}}
\newcommand{\diam}{\operatorname{diam}}
\newcommand{\dist}{\operatorname{dist}}
\newcommand{\osc}{\operatorname{osc}}
\newcommand{\KL}{\operatorname{KL}}
\newcommand{\TV}{\operatorname{TV}}
\newcommand{\dd}{\,\mathrm d}
\newcommand{\1}{\mathbf 1}
\DeclareMathOperator{\Var}{Var}

\title{Projected Stochastic Gradient Langevin Dynamics for Constrained Sampling on Non-convex Domains}
\author{Bingye Ni\thanks{FinTech Thrust, Hong Kong University of Science and Technology (Guangzhou), Guangzhou, Guangdong, People's Republic of China; \texttt{bni151@connect.hkust-gz.edu.cn}}
\and
Xiaoyu Wang\thanks{FinTech Thrust, Hong Kong University of Science and Technology (Guangzhou), Guangzhou, Guangdong, People's Republic of China; \texttt{xiaoyuwang@hkust-gz.edu.cn}}
  \and
  Yingli Wang\thanks{School of Mathematical Science, Fudan University, Shanghai, People's Republic of China; \texttt{yingliwang@fudan.edu.cn}}
  \and
  Lingjiong Zhu\thanks{Department of Mathematics, Florida State University, Tallahassee, Florida, United States of America; \texttt{zhu@math.fsu.edu}}}
\date{\today}
\begin{document}
\maketitle

\begin{abstract}
We study theoretical convergence guarantees for 
projected stochastic gradient Langevin dynamics (P-SGLD) 
for constrained sampling from target distributions
on bounded, connected smooth domains, allowing both the constraint domain and
the potential function to be non-convex. We establish exponential contraction estimates
for the reflected Langevin dynamics. These estimates yield quantitative convergence
guarantees for the last iterate of the projected algorithm with unbiased
stochastic gradients and bounded gradient errors. Our analysis combines
geometric control of projection errors with the regularization and mixing
properties of the reflected Langevin dynamics. We also prove that the projected
algorithm has a unique invariant distribution and quantify its discrepancy
from the target. Finally, we provide iteration and gradient evaluation bounds
for achieving a prescribed sampling accuracy.
Under additional conditions, we spell out the explicit dependence
on the dimension.
We conduct numerical experiments for constrained Bayesian linear regression,
constrained Bayesian logistic regression and constrained Bayesian deep learning using real data
to show the efficiency of P-SGLD for non-convex constrained domains.
\end{abstract}

\section{Introduction}\label{sec:introduction}

Sampling is fundamental in many machine learning problems that seek to generate random variables whose distribution approximates a
target distribution: 
\begin{equation}\label{eqn:unconstrained:target}
\pi(\mathrm dx)\propto e^{-\beta U(x)}\mathrm{d}x,\qquad x\in\mathbb{R}^{d},
\end{equation}
where $U:\R^d\to\R$ is the potential function and $\beta>0$ is a scaling parameter often known
as the inverse temperature parameter.
Such problems arise naturally machine learning
such as Bayesian learning (inference) problems, including Bayesian linear and Bayesian logistic
regression \cite{hoff2009first}, Bayesian deep learning
\cite{wang2016towards,polson2017}, and Bayesian principal component analysis
\cite{dubey2016variance}. 
In Bayesian learning this target is a
posterior distribution, and its normalizing constant is typically unavailable.
Langevin algorithms and their variants are popular
methods for sampling \cite{ma2015complete,teh2016consistency}.
The most classical Langevin algorithm is based on a discretization scheme
of the overdamped Langevin diffusion \cite{dalalyan2017}:
\[
 \mathrm dX_t=-\nabla U(X_t)\dd t+\sqrt{2/\beta}\,\mathrm dW_t,
\]
where $W_t$ is a standard $d$-dimensional Brownian motion. 
Under mild conditions, it has the unique invariant distribution
given by the target distribution \eqref{eqn:unconstrained:target}. Its Euler-Maruyama discretization, often called
the \textit{unadjusted Langevin algorithm} (ULA), uses the gradient of $U$ and independent
Gaussian perturbations. Quantitative analyses connect its step size and number
of iterations to sampling accuracy; see, for example,
\cite{roberts1996,dalalyan2017}. Stochastic gradient Langevin dynamics (SGLD) replaces
the full gradient by an estimate obtained from a random batch of observations
\cite{welling2011,raginsky2017}.

There has been a growing interest in studying constrained sampling problems
in machine learning, such as constrained Bayesian learning problems \cite{gurbuzbalaban2024,du2025,wang2026}
and latent Dirichlet allocation \cite{blei2003,patterson-teh}.
Constraints lead to a target supported on the closure $K:=\overline D$ of a
domain $D\subset\R^d$:
\begin{equation}\label{eq:target}
 \pi(\mathrm dx)=Z^{-1}e^{-\beta U(x)}\1_D(x)\,\mathrm dx,
 \qquad Z=\int_D e^{-\beta U(x)}\dd x.
\end{equation}
The
reflected Langevin dynamics (RLD) \cite{bubeck2015,bubeck2018} satisfies
\begin{equation}\label{eq:rsde}
 Y_t=Y_0-\int_0^t\nabla U(Y_s)\dd s
       +\sqrt{2/\beta}\,W_t-\int_0^t n(Y_s)\dd\ell_s,
 \qquad
 \int_0^t\1_D(Y_s)\dd\ell_s=0,
\end{equation}
where $n$ is the
outward unit normal and $\ell_t$ is the boundary regulator such that
normal reflection confines the continuous dynamics to $K$.
The regulator is continuous and nondecreasing, with $\ell_0=0$.
The initial state is independent of the Brownian motion. Existence and uniqueness for
reflected stochastic differential equations on non-convex smooth domains belong
to the theory developed by Lions and Sznitman~\cite{lions1984}; a recent formulation covering
\eqref{eq:rsde} appears in Hinds et al.~\cite[Theorem~3.1]{hinds2025}.

A natural implementable approximation projects each Euler proposal back onto
$K$. Bubeck et al.~\cite{bubeck2015,bubeck2018} analyzed \textit{projected Langevin Monte Carlo} (PLMC) for
convex domains and convex potentials that is based on a discretization of \eqref{eq:rsde}. Lamperski~\cite[Theorem~1]{lamperski2021}
established last-iterate 1-Wasserstein ($\mathcal W_1$) guarantees for \textit{projected stochastic gradient Langevin dynamics} (P-SGLD)
that allows stochastic gradients and non-convex
potentials on compact convex sets. Zheng and Lamperski~\cite{zheng2022} treat
$L$-mixing data and polyhedral constraints. Convexity of the constraint set provides
both a nonexpansive projection and a favorable sign for the boundary terms in
coupling estimates. These properties change on non-convex domains.

Proximal and penalty Langevin methods approximate the constrained target by distributions
on the ambient space. Brosse et al.~\cite{brosse2017} analyze a Moreau--Yosida
regularization of the constraint indicator for log-concave targets on convex
bodies. 
Salim and Richt\'{a}rik \cite{SR2020} 
study the proximal stochastic gradient Langevin algorithm from a primal dual perspective.
G{\"u}rb{\"u}zbalaban et al.~\cite{gurbuzbalaban2024} study penalized
overdamped and underdamped Langevin algorithms on convex constraint sets,
allowing non-convex potentials and stochastic gradients.
Tu et al. \cite{RALD} study the reflected anchored Langevin algorithms for constrained sampling 
when the potential function can be non-differentiable.
Islam and Zhu \cite{2026IslamZhu} study the proximal stochastic gradient Langevin dynamics
for constrained sampling 
in the decentralized setting.

Mirror Langevin methods incorporate the constraint geometry through a mirror map.
Hsieh et al.~\cite{hsieh2018} develop mirrored Langevin dynamics and
stochastic-gradient variants. Ahn and Chewi~\cite{ahn2021} analyze a
mirror-Langevin discretization using relative convexity, relative smoothness,
and self-concordance.
Li et al.~\cite{li2022} establish vanishing step size bias for the Euler
mirror-Langevin scheme under relative smoothness, relative strong convexity,
and a modified self-concordance condition.

It is known in the literature that breaking reversibility can accelerate the convergence of Langevin methods \cite{GGZ2} which inspired
the studies of nonreversible Langevin methods in constrained sampling \cite{du2025,wang2026}.
Du et al.~\cite{du2025} introduce skew-reflected nonreversible Langevin dynamics
on compact convex domains, establishing convergence bounds in total variation
and $\mathcal W_1$ for the diffusion and $\mathcal W_1$ guarantees for its
discretization. Wang et al.~\cite{wang2026} study the empirical measures of
nonreversible reflected Langevin dynamics on compact connected smooth domains.
For a divergence-free skew-symmetric matrix field $J$ satisfying $J(x)n(x)=0$
on the boundary, they establish a large deviation principle, compare its rate
function with that of the reversible diffusion, and quantify the reduction in
asymptotic variance for time averages.

Reflected replica exchange and landing Langevin dynamics also address non-convex
constraints. Zheng et al.~\cite{zheng2024} analyze convergence of reflected
replica exchange dynamics on bounded non-convex domains in $\chi^2$ divergence
and 2-Wasserstein distance ($\mathcal W_2$); their $\mathcal W_1$ discretization estimate assumes a
convex domain. Jeon et al.~\cite{jeon2025} develop overdamped Langevin
dynamics with a landing correction for nonlinear equality and inequality
constraints. Under regularity assumptions and a log-Sobolev inequality, they prove
exponential convergence of the continuous dynamics in $\mathcal W_2$.

Smooth non-convex constraints have also been studied using discretizations that
reflect an overshoot across the boundary. Sato et al.~\cite{sato2025} use the map
$R_K=2\mathcal P_K-I$, bounded Rademacher perturbations, and a Neumann Poisson equation
to control optimization and time-averaged objective errors. Weak approximation
of reflected diffusions and their ergodic limits is developed more broadly by
Bossy et al.~\cite{bossy2004} and Leimkuhler et al.~\cite{leimkuhler2023}. 

However, to the best of our knowledge, none of these papers provides
finite-time non-asymptotic convergence guarantees for a constrained 
(discrete-time) Langevin algorithm to the target distribution when the constrained domain 
can be non-convex.
Non-convex constraint domains arise naturally in Bayesian learning
when prior knowledge or structural requirements restrict the
admissible parameter space. An important example is sparse or
approximately sparse learning, where only a small subset of
regression coefficients or neural-network weights is expected
to have substantial magnitude. Such structure can be imposed
through the non-convex $\ell_p$-ball
\begin{equation}
  D_{p,R}=\left\{x\in\mathbb{R}^d:
  \sum_{j=1}^d |x_j|^p<R^p\right\},
  \qquad 0<p<1,
\end{equation}
which provides a classical model for approximate sparsity
\cite{raskutti2011}.
Such sparsity principle underlies a wide range of
machine-learning applications, where it can be incorporated
through hard constraints, sparsity-promoting regularization,
or Bayesian shrinkage priors \cite{yukawa2016,polson2014}.

For example, Efron et al.~\cite{efron2004} illustrated
sparse variable selection using clinical predictors of
diabetes progression.
 From a Bayesian perspective,
Polson et al.~\cite{polson2014} developed Bayesian bridge
regression with sparsity-inducing priors and MCMC methods
for posterior inference on regression coefficients.
In biomedical classification, Liu et al.~\cite{liu2007}
employed non-convex $\ell_p$ regularization to identify
biomarkers from methylation and microarray data.
In deep learning, Tang et al.~\cite{tang2023} used
$\ell_{1/2}$ regularization to sparsify both network
connections and neurons, reducing computational and storage
costs in image classification tasks.
Related $\ell_p$-based sparsity methods also arise in
compressed sensing, motivated by applications such as
MRI and CT reconstruction \cite{chartrand2008}.
Although these studies employ different mechanisms for
promoting sparsity, imposing an $\ell_p$-ball as a hard
prior support leads directly to a posterior distribution
on a non-convex domain, as considered in this paper.

Beyond sparsity, non-convex domains can also arise from
prior knowledge about parameter configurations or physical
feasibility. 
In Bayesian Gaussian mixture models, repulsive priors
discourage redundant components with nearby centers
\cite{petralia2012}. Related hard-core separation
constraints, which exclude configurations with pairwise
distances below a prescribed threshold, have been used
in Bayesian spatial models to identify distinct regions
of brain activation \cite{lee2017}.
Non-convex geometric constraints also arise in statistical
physics, where hard-sphere Gibbs models prohibit overlapping
particles \cite{friedrich2025}, and in spatial inference,
where anatomical boundaries or environmental obstacles
restrict the possible locations of medical markers or robots
\cite{bayesianLocalization2013,mapLocalization2026}.
Beyond spatial constraints, stationarity requirements in
Bayesian vector autoregressive models restrict coefficient
matrices to generally non-convex stability regions
\cite{heaps2023}.
These applications illustrate the importance of sampling
from posterior distributions with non-convex supports for
uncertainty quantification and predictive inference.

In this paper, we aim to fill in the gap of constrained Langevin sampling for possibly non-convex domains 
by providing
for the first time the non-asymptotic theoretical convergence guarantees
in the Euclidean $2$-Wasserstein distance $\mathcal W_2$
for projected stochastic gradient Langevin dynamics (P-SGLD)
when the constrained domain 
can be non-convex. 
First introduced in \cite{lamperski2021}, 
P-SGLD is based on the discretization of
the reflected Langevin dynamics \eqref{eq:rsde}
with stochastic gradients.
We obtain iteration and gradient complexities
with explicit dependence on the sampling accuracy level
and the dimension.
The algorithm studied in this paper keeps
the nearest-point projection and Gaussian perturbations. 
We use the geometric and oracle assumptions stated below. 
We first obtain a weak
approximation uniform over Lipschitz functions, and then use it within a
$\mathcal W_2$ contraction argument. We use
the small-time Neumann regularization estimate in
Sato et al.~\cite[Lemma~12(i)]{sato2025}, and prove the additional estimates needed for this
class of test functions and for stochastic gradients.

\paragraph{Our Contribution}
The main contributions of this paper are summarized as follows.

\begin{enumerate}[leftmargin=*]

\item \textbf{Non-asymptotic sampling guarantees on non-convex domains.}
We establish finite-time, last-iterate convergence guarantees in the
$2$-Wasserstein distance for projected stochastic gradient Langevin
dynamics (P-SGLD) on bounded, connected, smooth domains, without
requiring convexity of either the constraint domain or the potential.
For unbiased stochastic gradients with bounded errors,
Theorem~\ref{theorem:main} gives an exponentially decaying transient
term and a quantitative discretization and stochastic-gradient bias.
We further prove the existence and uniqueness of the invariant
distribution of the projected chain and bound its discrepancy from
the target (Proposition~\ref{proposition:invariant}).
These results yield an iteration complexity of
$\widetilde{\mathcal O}(\epsilon^{-4})$ for any fixed minibatch size
(Corollary~\ref{corollary:complexity}).

\item \textbf{Contraction and approximation analysis beyond convex geometry.}
Our analysis addresses two difficulties introduced by non-convex
constraints: the possible expansion of distances under boundary
reflection and the loss of global nonexpansiveness of the nearest-point
projection.
For short times, we weight the squared distance between two synchronously
coupled diffusions so that reflection makes a nonpositive contribution.
For long times, Neumann smoothing and spectral decay control the difference
between their transition densities, and a transport estimate gives exponential
$\mathcal W_2$ contraction up to a multiplicative constant
(Theorem~\ref{theorem:W2contraction}).
For the projected chain, the Neumann boundary condition cancels the
first-order projection error for smooth test functions. Bounding the expected
sum of squared distances of the proposals from the domain then controls
the accumulated projection error uniformly over initial laws
(Theorem~\ref{theorem:projection}).
An additional Gaussian-mixture comparison controls stochastic-gradient
errors without requiring global Lipschitz continuity of the projection
(Proposition~\ref{proposition:oracle}).
Together, these estimates provide the basis for the last-iterate
sampling guarantees.

\item \textbf{Dimension-explicit convergence and complexity bounds.}
Under additional quantitative geometric and drift conditions, we
derive convergence bounds with explicit polynomial dependence on
the dimension.
This analysis uses a weighted synchronous coupling and a direct
finite-horizon comparison to obtain a dimension-independent
contraction rate.
For dimension-uniform stochastic-gradient oracle bounds, we obtain
an iteration complexity of
$\widetilde{\mathcal O}(d^2\epsilon^{-4})$
and a gradient evaluation complexity of
$\widetilde{\mathcal O}(bd^2\epsilon^{-4})$
(Theorem~\ref{theorem:dimension} and
Corollary~\ref{corollary:dimension}).
Table~\ref{tab:summary} compares our guarantees with existing
results for constrained Langevin sampling algorithms.

\item \textbf{Numerical illustrations in constrained Bayesian learning.}
We investigate P-SGLD in constrained Bayesian linear regression,
logistic regression, and deep learning neural-network classification using the
Diabetes, Breast Cancer, and MNIST datasets
(Sections~\ref{subsec:diabetes-experiment},
\ref{subsec:breast-cancer-experiment}, and
\ref{subsec:mnist-experiment}).
With non-convex $\ell_{p}$-ball constraints (with $p=1/2$), these experiments
examine predictive performance, convergence of learning metrics,
and constraint satisfaction across different constraint radii.
\end{enumerate}

Constants retain their dependence on the geometry and on the inverse
temperature. In particular, a narrow connecting passage can make the mixing
time large even when the boundary is smooth.

\begin{table}[t]
\centering
\caption{Comparison of constrained Langevin sampling algorithms
in terms of assumptions on the potential function $U$ and domain $D$, gradient oracles, convergence metrics,
and gradient complexity as a function of the target accuracy
$\epsilon$ and dimension $d$.}
\label{tab:summary}

\begingroup
\scriptsize
\setlength{\tabcolsep}{2pt}
\renewcommand{\arraystretch}{1.3}

\begin{tabular}{@{}
p{1.12in}
p{1.17in}
p{1.24in}
p{0.61in}
p{0.62in}
p{1.23in}
@{}}
\toprule
\textbf{Algorithm}
& \textbf{Assumptions on $U$}
& \textbf{Assumptions on $D$}
& \textbf{Gradient}
& \textbf{Metric}
& \textbf{Gradient complexity}\\
\midrule

PLMC \cite{bubeck2018}
& Convex, smooth, Lipschitz
& Convex body
& Full
& TV
& $\widetilde{\mathcal O}(d^{12}\epsilon^{-12})$\\

P-SGLD \cite{lamperski2021}
& Smooth, Lipschitz; non-convex allowed
& Convex body
& Stochastic
& $\mathcal{W}_{1}$
& $\widetilde{\mathcal O}(d^4\epsilon^{-4})$\\

Proximal SGLD \cite{SR2020}
& Smooth strongly convex term; convex composite
& Convex support; density regularity$^{*}$
& Stochastic
& $\mathcal{W}_{2}$
& $\widetilde{\mathcal O}(d\epsilon^{-2})$\\

MYULA \cite{brosse2017}
& Convex, smooth
& Convex body
& Full
& TV
& $\widetilde{\mathcal O}(d^5\epsilon^{-6})$\\

MLD \cite{hsieh2018}
& Strongly convex
& Bounded, convex; suitable mirror map
& Full
& TV, $\mathcal{W}_{2}$
& $\widetilde{\mathcal O}(d\epsilon^{-2})$\\

PLD \cite{gurbuzbalaban2024}
& Smooth; non-convex allowed
& Convex body
& Full
& TV
& $\widetilde{\mathcal O}(d\epsilon^{-10})$\\

SRNLMC \cite{du2025}
& Smooth; non-convex allowed
& Bounded, convex, smooth boundary
& Full
& $\mathcal{W}_{1}$
& $\widetilde{\mathcal O}(d^{10}\epsilon^{-8})$\\

\midrule
\textbf{P-SGLD (ours)}
& {\raggedright\bfseries $C^5$ extension; quantitative drift conditions$^\dagger$; non-convex allowed\par}
& {\raggedright\bfseries Bounded, connected, $C^5$; quantitative geometry$^\dagger$; non-convex allowed\par}
& \textbf{Stochastic}
& \textbf{$\mathcal{W}_{2}$}
& $\boldsymbol{\widetilde{\mathcal O}(d^2\epsilon^{-4})}^{\dagger}$\\

\bottomrule
\end{tabular}

\par\vspace{4pt}
\begin{minipage}{\linewidth}
\footnotesize
\textit{Notes.}
``Smooth'' means that the gradient of the potential is Lipschitz
continuous, whereas ``Lipschitz'' refers to the potential itself.
$^{*}$For Proximal SGLD, the rate uses Assumptions~1--5 and Corollary~6
of \cite{SR2020}. Writing the composite potential as $V=F+G$, these
conditions require $F$ to be smooth and strongly convex, $G$ to be proper,
lower semicontinuous and convex,
$e^{-V}\in W^{1,1}_{\mathrm{loc}}(\R^d)$, and
$\int_{\operatorname{int}(\operatorname{dom}V)}|\nabla G(x)|^2e^{-V(x)}\dd x<\infty$,
in addition to normalizability and the stochastic-gradient assumptions.
For a smooth potential finite up to the boundary, the hard-constraint
density $e^{-\beta U}\1_D$ has a boundary jump and fails this Sobolev condition.
For P-SGLD (ours), a ``$C^5$ extension'' means that the potential
extends to a $C^5$ function on an open neighborhood of $K=\overline D$.
$^{\dagger}$The dimension-dependent bound for P-SGLD (ours) uses
Assumptions~\ref{ass:dim-geometry} and~\ref{ass:dim-potential} and
Assumption~\ref{ass:oracle} with $B,\sigma$ independent of $d$.
Corollary~\ref{corollary:dimension} gives the stated count for
$b=1$, measured in individual-gradient evaluations.

``Full'' denotes exact-gradient evaluations, while ``Stochastic''
denotes stochastic-gradient oracle evaluations.
Only the dependence on the dimension $d$ and target accuracy $\epsilon$ is shown,
with other problem-specific parameters held fixed.
The notation $\widetilde{\mathcal O}$ hides the dependence on logarithmic factors.
\end{minipage}

\endgroup
\end{table}

\paragraph{Organization of the paper}
Section~\ref{sec:main} states the assumptions, algorithm, and sampling guarantees.
Section~\ref{sec:dimension} gives
explicit dimension bounds under additional assumptions.
Section~\ref{sec:numerics}
provides numerical experiments. Section~\ref{sec:conclusion} concludes the paper.
All the technical proofs are presented in Appendix~\ref{sec:proofs}. 

\paragraph{Notation}
The norm $|\cdot|$ is Euclidean, and $\|\cdot\|_\infty$ denotes a supremum
norm on the indicated domain. We use the sum of the supremum norms of all
derivatives of order at most $j$ for $\|\cdot\|_{C^j}$.
For a function on $K$, $\Lip(g)=\sup_{x\ne y\in K}|g(x)-g(y)|/|x-y|$.
For probability measures $\mu,\nu$ on $K$, the $p$-Wasserstein distance is defined as:
\begin{equation}\label{eq:wasserstein}
 \mathcal W_p(\mu,\nu)=\inf_{\gamma\in\Gamma(\mu,\nu)}
 \left(\int_{K\times K}|x-y|^p\,\gamma(\mathrm dx,\mathrm dy)\right)^{1/p},
 \qquad p\ge1.
\end{equation}
Here $\Gamma(\mu,\nu)$ is the set of couplings with marginals being $\mu$ and $\nu$, and
$\mathcal W_1(\mu,\nu)=\sup_{\Lip(g)\le1}|\mu g-\nu g|$.
The total variation (TV) distance between two probability measures $\mu,\nu$ is
defined as $\TV(\mu,\nu)=\sup_A|\mu(A)-\nu(A)|$.
On $K$, the Cauchy--Schwarz inequality, $|x-y|^2\le L_D|x-y|$,
and a maximal coupling give, respectively,
\begin{equation}\label{eq:metriccomparisons}
 \mathcal W_1\le\mathcal W_2,\qquad
 \mathcal W_2^2\le L_D\mathcal W_1,\qquad
 \mathcal W_2\le L_D\sqrt{\TV}.
\end{equation}
These follow by integrating against a coupling and taking the appropriate
infimum. Here $L_D=\diam(K)$.
The step size is denoted by $\eta$, and the requested sampling accuracy by
$\epsilon$.
For a Markov kernel $P$, $\mu P$ is the image of $\mu$ under $P$.
Constants denoted by $C$ may change between estimates; their permitted
dependence is always specified.

\section{Main Results}\label{sec:main}
\subsection{Geometry, potential, and algorithm}
We work with full-dimensional domains. A tubular radius records both local
curvature and the separation of different parts of the boundary.
\begin{assumption}\label{ass:geometry}
The set $D\subset\R^d$ is a nonempty bounded connected open set with $C^5$
boundary, and $K=\overline D$. Fix a tubular radius $\rho>0$ such that the
signed distance to $\partial D$ is $C^4$ on its $\rho$-neighborhood and each
point in that neighborhood has a unique normal representation, so that
\begin{equation}\label{eq:normal}
 \langle x-y,n(x)\rangle\ge-\frac{|x-y|^2}{2\rho},
 \qquad x\in\partial D,\quad y\in K.
\end{equation}
The potential function $U$ is $C^5$ on a neighborhood of $K$. The inverse temperature parameter
$\beta\ge1$ is fixed.
\end{assumption}
A compact $C^5$ boundary admits such a radius. No convexity condition is
imposed on the domain $D$ or the potential function $U$. Write
\begin{equation}\label{eq:basicconstants}
 L_D:=\diam(K),\quad M:=\sup_{x\in K}|\nabla U(x)|,
 \quad a(x):=-\nabla U(x),\quad
 A:=\beta^{-1}\Delta+a\cdot\nabla.
\end{equation}
The operator $A$ carries the normal Neumann boundary condition. Let $P_t$ be
the semigroup of \eqref{eq:rsde}. Fix a Borel nearest-point selection
$\mathcal P_K:\R^d\to K$, so that
\begin{equation}\label{eq:projection}
 |z-\mathcal P_K(z)|=\dist(z,K),\qquad z\in\R^d.
\end{equation}
Such a selection exists for compact $K$. Within the exterior tubular
neighborhood it is unique. All estimates below hold for every such selection.

The gradient oracle is sampled independently at each iteration that satisfies the following assumption.

\begin{assumption}\label{ass:oracle}
For an integer $b\ge1$, let $(\omega_k)_{k\ge0}$ be independent and identically
distributed random variables and let $(\xi_k)_{k\ge1}$ be independent standard
Gaussian vectors. The two sequences are mutually independent and independent
of $X_0$. The oracle has the form
\begin{align}\label{defn:stoch:gradient}
G_b(x,\omega)=\nabla U(x)+\zeta_b(x,\omega),    
\end{align} 
and satisfies, for every $x\in K$,
\begin{equation}\label{eq:oracle}
 \E[\zeta_b(x,\omega)]=0,\qquad
 \E\left[|\zeta_b(x,\omega)|^2\right]\le v_b:=\frac{\sigma^2}{b},\qquad
 |\zeta_b(x,\omega)|\le B\quad\text{almost surely},
\end{equation}
where the constants $B,\sigma$ are finite.
\end{assumption}

For example, suppose $U=m^{-1}\sum_{i=1}^m U_i$, where each $U_i$ is associated with a data point
that has a
continuous gradient near $K$, and $m$ is the total number of data points. A batch of $b$ independent uniform indices,
sampled with replacement, satisfies \eqref{eq:oracle} with
\begin{equation}\label{eq:finite-sum-oracle-bounds}
 B=\max_{1\le i\le m}\sup_{x\in K}\left|\nabla U_i(x)-\nabla U(x)\right|,
 \qquad
 \sigma^2=\sup_{x\in K}\frac1m\sum_{i=1}^m
              \left|\nabla U_i(x)-\nabla U(x)\right|^2.
\end{equation}
The variance identity follows by expanding the square of the batch average;
the cross terms vanish by independence and centering.

The iterates of \textit{projected stochastic gradient Langevin dynamics} (P-SGLD) are given by
\begin{equation}\label{eq:algorithm}
 X_{k+1}=\mathcal P_K\left(X_k-\eta G_b(X_k,\omega_k)
                    +\sqrt{2\eta/\beta}\,\xi_{k+1}\right),
\end{equation}
where $\eta>0$ is the step size (learning rate), $\beta>0$ is the inverse temperature parameter, 
$\xi_{k}$ are i.i.d. Gaussian random vectors $\mathcal{N}(0,I_{d})$, 
and $G_{b}$ is the stochastic gradient given in \eqref{defn:stoch:gradient}
that satisfies Assumption~\ref{ass:oracle}.
Its kernel is denoted by $Q_{\eta,b}$. We write $Q_\eta$ for the exact-gradient
kernel, with iterates $Z_k$:
\begin{equation}\label{eq:exactchain}
 Z_{k+1}=\mathcal P_K\left(Z_k-\eta\nabla U(Z_k)+\sqrt{2\eta/\beta}\,\xi_{k+1}\right).
\end{equation}

\subsection{Contraction of the reflected Langevin dynamics}
The first main result concerns contraction between two arbitrary initial
laws in $\mathcal W_2$. On a non-convex domain the boundary contribution to
Euclidean distance can be positive. Our estimate allows a multiplicative
constant, and gives strict contraction over a sufficiently long fixed interval.

\begin{theorem}[$\mathcal W_2$ contraction]\label{theorem:W2contraction}
Under Assumption~\ref{ass:geometry}, let $\lambda>0$ be the Neumann spectral gap
in \eqref{eq:gap}. There is $A_2\ge1$, depending only on $d,\beta,D,U$,
such that, for all probability measures $\mu,\nu$ on $K$ and $t\ge0$,
\begin{equation}\label{eq:longcontraction}
 \mathcal W_2(\mu P_t,\nu P_t)
       \le A_2e^{-\lambda t}\mathcal W_2(\mu,\nu).
\end{equation}
In particular, 
\begin{equation}\label{eq:strictblock}
 \mathcal W_2(\mu P_t,\nu P_t)\le\frac12\mathcal W_2(\mu,\nu),
 \qquad t\ge\tau,
\end{equation}
where
\begin{equation}
\tau:=\max\left\{1,\lambda^{-1}\log(2A_2)\right\}.
\end{equation}
\end{theorem}

\begin{proof}
The proof is given in Appendix~\ref{sec:W2contraction-proof}.
\end{proof}

An admissible choice of $A_2$ can be expressed using the boundary function
$q$ from Lemma~\ref{lem:geometry}. Let $q_{\max}:=\sup_{x\in K}q(x)$,
$\kappa:=\rho^{-1}$, and let $L_a$ be a Euclidean Lipschitz constant for
$a=-\nabla U$ on $K$. With $C_0$ and $C_K$ defined in
\eqref{eq:kerneldensitydecay} and \eqref{eq:kernellipschitzconstant}, respectively,
one may take
\begin{equation}\label{eq:contractionconstants}
 \begin{aligned}
 t_0&:=1+\lambda^{-1}\log\left(2C_0^2\right),\\
 C_S&:=2L_a+2\kappa\|Aq\|_\infty
                   +4\kappa^2\left\|\nabla q\right\|_\infty^2/\beta,\\
 A_2&:=\max\left\{1,C_K\sqrt{2/(\beta\lambda)},
              e^{\kappa q_{\max}+(C_S/2+\lambda)t_0}\right\}.
 \end{aligned}
\end{equation}

\subsection{Projection and stochastic gradient estimates}
The following finite-horizon result is the geometric part of the sampling
analysis. It applies uniformly to arbitrary initial laws, including point
masses on the boundary.

\begin{theorem}[Projection approximation]\label{theorem:projection}
Under Assumption~\ref{ass:geometry}, let $\eta_0=1/2$. There is $C_E<\infty$
such that, for every $\eta\in(0,\eta_0]$, integer $N\ge1$, $T=N\eta$, and probability
measure $\nu$ on $K$,
\begin{equation}\label{eq:projectionrate}
 \mathcal W_1\left(\nu Q_\eta^N,\nu P_T\right)
 \le C_E(1+T)\psi(\eta),\qquad
 \psi(\eta)=\sqrt\eta\,(1-\log\eta).
\end{equation}
Consequently,
\begin{equation}\label{eq:projectionrate2}
 \mathcal W_2\left(\nu Q_\eta^N,\nu P_T\right)
 \le\{L_DC_E(1+T)\psi(\eta)\}^{1/2}.
\end{equation}
The constants depend only on $d,\beta,D,U$, including the tubular radius and
the boundary charts. They are independent of $N,\eta,\nu$ and of the choice of
$\mathcal P_K$ away from the tubular neighborhood.
\end{theorem}

\begin{proof}
The proof is given in Appendix~\ref{sec:projection-proof}.
\end{proof}

In terms of the constants in the regularization, projection, and overshoot
estimates, one may choose
\begin{equation}\label{eq:projectionconstant}
 C_E:=C_R\left(4+2C_L+4C_{\rm pr}C_O\right).
\end{equation}
Here $C_R$ is from Lemma~\ref{lem:regularization}, and $C_{\rm pr}$, $C_O$, and
$C_L$ are specified in \eqref{eq:projectiontest}, \eqref{eq:overshootsecond},
and \eqref{eq:localconstant}, respectively.
Gaussian perturbations allow the oracle error to be controlled before
projection. The estimate in the next proposition also applies to a Borel nearest-point selection
whose Lipschitz constant is unbounded.

\begin{proposition}[Centered Gaussian mixture comparison]\label{proposition:oracle}
Under Assumptions~\ref{ass:geometry} and~\ref{ass:oracle}, for every $\eta>0$, integer $N\ge1$,
$T=N\eta$, and probability measure $\nu$ on $K$,
\begin{align}
 \mathcal W_2\left(\nu Q_{\eta,b}^N,\nu Q_\eta^N\right)
 &\le\frac{L_D\sqrt{\beta v_b}}2(T\eta)^{1/4}
                      e^{\beta \eta B^2/8},\label{eq:oraclecomparison}\\
 \mathcal W_1\left(\nu Q_{\eta,b}^N,\nu Q_\eta^N\right)
 &\le\frac{L_D\beta v_b}{4}\sqrt{T\eta}\,
                      e^{\beta \eta B^2/4}.\label{eq:oraclecomparison1}
\end{align}
\end{proposition}

\begin{proof}
The proof is given in Appendix~\ref{sec:oracle-proof}.
\end{proof}

\subsection{Last-iterate sampling and invariant measures}
Use $A_2,\lambda,\tau$ from Theorem~\ref{theorem:W2contraction}, and define
\begin{equation}\label{eq:blockconstants}
 \begin{aligned}
 c&:=\frac{\log2}{\tau+1},\\
 \Delta_{\eta,b}&:=\left\{L_DC_E(\tau+2)\psi(\eta)
       +\frac{L_D^2\beta v_b}{4}\sqrt{(\tau+1)\eta}\,
                        e^{\beta \eta B^2/4}\right\}^{1/2}.
 \end{aligned}
\end{equation}
Here $\Delta_{\eta,b}$ bounds the $\mathcal W_2$ approximation error over a
single fixed time block. These constants retain their dependence on the
geometry, potential, and inverse temperature.

The next result gives both contraction towards the target up to the
approximation error and a bound for every last iterate.

\begin{theorem}[Perturbed $\mathcal W_2$ contraction and sampling]\label{theorem:main}
Under Assumptions~\ref{ass:geometry} and~\ref{ass:oracle}, let $0<\eta\le \eta_0$ and
$m=\lceil\tau/\eta\rceil$. For every probability measure $\mu$ on $K$,
\begin{equation}\label{eq:biasedcontraction}
 \mathcal W_2\left(\mu Q_{\eta,b}^m,\pi\right)
 \le\frac12\mathcal W_2(\mu,\pi)+\Delta_{\eta,b}.
\end{equation}
For every initial law $\nu$ and integer $N\ge0$,
\begin{equation}\label{eq:mainrate}
 \mathcal W_2\left(\nu Q_{\eta,b}^N,\pi\right)
 \le 2L_De^{-cN\eta}+2\Delta_{\eta,b},
\end{equation}
where the bias term, i.e. the additive error bound
$2\Delta_{\eta,b}$, satisfies
\[
 2\Delta_{\eta,b}
 =\mathcal O\left(\eta^{1/4}(1-\log\eta)^{1/2}
                     +\sigma\eta^{1/4}/\sqrt b\right)
\]
as $\eta\downarrow0$, with fixed $D,U,\beta,B,\sigma$ and $b\ge1$, where $\mathcal{O}$ hides the dependence on $d$.
\end{theorem}

\begin{proof}
The proof is given in Appendix~\ref{sec:block-proofs}.
\end{proof}

The multiplicative contraction \eqref{eq:longcontraction} is a property of
the continuous semigroup. The discrete estimate \eqref{eq:biasedcontraction}
includes the projection and oracle errors relative to the Gibbs target.

The Gaussian proposal also provides a direct minorization, which establishes
existence and uniqueness without a continuity assumption on the globally
selected projection.

\begin{proposition}[Discrete invariant distribution]\label{proposition:invariant}
Under Assumptions~\ref{ass:geometry} and~\ref{ass:oracle}, for every $\eta>0$,
the kernel $Q_{\eta,b}$ has a unique invariant probability
measure $\pi_{\eta,b}$, and
\begin{equation}\label{eq:doeblin}
 \TV\left(\nu Q_{\eta,b}^N,\pi_{\eta,b}\right)\le(1-\alpha_\eta)^N,
 \quad
 \alpha_\eta=|D|\left(\frac{\beta}{4\pi \eta}\right)^{d/2}
       \exp\left(-\frac{\beta\{L_D+\eta(M+B)\}^2}{4\eta}\right)>0.
\end{equation}
For $0<\eta\le \eta_0$,
\begin{equation}\label{eq:invariantbias}
 \mathcal W_2(\pi_{\eta,b},\pi)\le2\Delta_{\eta,b}.
\end{equation}
For every $\eta>0$, $\pi_{\eta,b}(\partial D)>0=\pi(\partial D)$,
so $\pi_{\eta,b}\ne\pi$.
\end{proposition}

\begin{proof}
The proof is given in Appendix~\ref{sec:block-proofs}.
\end{proof}

The one-step constant in \eqref{eq:doeblin} proves uniqueness for each $\eta$.
The sampling rate in \eqref{eq:mainrate} uses continuous-time block
contraction, whose rate $c$ is independent of $\eta$.

The step size can decrease with the desired accuracy while the batch size
stays fixed. When $G_b$ is formed from $b$ individual gradients, each iteration
uses one projection and $b$ gradient evaluations. The following count treats
the projection as an available oracle.

\begin{corollary}[$\mathcal W_2$ sampling complexity]\label{corollary:complexity}
Fix the parameters in Assumptions~\ref{ass:geometry} and~\ref{ass:oracle}, with bounds $B,\sigma$
uniform for $b\ge1$. There is $c_*>0$, independent of $b$ and $\epsilon$,
such that, for $0<\epsilon<1$, the choices
\begin{equation}\label{eq:tuning}
 \eta=\frac{c_*\epsilon^4}{(1-\log\epsilon)^2},\qquad
 N=\left\lceil\frac1{c\eta}
       \max\left\{1,\log\left(4L_D/\epsilon\right)\right\}\right\rceil
\end{equation}
satisfy $\eta\le \eta_0$ and $\mathcal W_2(\Law(X_N),\pi)\le\epsilon$.
Consequently,
\[
 N=\tilde{\mathcal O}\left(\epsilon^{-4}\right),\qquad
 bN=\tilde{\mathcal O}\left(b\epsilon^{-4}\right),
\]
where $\tilde{\mathcal O}$ hides 
the dependence on $d$ and the logarithmic dependence on $\epsilon$.
\end{corollary}

\begin{proof}
The proof is given in Appendix~\ref{sec:block-proofs}.
\end{proof}

\section{Dimension Dependence under Additional Assumptions}\label{sec:dimension}

We now quantify the dimension dependence for families of domains and
potentials satisfying additional geometric and drift conditions. The
proof combines a weighted synchronous coupling with a direct comparison
of the projected chain and the reflected Langevin dynamics that will be provided
in Appendix~\ref{app:proof:dimension}. The argument allows
both the domains and the potentials to be non-convex.
We consider a family of sampling problems indexed by $d\ge2$ and suppress
the dimension index in the notation $D,K,U,F,S,\pi$. 

All constants introduced as fixed below are independent of $d\ge2$, the
batch size $b\ge1$, the step size, the number of iterations, and the initial
law. Constants denoted by $C$ may change between estimates and depend only
on $R,r_*,\rho,m,L_0,\gamma_*,G,L_F,\beta$ and the fixed cutoff function in
\eqref{dim:eq:cutoff}. Constants in complexity estimates may additionally
depend on the fixed oracle bounds $B,\sigma$ in \eqref{dim:eq:oracle}.
The matrix derivative bounds in this section use
Euclidean operator norm.

The geometry controls the signed distance and the normal terms in a
quadratic coupling. Its scale is part of the additional assumption.

\begin{assumption}[Quantitative geometry]\label{ass:dim-geometry}
For each $d\ge2$, $D\subset\R^d$ is a bounded connected $C^5$ domain,
$K=\overline D$, and $0\in D$. There are fixed $R,r_*,\rho>0$,
with $\rho\le r_*$, such that
\begin{align}
 K&\subset B\left(0,R\sqrt d\right),\label{dim:eq:radius}\\
 \langle p,n(p)\rangle&\ge r_*\sqrt d,
       &&p\in\partial D,\label{dim:eq:star}\\
 \langle p-y,n(p)\rangle&\ge
       -\frac{|p-y|^2}{2\rho\sqrt d},
       &&p\in\partial D,\quad y\in K,\label{dim:eq:normal}
\end{align}
where the signed distance $s:\R^d\to\R$ defined as:
\begin{equation}\label{eq:signeddistance}
 s(x):=
 \begin{cases}
  \dist(x,\partial D),&x\in D,\\
  0,&x\in\partial D,\\
  -\dist(x,\partial D),&x\in\R^d\setminus K,
 \end{cases}
\end{equation}
where $s>0$ in $D$, and it is $C^4$ on the $\rho\sqrt d$ neighborhood of the
boundary, with unique normal coordinates.
\end{assumption}

Choose once and for all a smooth even function $\chi:\R\to[0,1]$ equal to
one on $[-\rho/4,\rho/4]$ and zero outside $(-\rho/2,\rho/2)$, and let
\begin{equation}\label{dim:eq:cutoff}
 \Theta(t):=\int_0^t\chi(u)\dd u,
 \qquad Q_0:=\|\Theta\|_\infty\le\rho/2,
 \qquad Q_2:=\|\Theta''\|_\infty+2/\rho.
\end{equation}
Define the global truncated signed distance by
\begin{equation}\label{dim:eq:qdefinition}
 q_d(x):=\sqrt d\,\Theta\left(s(x)/\sqrt d\right),\qquad x\in\R^d.
\end{equation}
Lemma~\ref{dim:lem:q} shows that $q_d\in C_b^3(\R^d)$ and
$\|D^2q_d\|_{\mathrm{op},\infty}\le Q_2/\sqrt d$.
Let $c_*=r_*-\rho/4>0$.

We decompose the potential into a strongly convex smooth component and a
localized perturbation whose Hessian may have negative eigenvalues.
The inward drift of the strongly convex component controls the perturbation
in the weighted coupling generator.

\begin{assumption}[Potential and boundary compatibility]\label{ass:dim-potential}
Fix $m>0$, $L_0\ge m$, $\gamma_*>0$, $G\ge0$, $L_F\ge0$, and an inverse
temperature $\beta\ge1$, all independent of $d$.
Let $U_0\in C^5(\R^d)$ satisfy
\begin{equation}\label{dim:eq:basepotential}
 \nabla U_0(0)=0,\qquad
 mI_d\preceq D^2U_0(x)\preceq L_0I_d,\qquad x\in\R^d.
\end{equation}
Thus $U_0$ is $m$-strongly convex and has $L_0$-Lipschitz gradient.
The potential function satisfies
\begin{equation}\label{dim:eq:potential}
 U(x):=U_0(x)+F(x),\qquad x\in K,
\end{equation}
where $F\in C_c^5(D)$
and
\begin{equation}\label{dim:eq:support}
 S:=\operatorname{supp}(F)\subset
 \left\{x\in D:0<s(x)<\rho\sqrt d/4\right\}.
\end{equation}
Here $s$ is the signed distance defined in \eqref{eq:signeddistance}.
The quantitative bounds are
\begin{equation}\label{dim:eq:pertbounds}
 \|\nabla F\|_{\infty,D}\le G\sqrt d,\qquad
 \left\|D^2F\right\|_{\mathrm{op},\infty,D}\le L_F.
\end{equation}
The strongly convex component satisfies
\begin{equation}\label{dim:eq:baseboundary}
 \begin{aligned}
 -\nabla U_0(x)\cdot\nabla q_d(x)&\ge0,
       &&x\in\R^d,\\
 -\nabla U_0(x)\cdot\nabla q_d(x)&\ge\gamma_*\sqrt d,
       &&x\in S,
 \end{aligned}
\end{equation}
and the constants satisfy
\begin{equation}\label{dim:eq:compat}
 m-\frac{Q_2}{\rho}-\frac1{\rho^2}\ge1,\qquad
 \gamma_*-G-Q_2\ge2\rho L_F.
\end{equation}
\end{assumption}

The boundary values of $U$ are those of $U_0$, while $F$ changes the
potential within the collar $S$. For the quadratic choice
$U_0(x)=m|x|^2/2$, \eqref{dim:eq:qradial} and \eqref{dim:eq:radial-collar}
give \eqref{dim:eq:baseboundary} with $\gamma_*=mc_*$.
More generally, let $\delta_0=L_0-m$. Equation~\eqref{dim:eq:basepotential} gives
\begin{equation}\label{dim:eq:basequadraticdeviation}
 \nabla U_0(x)-mx
 =\int_0^1\left\{D^2U_0(tx)-mI_d\right\}x\dd t,\qquad
 |\nabla U_0(x)-mx|\le\delta_0|x|.
\end{equation}
For $x=p-s(x)n(p)$ with $|s(x)|\le\rho\sqrt d/2$,
\eqref{dim:eq:radius} gives $|x|\le(R+\rho/2)\sqrt d$.
Combining \eqref{dim:eq:star} and \eqref{dim:eq:basequadraticdeviation} yields
\[
 \nabla U_0(x)\cdot n(p)
 \ge\left\{m\left(r_*-\rho/2\right)-\delta_0\left(R+\rho/2\right)\right\}\sqrt d.
\]
On $S$, \eqref{dim:eq:support} and \eqref{dim:eq:radius} give
$s(x)<\rho\sqrt d/4$ and $|x|\le R\sqrt d$, so
\[
 \nabla U_0(x)\cdot n(p)\ge\left(mc_*-\delta_0R\right)\sqrt d.
\]
By \eqref{dim:eq:qdefinition}, $\nabla q_d(x)=-\chi(s(x)/\sqrt d)n(p)$
in the tube and $\chi=1$ on $S$. Therefore, the sufficient conditions
\begin{equation}\label{dim:eq:basecompatibility}
 m(r_*-\rho/2)\ge\delta_0(R+\rho/2),\qquad
 0<\gamma_*\le mc_*-\delta_0R
\end{equation}
imply \eqref{dim:eq:baseboundary}.

For each fixed $d$, use the reflected Langevin dynamics \eqref{eq:rsde}, its
semigroup $P_t$, and the kernels $Q_\eta,Q_{\eta,b}$ in
\eqref{eq:exactchain} and \eqref{eq:algorithm}. On $\R^d$, let
\begin{equation}\label{dim:eq:extended-drift}
 a:=-\nabla\widetilde U,\qquad A:=\beta^{-1}\Delta+a\cdot\nabla.
\end{equation}
The drift agrees with $-\nabla U$ on $K$, and $A$ carries the Neumann
boundary condition when acting on the reflected semigroup.
Fix a Borel nearest-point selection $\mathcal P_K$ onto $K$.
Throughout this section, impose Assumption~\ref{ass:oracle} with the same
finite constants $B,\sigma$ for all $d\ge2$ and $b\ge1$, so that
\begin{equation}\label{dim:eq:oracle}
 \begin{aligned}
 \E\left[\zeta_b(x,\omega)\right]&=0,\qquad
 \E\left[|\zeta_b(x,\omega)|^2\right]\le v_b:=\sigma^2/b,\\
 |\zeta_b(x,\omega)|&\le B\quad\text{a.s.},\qquad x\in K.
 \end{aligned}
\end{equation}

For the finite-sum oracle in \eqref{eq:finite-sum-oracle-bounds}, require
the two right-hand sides defining $B$ and $\sigma^2$ to be bounded by
the same $B$ and $\sigma^2$, respectively, for every $d\ge2$.
These constants are also independent of the step size,
the number of iterations, and the initial law.

For each fixed $d$, Assumption~\ref{ass:geometry} holds with tubular radius
$\rho\sqrt d$. Lemma~\ref{lem:mixing} therefore gives the invariant law
\begin{equation}\label{dim:eq:gibbs}
 \pi(\mathrm dx)=Z^{-1}e^{-\beta U(x)}\1_{D}(x)\dd x,
 \qquad Z=\int_{D}e^{-\beta U(x)}\dd x.
\end{equation}

The next theorem quantifies the dependence on $d$ through explicit
coupling estimates. All constants in its bounds are uniform in the dimension.
\begin{theorem}[Dimension-explicit sampling]\label{theorem:dimension}
Under Assumptions~\ref{ass:dim-geometry} and~\ref{ass:dim-potential}, there are constants
$C_A\ge1$ and $c=\log(2)/3$ with the following properties.
For all probability measures $\mu,\nu$ on $K$,
\begin{equation}\label{dim:eq:contraction-main}
 \mathcal W_2(\mu P_t,\nu P_t)
 \le e^{Q_0/\rho}e^{-t}\mathcal W_2(\mu,\nu),\qquad t\ge0.
\end{equation}
The Neumann spectral gap of $-A$ in $L^2(\pi)$ is at least $1$.
For every initial law $\nu$, $0<\eta\le1/d$, $n\ge1$, and $n\eta\le3$,
\begin{equation}\label{dim:eq:approx-main}
 \mathcal W_2^2\left(\nu Q_\eta^n,\nu P_{n\eta}\right)
 \le C_A\sqrt{d\eta\{d+\log(4/\eta)\}}.
\end{equation}
Under \eqref{dim:eq:oracle}, for
\begin{equation}\label{dim:eq:stepsize-cap}
 0<\eta\le\min\left\{1/d,4/(\beta B^2)\right\},
\end{equation}
with the second restriction omitted when $B=0$, let
\begin{equation}\label{dim:eq:error-def}
 D_{\eta,d,b}^2=C_A\sqrt\eta
 \left[\sqrt{d\{d+\log(4/\eta)\}}+d v_b\right].
\end{equation}
After increasing $C_A$ if necessary, for every integer $N\ge0$,
\begin{equation}\label{dim:eq:lastiterate-main}
 \mathcal W_2\left(\nu Q_{\eta,b}^N,\pi\right)
 \le 2L_D e^{-cN\eta}+2D_{\eta,d,b},
\end{equation}
where $L_D=\diam(K)\le2R\sqrt d$.
Consequently, an error at most $\epsilon\in(0,1)$ is achieved with
\begin{equation}\label{dim:eq:general-complexity}
 N=\widetilde{\mathcal O}\left(
       d^2\left(1+\frac{\sigma^4}{b^2}\right)\epsilon^{-4}\right),
\end{equation}
where $\widetilde{\mathcal O}$ hide the logarithmic factors.
\end{theorem}

\begin{proof}
The proof is given in Appendix~\ref{app:proof:dimension}.
\end{proof}

Each iteration uses one nearest-point projection and $b$ individual
gradients, with projection treated as an available oracle as in
Corollary~\ref{corollary:complexity}. Since $B,\sigma$ are fixed, the
following counts hold uniformly over all batch sizes $b\ge1$.

\begin{corollary}[Iteration and gradient complexity]\label{corollary:dimension}
Under the assumptions of Theorem~\ref{theorem:dimension}, including
\eqref{dim:eq:oracle}, for every $b\ge1$ and $\epsilon\in(0,1)$, accuracy
$\epsilon$ is achieved with
\begin{equation}\label{dim:eq:natural-complexity}
 N=\widetilde{\mathcal O}\left(d^2\epsilon^{-4}\right),\qquad
 bN=\widetilde{\mathcal O}\left(bd^2\epsilon^{-4}\right).
\end{equation}
\end{corollary}

\begin{proof}
The proof is given in Appendix~\ref{app:proof:dimension}.
\end{proof}

It follows from Corollary~\ref{corollary:dimension}
that the exact-gradient scheme and every fixed batch size have iteration count
$\widetilde{\mathcal O}(d^2\epsilon^{-4})$. In particular, $b=\mathcal{O}(1)$ achieves
$\widetilde{\mathcal O}(d^2\epsilon^{-4})$ individual-gradient evaluations.


\section{Numerical Experiments}\label{sec:numerics}

\subsection{Constrained Bayesian linear regression on the Diabetes dataset}
\label{subsec:diabetes-experiment}

We consider constrained Bayesian linear regression on the Diabetes dataset~\cite{diabetes_34},
which consists of $n=442$ patients with ten baseline covariates:
age, sex, body mass index, mean blood pressure, and six measurements
from blood tests. The response quantifies disease progression over
the following year. We standardize each covariate and the response
to have zero empirical mean and unit empirical variance, using
divisor $n$, and include an intercept, giving a parameter dimension
of $d=11$. Write $a_i\in\mathbb{R}^{11}$ for the standardized
covariates augmented with the intercept and
$z_i=(y_i-\bar y)/s_y$ for the standardized response, where
$\bar y$ and $s_y$ are the empirical mean and standard deviation
of the original responses. 

We take the constraint domain to be the $\ell_{0.5}$-ball
\begin{equation}
  K_s=\left\{x\in\mathbb{R}^{11}:\|x\|_{0.5}\le R_s\right\},
  \qquad
  R_s=s\|x_{\mathrm{OLS}}\|_{0.5},
  \qquad
  \|x\|_{0.5}=\left(\sum_{j=1}^{11}|x_j|^{1/2}\right)^2.
  \label{eq:diabetes-constraint}
\end{equation}
Here $x_{\mathrm{OLS}}$ is the unconstrained ordinary least squares
estimate fitted to the standardized data $(a_i,z_i)_{i=1}^{n}$, and
$s$ is a scaling factor controlling the constraint radius. We choose
$s\in\{0,0.5,0.75,1,1.25,2\}$.
This choice scales the domain relative to the OLS estimate.
 For $s>0$, the domain is non-convex.

For each $s>0$, we assign a uniform prior to $x$ on $K_s$ and adopt
the Gaussian likelihood
$z_i\mid x\sim\mathcal{N}(a_i^{\top}x,1)$, independently over
$i=1,\ldots,n$. The resulting posterior density is
\begin{equation}
  \pi_s(x)=Z_s^{-1}\exp\{-U(x)\}\,\mathbf{1}_{K_s}(x),
  \label{eq:diabetes-posterior}
\end{equation}
where $Z_s$ is the normalizing constant and
\begin{equation}
  U(x)=\frac12\sum_{i=1}^{n}\left(z_i-a_i^{\top}x\right)^2.
  \label{eq:diabetes-potential}
\end{equation}

For each positive $s$, we choose step size $\eta_s=R_s\times10^{-5},$ and simulate $M=3000$ independent chains for
$N=100000$ iterations, with initial state $x_0^{(c)}=0$ for every $c=1,\ldots,M$,
where the superscript $c$ indexes the chains.
At each iteration $k$, a minibatch of size $b=50$ is drawn
uniformly with replacement, independently across chains and
iterations. Let $I_{k,1}^{(c)},\ldots,I_{k,b}^{(c)}$ denote
the sampled indices for chain $c$, and define the minibatch potential
\[
  \widehat U_k^{(c)}(x)
  :=\frac{n}{2b}\sum_{r=1}^{b}
    \left(a_{I_{k,r}^{(c)}}^{\top}x
          -z_{I_{k,r}^{(c)}}\right)^2.
\]
The corresponding stochastic gradient and sampling update are
\begin{align}
  \nabla\widehat U_k^{(c)}(x)
    &=\frac{n}{b}\sum_{r=1}^{b}
       \left(a_{I_{k,r}^{(c)}}^{\top}x
             -z_{I_{k,r}^{(c)}}\right)
       a_{I_{k,r}^{(c)}},
       \label{eq:diabetes-stochastic-gradient}\\
  x_{k+1}^{(c)}
    &=\Pi_{K_s}\!\left(
       x_k^{(c)}
       -\eta_s\nabla\widehat U_k^{(c)}\left(x_k^{(c)}\right)
       +\sqrt{2\eta_s}\,\xi_{k+1}^{(c)}\right),
       \qquad
       \xi_{k+1}^{(c)}\sim\mathcal{N}(0,I_{11}).
       \label{eq:diabetes-recursion}
\end{align}
The Gaussian variables are independent across chains and
iterations and independent of the minibatches.
The factor $n/b$ makes
$\nabla\widehat U_k^{(c)}(x)$ an unbiased estimator of
$\nabla U(x)$.
Here $\Pi_{K_s}$ denotes a Euclidean nearest-point projection onto
$K_s$, with a deterministic selection if a minimizer is not unique.

We first evaluate the mean squared error (MSE) of each chain in the
original response units and then average across chains:
\begin{equation}
  \mathrm{MSE}_{k,s}^{(c)}
    =\frac1n\sum_{i=1}^{n}
      \left[y_i-\left(\bar y+s_y a_i^{\top}x_k^{(c)}\right)\right]^2,
  \qquad
  \overline{\mathrm{MSE}}_{k,s}
    =\frac1M\sum_{c=1}^{M}\mathrm{MSE}_{k,s}^{(c)}.
  \label{eq:diabetes-mse}
\end{equation}

\begin{figure}[htb]
  \centering
  \begin{subfigure}[t]{0.49\linewidth}
    \centering
    \includegraphics[width=\linewidth]{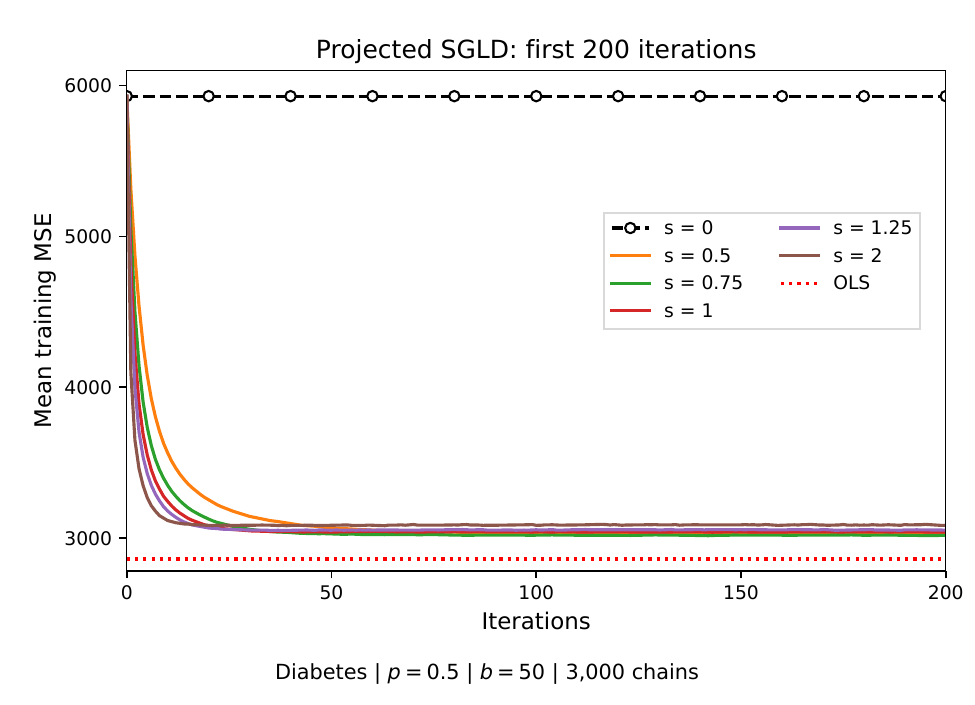}
    \caption{Average training MSE.}
    \label{fig:diabetes-mse}
  \end{subfigure}\hfill
  \begin{subfigure}[t]{0.49\linewidth}
    \centering
    \includegraphics[width=\linewidth]{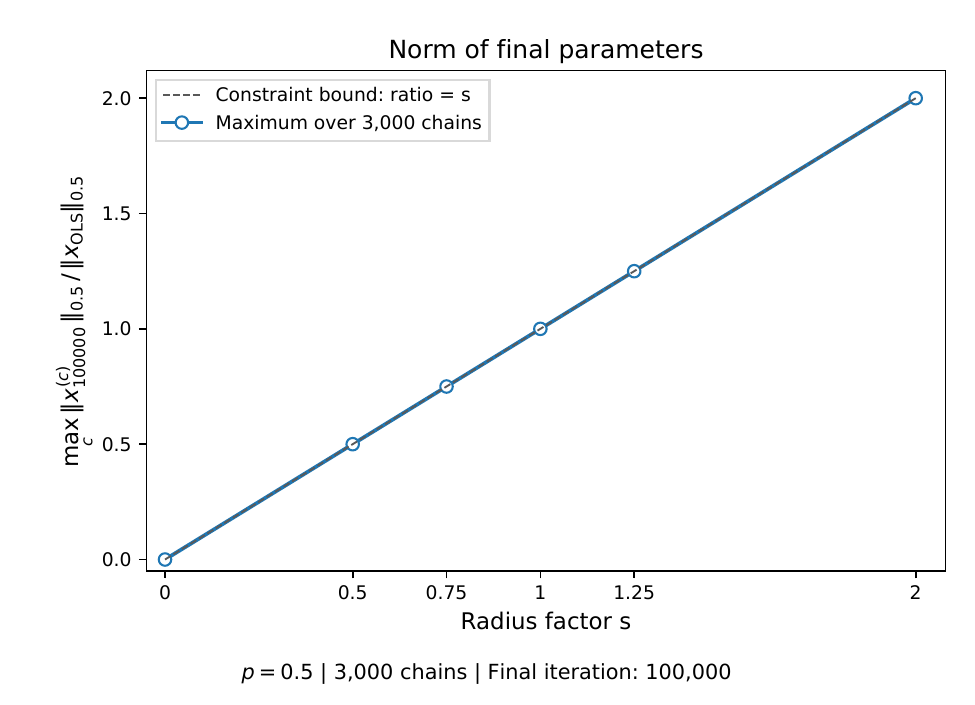}
    \caption{Final constraint satisfaction.}
    \label{fig:diabetes-constraint-check}
  \end{subfigure}
  \caption{Constrained Bayesian linear regression with an $\ell_{0.5}$-ball
  constraint. Left: MSE averaged over 3000 chains during the first
  200 iterations, with the OLS reference approximately $2859.7$. The
$s=0$ baseline has MSE approximately $5929.9$. Right: the largest normalized
  parameter quasi-norm at iteration $100000$, compared with the bound
  $s$.}
  \label{fig:diabetes-results}
\end{figure}

Figure~\ref{fig:diabetes-results}(\subref{fig:diabetes-mse})
shows the evolution of the average MSE over the first 200 iterations.
For all $s>0$, the average MSE decreases rapidly and nearly
stabilizes within the first 50 iterations.
Among the positive-radius settings, $s=0.75$ achieves the
lowest final average MSE.

To assess the feasibility of the final samples, we define
\begin{equation}
  q_s:=\max_{1\le c\le M}
  \left\|x_N^{(c)}\right\|_{0.5}/\|x_{\mathrm{OLS}}\|_{0.5}.
  \label{eq:diabetes-final-norm}
\end{equation}
Figure~\ref{fig:diabetes-results}(\subref{fig:diabetes-constraint-check})
shows that all final samples remain within the prescribed
constrained domains. Specifically, for each
$s\in\{0.5,0.75,1,1.25,2\}$, the maximum normalized norm
$q_s$ does not exceed the constraint bound $s$ and nearly
attains this upper bound.
These results demonstrate that P-SGLD strictly enforces
the prescribed constraints, keeping all sampled parameters
within the feasible domain.

We also record the number of iterations needed to attain a prescribed
MSE level $m$. For each chain, define its first hitting iteration by
\begin{equation}
  \tau_{c,s}(m)=\inf\left\{k\in\{0,\ldots,N\}:
                  \mathrm{MSE}_{k,s}^{(c)}\le m\right\},
  \qquad
  \overline{\tau}_s(m)=\frac1M\sum_{c=1}^{M}\tau_{c,s}(m),
  \label{eq:diabetes-hitting-time}
\end{equation}
with $\inf\varnothing=+\infty$. The prescribed targets are
$m\in\{3000,3200,3500,4000,4500,5000,5500\}$.
Every chain in every positive-radius group reaches each target within
the simulation horizon, so all reported averages are based on the
full set of 3000 finite hitting times.

\begin{figure}[htb]
  \centering
  \includegraphics[width=0.72\linewidth]{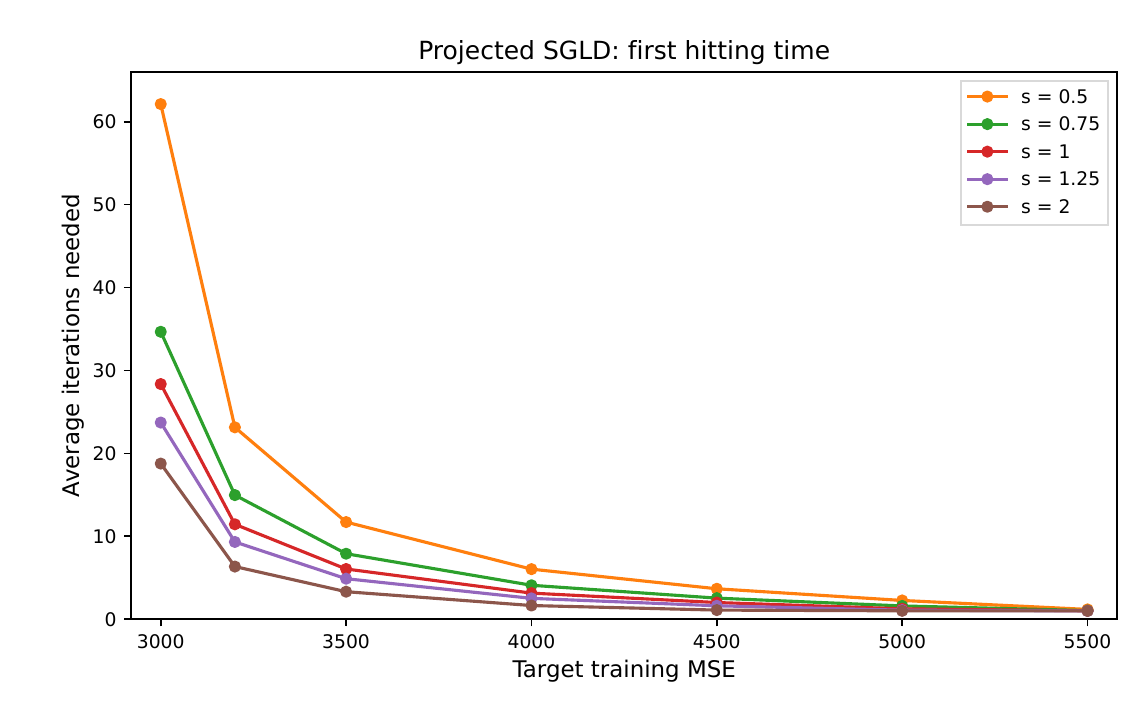}
  \caption{Target training MSE versus average first hitting iteration
  for the Diabetes experiment. Each point averages 3000 first hitting
  iterations. Lines connect the seven prescribed targets; all plotted
  targets are reached by every chain.}
  \label{fig:diabetes-target-mse}
\end{figure}

Figure~\ref{fig:diabetes-target-mse} shows that more stringent targets
require more iterations. For example, at $m=3200$, the average first
hitting iterations are approximately $23.14$, $14.97$, $11.45$,
$9.32$, and $6.35$, in increasing order of the positive values of $s$.
At $m=3000$, the corresponding averages are $62.13$, $34.67$, $28.36$,
$23.72$, and $18.77$. A larger $s$ yields earlier first hits in this
experiment, although it does not consistently yield a lower terminal
average MSE. Both the target posterior and the step size vary with
$s$, so these curves reflect their combined effect.

\subsection{Constrained Bayesian logistic regression on the Breast Cancer dataset}
\label{subsec:breast-cancer-experiment}

We consider constrained Bayesian logistic regression on the Wisconsin
Diagnostic Breast Cancer dataset~\cite{breast_cancer_wisconsin_diagnostic_17},
which consists of $n=569$ observations with 30 real-valued covariates
describing cell nuclei in digitized images of breast-mass aspirates.
The response indicates whether a tumor is malignant or benign.
We encode malignant tumors as $y_i=1$ and benign tumors as $y_i=0$,
giving 212 positive and 357 negative observations.
We standardize each covariate to have zero empirical mean and unit
empirical variance, using divisor $n$, and include an intercept,
giving a parameter dimension of $d=31$.
Write $a_i\in\mathbb{R}^{31}$ for the standardized covariates
augmented with a leading intercept coordinate.
All 569 observations are used to construct the posterior and evaluate
the classification metrics reported below.

We take the constraint domain to be the $\ell_{0.5}$-ball
\begin{equation}
  K_s=\left\{x\in\mathbb{R}^{31}:\|x\|_{0.5}\le R_s\right\},
  \qquad
  R_s=s\|x_{\mathrm{ref}}\|_{0.5},
  \qquad
  \|x\|_{0.5}=\left(\sum_{j=1}^{31}|x_j|^{1/2}\right)^2.
  \label{eq:breast-cancer-constraint}
\end{equation}
Here $x_{\mathrm{ref}}$ is a reference logistic regression estimate
fitted to the standardized data with an $\ell_2$ penalty on the slope
coefficients and an unpenalized intercept:
\begin{equation}
  x_{\mathrm{ref}}
  =\operatorname*{arg\,min}_{x\in\mathbb{R}^{31}}
  \left\{
    \sum_{i=1}^{n}
    \left[\log\!\left(1+e^{a_i^{\top}x}\right)-y_i a_i^{\top}x\right]
    +\frac{1}{2C}\sum_{j=2}^{31}x_j^2
  \right\},
  \qquad C=1.
  \label{eq:breast-cancer-reference}
\end{equation}
This fit gives $\|x_{\mathrm{ref}}\|_{0.5}\approx511.2354$.
The scaling factor $s$ controls the constraint radius, and we choose
\[
  s\in\{0,0.5,0.75,1,1.25,2\}.
\]
The constraint includes the intercept as well as the slope
coefficients. For $s>0$, the domain is non-convex.
For $s=0$, we use the degenerate baseline $K_0=\{0\}$, with every
chain fixed at the origin.

For each $s>0$, we assign a uniform prior to $x$ on $K_s$ and adopt
the Bernoulli likelihood
\[
  y_i\mid x\sim\operatorname{Bernoulli}
  \!\left(\sigma\left(a_i^{\top}x\right)\right),
  \qquad
  \sigma(t)=\frac{1}{1+e^{-t}},
\]
independently over $i=1,\ldots,n$.
The resulting posterior density is
\begin{equation}
  \pi_s(x)=Z_s^{-1}\exp\left\{-U_{\mathrm{log}}(x)\right\}
  \,\mathbf{1}_{K_s}(x),
  \label{eq:breast-cancer-posterior}
\end{equation}
where $Z_s$ is the normalizing constant and
\begin{equation}
  U_{\mathrm{log}}(x)
  =\sum_{i=1}^{n}
    \left[\log\!\left(1+e^{a_i^{\top}x}\right)-y_i a_i^{\top}x\right].
  \label{eq:breast-cancer-potential}
\end{equation}
This posterior is the distribution targeted by the sampler.
The potential is the full sum of the negative log-likelihood
contributions, without division by $n$ or class weighting.
The quadratic penalty in~\eqref{eq:breast-cancer-reference} is used
only for the reference fit and does not enter the sampling potential.

For each positive $s$, we choose step size
$\eta_s=R_s\times10^{-5}$ and simulate $M=3000$ independent chains
for $N=100000$ iterations, with initial state $x_0^{(c)}=0$ for
every $c=1,\ldots,M$, where the superscript $c$ indexes the chains.
In particular, $\eta_1\approx0.00511235$.
At each iteration $k$, a minibatch of size $b=50$ is drawn uniformly
with replacement, independently across chains and iterations.
Let $I_{k,1}^{(c)},\ldots,I_{k,b}^{(c)}$ denote the sampled indices
for chain $c$, and define the minibatch potential
\begin{equation}
  \widehat U_{\mathrm{log},k}^{(c)}(x)
  :=\frac{n}{b}\sum_{r=1}^{b}
  \left[
    \log\!\left(1+\exp\left(a_{I_{k,r}^{(c)}}^{\top}x\right)\right)
    -y_{I_{k,r}^{(c)}}a_{I_{k,r}^{(c)}}^{\top}x
  \right].
  \label{eq:breast-cancer-minibatch-potential}
\end{equation}
The corresponding stochastic gradient and sampling update are
\begin{align}
  \nabla\widehat U_{\mathrm{log},k}^{(c)}(x)
    &=\frac{n}{b}\sum_{r=1}^{b}
      \left[
        \sigma\!\left(a_{I_{k,r}^{(c)}}^{\top}x\right)
        -y_{I_{k,r}^{(c)}}
      \right]a_{I_{k,r}^{(c)}},
      \label{eq:breast-cancer-stochastic-gradient}\\
  x_{k+1}^{(c)}
    &=\Pi_{K_s}\!\left(
      x_k^{(c)}
      -\eta_s\nabla\widehat U_{\mathrm{log},k}^{(c)}
        \!\left(x_k^{(c)}\right)
      +\sqrt{2\eta_s}\,\xi_{k+1}^{(c)}
    \right),
    \qquad \xi_{k+1}^{(c)}\sim\mathcal{N}(0,I_{31}).
    \label{eq:breast-cancer-recursion}
\end{align}
The Gaussian variables are independent across chains and iterations
and independent of the minibatches.
The factor $n/b$ makes
$\nabla\widehat U_{\mathrm{log},k}^{(c)}(x)$ an unbiased estimator of
$\nabla U_{\mathrm{log}}(x)$.
Here $\Pi_{K_s}$ denotes a Euclidean nearest-point projection onto
$K_s$, with a deterministic selection if a minimizer is not unique.

We evaluate classification performance using weighted accuracy and
the area under the receiver operating characteristic curve (ROC AUC).
Let $\mathcal{I}_+=\{i:y_i=1\}$ and
$\mathcal{I}_-=\{i:y_i=0\}$, with
$n_+=212$ and $n_-=357$.
For chain $c$ at iteration $k$, define the continuous score and
predicted label by
\[
  t_{i,k,s}^{(c)}:=a_i^{\top}x_k^{(c)},
  \qquad
  \widehat y_{i,k,s}^{(c)}
  :=\mathbf{1}\!\left\{\sigma\!\left(t_{i,k,s}^{(c)}\right)
       \ge\tfrac12\right\}.
\]
Thus the classification threshold is $0.5$, with ties assigned to
the malignant class.
We give the two classes equal total weight and define
\begin{equation}
  \mathrm{WA}_{k,s}^{(c)}
  =\frac12\left[
    \frac{1}{n_+}\sum_{i\in\mathcal{I}_+}
      \mathbf{1}\!\left\{\widehat y_{i,k,s}^{(c)}=1\right\}
    +\frac{1}{n_-}\sum_{i\in\mathcal{I}_-}
      \mathbf{1}\!\left\{\widehat y_{i,k,s}^{(c)}=0\right\}
  \right].
  \label{eq:breast-cancer-weighted-accuracy}
\end{equation}
This metric is also known as balanced accuracy.
The ROC AUC is computed from the continuous scores, with half
credit assigned to tied positive--negative pairs:
\begin{equation}
  \mathrm{AUC}_{k,s}^{(c)}
  =\frac{1}{n_+n_-}
    \sum_{i\in\mathcal{I}_+}\sum_{j\in\mathcal{I}_-}
    \left[
      \mathbf{1}\!\left\{t_{i,k,s}^{(c)}>t_{j,k,s}^{(c)}\right\}
      +\frac12\mathbf{1}\!\left\{t_{i,k,s}^{(c)}=t_{j,k,s}^{(c)}\right\}
    \right].
  \label{eq:breast-cancer-auc}
\end{equation}
We first compute each metric separately for each chain and then
average across chains:
\begin{equation}
  \overline{\mathrm{WA}}_{k,s}
    =\frac1M\sum_{c=1}^{M}\mathrm{WA}_{k,s}^{(c)},
  \qquad
  \overline{\mathrm{AUC}}_{k,s}
    =\frac1M\sum_{c=1}^{M}\mathrm{AUC}_{k,s}^{(c)}.
  \label{eq:breast-cancer-mean-metrics}
\end{equation}
Both are in-sample metrics evaluated on the same observations used
to construct the posterior. At the initial state, all scores are
zero and both metrics equal $0.5$.

\begin{figure}[htb]
  \centering
  \begin{subfigure}[t]{0.49\linewidth}
    \centering
    \includegraphics[width=\linewidth]{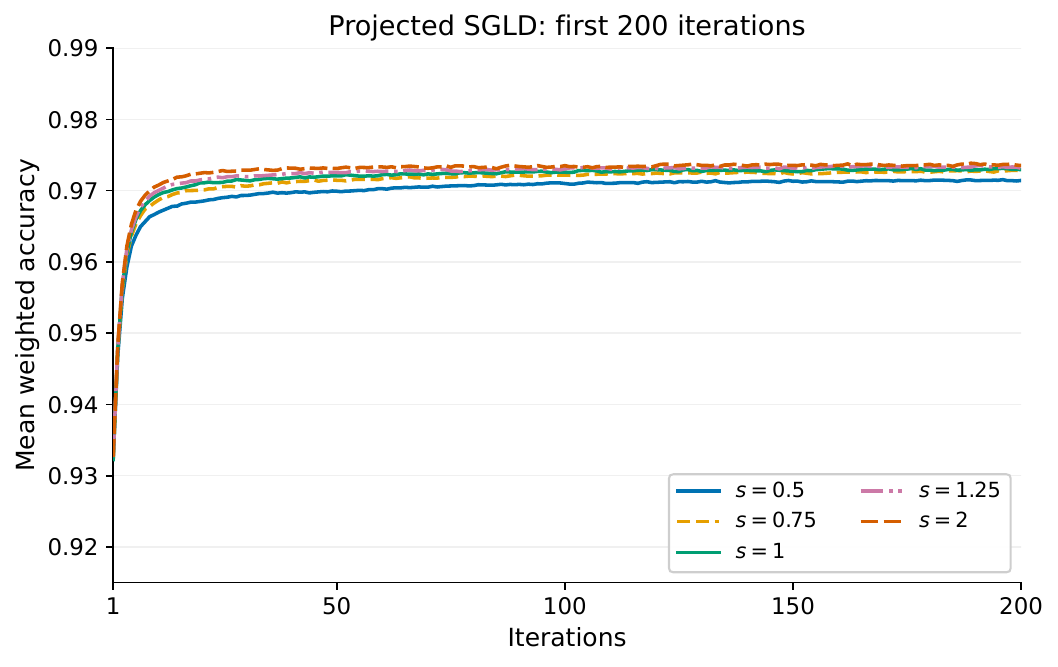}
    \caption{Average weighted accuracy.}
    \label{fig:breast-cancer-weighted-accuracy}
  \end{subfigure}\hfill
  \begin{subfigure}[t]{0.49\linewidth}
    \centering
    \includegraphics[width=\linewidth]{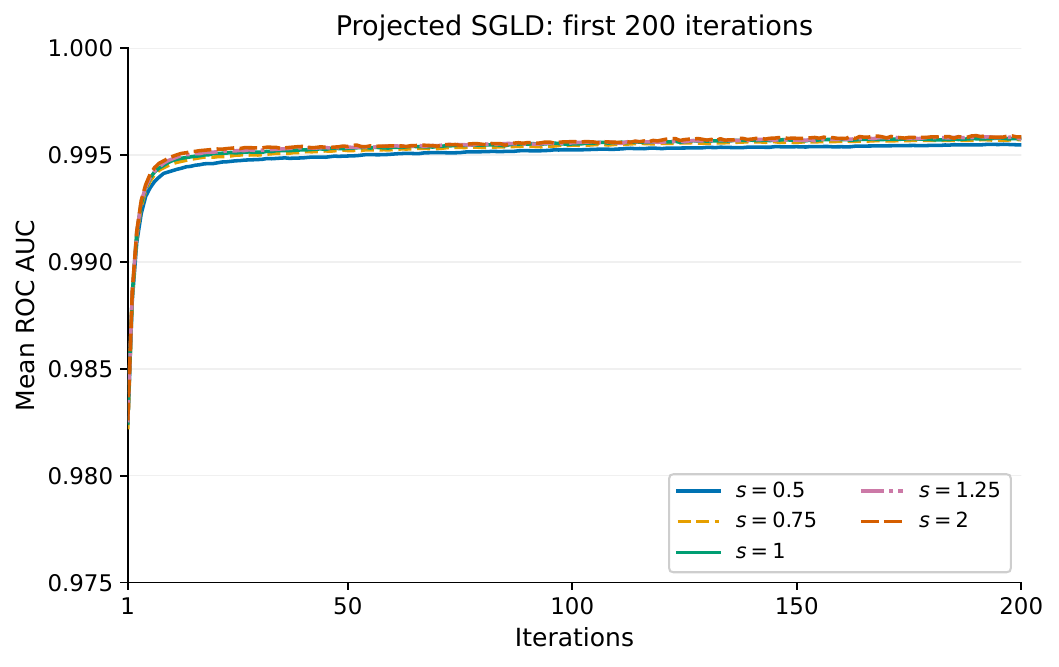}
    \caption{Average ROC AUC.}
    \label{fig:breast-cancer-roc-auc}
  \end{subfigure}
  \caption{Constrained Bayesian logistic regression for
  $s\in\{0.5,0.75,1,1.25,2\}$: in-sample weighted accuracy and
  ROC AUC averaged over 3000 chains during iterations $1$--$200$.}
  \label{fig:breast-cancer-accuracy}
\end{figure}

Figure~\ref{fig:breast-cancer-accuracy} shows the evolution of these
two averages for $s\in\{0.5,0.75,1,1.25,2\}$ over iterations
$1$--$200$. The initial state $k=0$ is omitted from these plots.
For all positive-radius settings, both metrics increase rapidly
during the first few iterations and then improve more gradually.
At iteration $200$, the mean weighted accuracy ranges from
approximately $97.1427\%$ to $97.3534\%$, while the mean ROC AUC
ranges from approximately $0.99547$ to $0.99584$.
The setting $s=0.5$ gives the lowest mean weighted accuracy at this
iteration, whereas the differences among the other settings are
relatively small. The ROC AUC values are close across all five
settings.
Both the target posterior and the step size vary with $s$, so
these comparisons reflect their combined effect.

\begin{figure}[htb]
  \centering
  \includegraphics[width=0.65\linewidth]{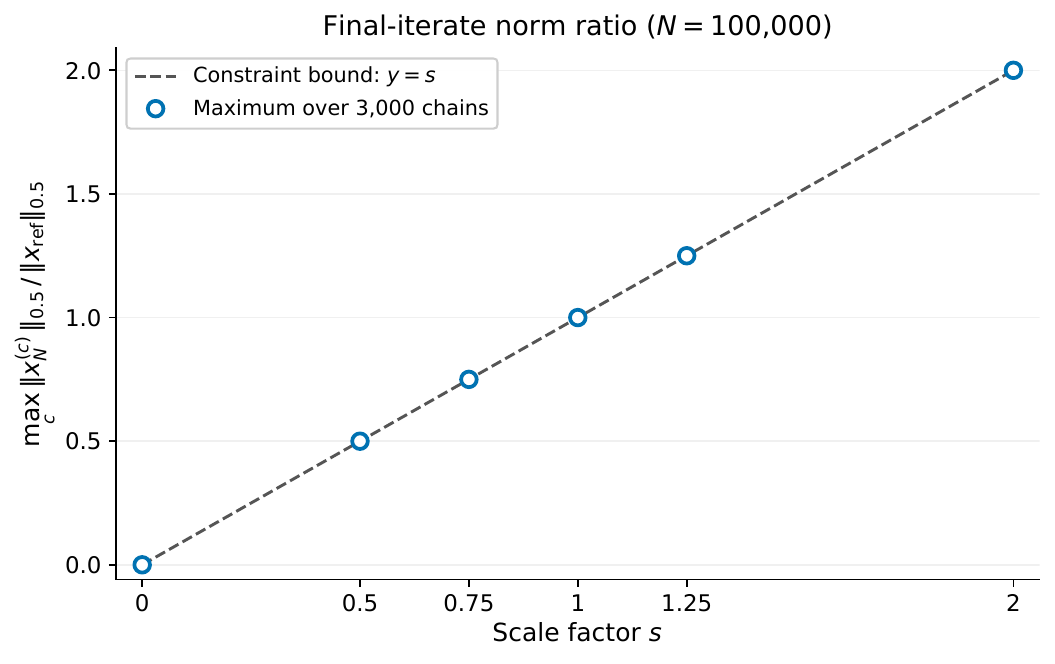}
  \caption{Final constraint satisfaction for the Breast Cancer
  experiment: the largest parameter $\ell_{0.5}$ quasi-norm across
  3000 chains at iteration $100000$, normalized by
  $\|x_{\mathrm{ref}}\|_{0.5}$, compared with the bound $s$.}
  \label{fig:breast-cancer-constraint-check}
\end{figure}

To assess the feasibility of the final samples, we define
\begin{equation}
  q_s:=\max_{1\le c\le M}
 \left\|x_N^{(c)}\right\|_{0.5}/\|x_{\mathrm{ref}}\|_{0.5}.
  \label{eq:breast-cancer-final-norm}
\end{equation}
Figure~\ref{fig:breast-cancer-constraint-check} displays $q_s$ for
all six values of $s$.
For every positive-radius setting, $q_s$ does not exceed $s$ and
nearly attains this upper bound; for the degenerate baseline,
$q_0=0$.
These results verify that all final samples remain within their
prescribed constraint domains.

\subsection{Constrained Bayesian deep learning on the MNIST dataset}
\label{subsec:mnist-experiment}

We consider constrained Bayesian classification of handwritten digits
on the MNIST dataset \cite{lecun1998gradient}. Each observation is a
$28\times28$ grayscale image with a label in $\{0,\ldots,9\}$.
We split the 60000 official training images into $n=55000$ training
images and 5000 validation images by stratified random sampling,
and retain the 10000 official test images for evaluation.
The same split is used for all chains and constraint radii.
Each image is flattened into a vector $a_i\in\mathbb{R}^{784}$
and its pixel values are divided by 255.

We use a fully connected neural network with layer widths
$784$, $32$, $16$, and $10$.
For an input $a\in\mathbb{R}^{784}$, the two hidden layers
and the output logits are defined by
\begin{equation}
  \begin{aligned}
    h_1(a) &= \tanh(W_1a+b_1)\in\mathbb{R}^{32},\\
    h_2(a) &= \tanh(W_2h_1(a)+b_2)\in\mathbb{R}^{16},\\
    f_\theta(a) &= W_3h_2(a)+b_3\in\mathbb{R}^{10},
  \end{aligned}
  \label{eq:mnist-network}
\end{equation}
where $\tanh$ is applied componentwise, and the weight matrices
and bias vectors have dimensions
\[
  \begin{aligned}
    W_1&\in\mathbb{R}^{32\times784},
    & b_1&\in\mathbb{R}^{32},\\
    W_2&\in\mathbb{R}^{16\times32},
    & b_2&\in\mathbb{R}^{16},\\
    W_3&\in\mathbb{R}^{10\times16},
    & b_3&\in\mathbb{R}^{10}.
  \end{aligned}
\]
All entries of these matrices and vectors are concatenated
into the parameter vector $\theta\in\mathbb{R}^{d}$, with
\[
  d=(32\cdot784+32)+(16\cdot32+16)+(10\cdot16+10)=25818.
\]
The output logits are transformed into class probabilities
by the softmax function:
\begin{equation}
  p_{\theta,j}(a)
  =\frac{\exp(f_{\theta,j}(a))}
         {\sum_{\ell=0}^{9}\exp(f_{\theta,\ell}(a))},
  \qquad j=0,\ldots,9.
  \label{eq:mnist-probabilities}
\end{equation}
To obtain a reference parameter $\theta_{\mathrm{ref}}$, we train
the network on the training set using the objective
\begin{equation}
  L_{\mathrm{ref}}(\theta)
  =-\frac1n\sum_{i=1}^{n}\log p_{\theta,y_i}(a_i)
   +\frac{\lambda_{\mathrm{ref}}}{2}\|\theta\|_2^2,
  \qquad \lambda_{\mathrm{ref}}=10^{-4}.
  \label{eq:mnist-reference-objective}
\end{equation}
The quadratic penalty includes both weights and biases.
We use Adam with learning rate $10^{-3}$ and minibatch size 256
for 50 epochs, and select the epoch with the smallest validation
negative log-likelihood, without the penalty term.
This selects epoch 24 and gives
$\|\theta_{\mathrm{ref}}\|_{0.5}\approx2.928997\times10^7$.
The test set is not used to train or select this reference.

We take the constraint domain to be the $\ell_{0.5}$-ball
\begin{equation}
  K_s=\left\{\theta\in\mathbb{R}^{d}:
                  \|\theta\|_{0.5}\le R_s\right\},
  \qquad
  R_s=s\|\theta_{\mathrm{ref}}\|_{0.5},
  \qquad
  \|\theta\|_{0.5}
    =\left(\sum_{j=1}^{d}|\theta_j|^{1/2}\right)^2.
  \label{eq:mnist-constraint}
\end{equation}
We simulate the three settings $s\in\{0.5,1,2\}$.
For each setting, the domain is non-convex and the constraint
applies to all weights and biases.
We assign a uniform prior to $\theta$ on $K_s$ and use the
categorical likelihood with probabilities
\eqref{eq:mnist-probabilities}, independently over the training
observations. The resulting posterior density is
\begin{equation}
  \pi_s(\theta)=Z_s^{-1}\exp\{-U_{\mathrm{NN}}(\theta)\}
                    \,\mathbf{1}_{K_s}(\theta),
  \qquad
  U_{\mathrm{NN}}(\theta)
    =-\sum_{i=1}^{n}\log p_{\theta,y_i}(a_i),
  \label{eq:mnist-posterior}
\end{equation}
where $Z_s$ is the normalizing constant.
The sampling potential is the full sum of the training negative
log-likelihood contributions, without division by $n$.
The quadratic penalty in~\eqref{eq:mnist-reference-objective}
is used only for the reference fit and does not enter this potential.

For each $s$, we use the fixed step size $\eta=10^{-6}$ and
simulate $M=100$ independent chains for $N=10000$ iterations,
with $\theta_0^{(c)}=0$ for every $c=1,\ldots,M$.
At each iteration, a minibatch of size $b=128$ is drawn uniformly
with replacement from the training set, independently across
chains and iterations. Writing $I_{k,r}^{(c)}$ for the sampled
indices, we define
\begin{equation}
  \widehat U_{\mathrm{NN},k}^{(c)}(\theta)
  :=-\frac{n}{b}\sum_{r=1}^{b}
       \log p_{\theta,y_{I_{k,r}^{(c)}}}
                    \!\left(a_{I_{k,r}^{(c)}}\right).
  \label{eq:mnist-minibatch-potential}
\end{equation}
The P-SGLD update is
\begin{equation}
  \theta_{k+1}^{(c)}
  =\Pi_{K_s}\!\left(
      \theta_k^{(c)}
      -\eta\nabla\widehat U_{\mathrm{NN},k}^{(c)}
                  \!\left(\theta_k^{(c)}\right)
      +\sqrt{2\eta}\,\xi_{k+1}^{(c)}
    \right),
  \qquad \xi_{k+1}^{(c)}\sim\mathcal{N}(0,I_d).
  \label{eq:mnist-recursion}
\end{equation}
The Gaussian variables are independent across chains and iterations
and independent of the minibatches. The same random streams are
reused across the three values of $s$ for paired comparisons.
The factor $n/b$ makes the stochastic gradient unbiased for
$\nabla U_{\mathrm{NN}}$.
Here $\Pi_{K_s}$ denotes a Euclidean nearest-point projection onto
$K_s$, with a deterministic selection if a minimizer is not unique.
In the implementation, the projection of a proposal $z$ is computed
numerically with a certified objective gap at most
$10^{-10}\|z\|_2^2/2$.

We evaluate predictive performance on the independent test set
$\{(a_i^{\mathrm{test}},y_i^{\mathrm{test}})\}_{i=1}^{n_{\mathrm{test}}}$,
where $n_{\mathrm{test}}=10000$.
For chain $c$ at iteration $k$, define
$\widehat y_{i,k,s}^{(c)}
:=\operatorname*{arg\,max}_{0\le j\le9}
p_{\theta_k^{(c)},j}(a_i^{\mathrm{test}})$,
with ties resolved by the smallest class label.
The test accuracy and negative log-likelihood (NLL) per image are
\begin{align}
  \mathrm{Acc}_{k,s}^{(c)}
    &=\frac1{n_{\mathrm{test}}}
      \sum_{i=1}^{n_{\mathrm{test}}}
      \mathbf{1}\!\left\{
        \widehat y_{i,k,s}^{(c)}=y_i^{\mathrm{test}}\right\},
      \label{eq:mnist-accuracy}\\
  \mathrm{NLL}_{k,s}^{(c)}
    &=-\frac1{n_{\mathrm{test}}}
      \sum_{i=1}^{n_{\mathrm{test}}}
      \log p_{\theta_k^{(c)},y_i^{\mathrm{test}}}
                    (a_i^{\mathrm{test}}).
      \label{eq:mnist-nll}
\end{align}
Each metric is first computed separately for each chain and then
averaged across chains:
\begin{equation}
  \overline{\mathrm{Acc}}_{k,s}
    =\frac1M\sum_{c=1}^{M}\mathrm{Acc}_{k,s}^{(c)},
  \qquad
  \overline{\mathrm{NLL}}_{k,s}
    =\frac1M\sum_{c=1}^{M}\mathrm{NLL}_{k,s}^{(c)}.
  \label{eq:mnist-mean-metrics}
\end{equation}
Thus the reported curves average the metrics of individual chains,
rather than evaluating an ensemble of their predictive probabilities.

\begin{figure}[htb]
  \centering
  \begin{subfigure}[t]{0.49\linewidth}
    \centering
    \includegraphics[width=\linewidth]{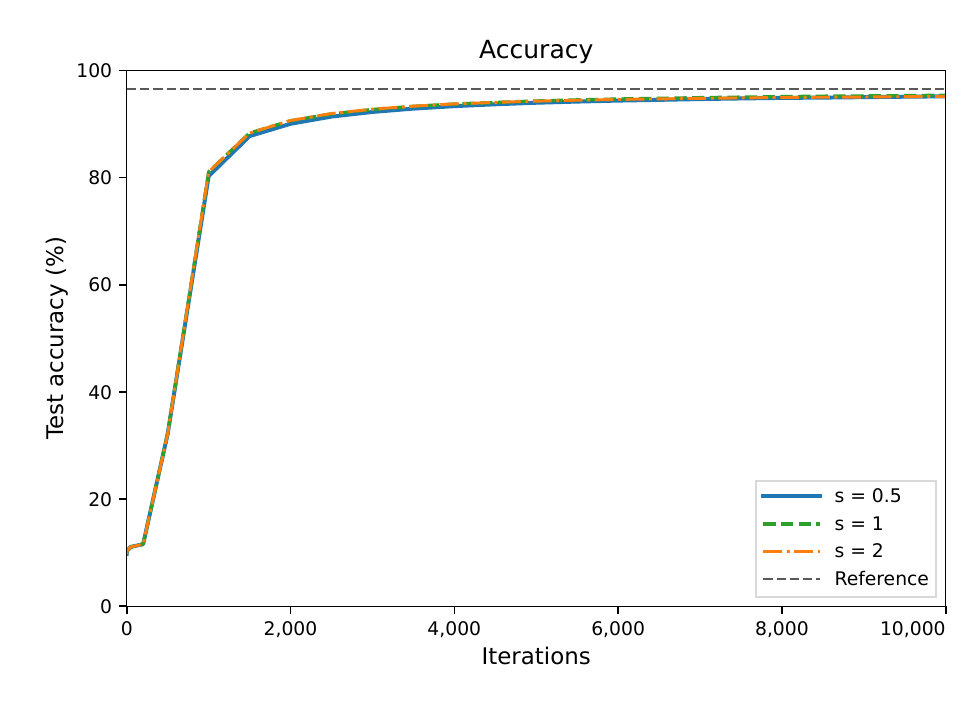}
    \caption{Average test accuracy.}
    \label{fig:mnist-accuracy}
  \end{subfigure}\hfill
  \begin{subfigure}[t]{0.49\linewidth}
    \centering
    \includegraphics[width=\linewidth]{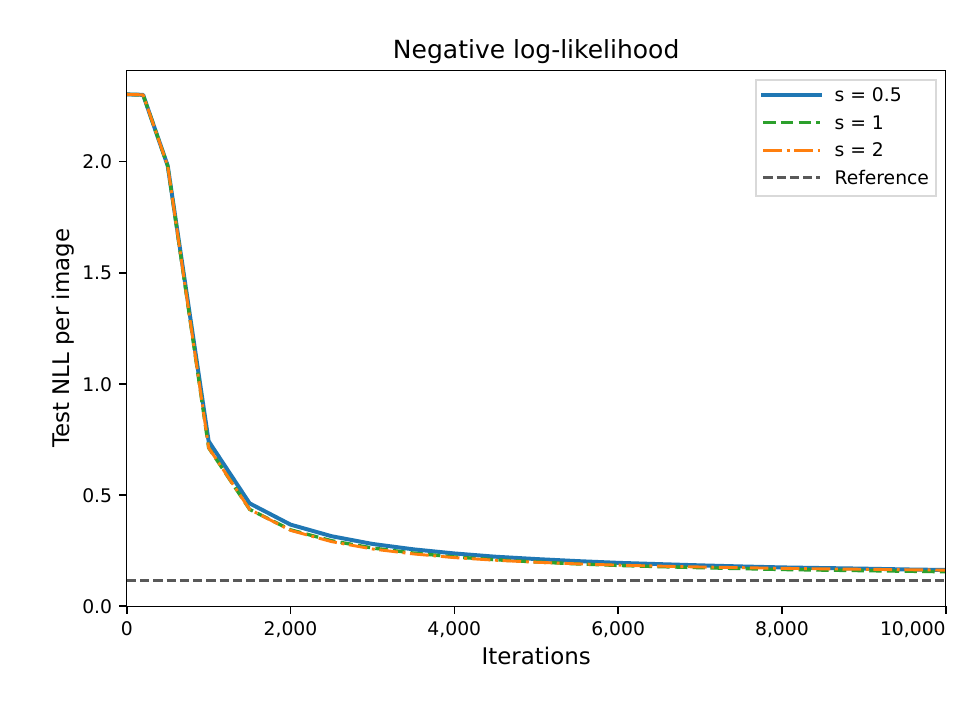}
    \caption{Average test NLL per image.}
    \label{fig:mnist-nll}
  \end{subfigure}
  \caption{Constrained Bayesian deep learning on MNIST for
  $s\in\{0.5,1,2\}$: test accuracy and NLL averaged over 100 chains
  during 10000 iterations with step size $10^{-6}$.
  Horizontal dashed lines indicate the reference model's test metrics.}
  \label{fig:mnist-predictive-performance}
\end{figure}

Figure~\ref{fig:mnist-predictive-performance} shows the evolution
of these averages over the full simulation horizon.
For all three settings, test accuracy increases rapidly and test
NLL decreases rapidly during the early iterations, with more
gradual improvements thereafter.
At iteration $10000$, the mean test accuracies are approximately
$95.1766\%$, $95.3830\%$, and $95.1751\%$, while the corresponding
mean test NLL values are $0.16337$, $0.15539$, and $0.16272$,
in increasing order of $s$.
The three settings give similar final predictive performance,
with $s=1$ attaining the highest mean accuracy and lowest mean NLL.
The horizontal dashed lines show the fixed reference model evaluated
on the same test set: accuracy $96.52\%$ and NLL approximately
$0.11571$.

\begin{figure}[htb]
  \centering
  \includegraphics[width=0.65\linewidth]{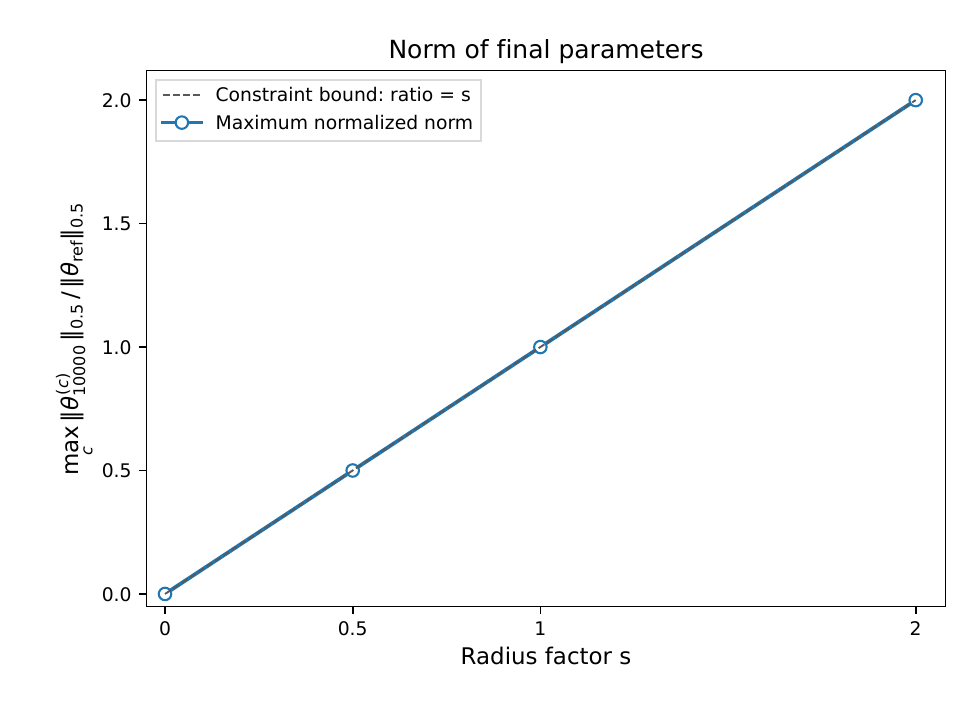}
  \caption{Final constraint satisfaction for the MNIST experiment:
  the largest parameter $\ell_{0.5}$ quasi-norm across 100 chains at
  iteration $10000$, normalized by
  $\|\theta_{\mathrm{ref}}\|_{0.5}$, compared with the bound $s$.
  The origin is the analytical value $q_0=0$ for the degenerate
  constraint $K_0=\{0\}$.}
  \label{fig:mnist-constraint-check}
\end{figure}

To assess the feasibility of the final samples, we define
\begin{equation}
  q_s:=\max_{1\le c\le M}
      \left\|\theta_N^{(c)}\right\|_{0.5}
    /\|\theta_{\mathrm{ref}}\|_{0.5}.
  \label{eq:mnist-final-norm}
\end{equation}
Figure~\ref{fig:mnist-constraint-check} shows that, for each of
the three settings, $q_s$ does not exceed $s$ and nearly attains
this upper bound. All final samples therefore remain within
their prescribed constraint domains.

\section{Conclusion}\label{sec:conclusion}

We study the finite-time convergence guarantees in $\mathcal{W}_{2}$
for projected stochastic gradient Langevin dynamics (P-SGLD), 
which is based on the discretization of reflected Langevin dynamics (RLD)
with stochastic gradients.
Reflected Langevin dynamics on a bounded connected smooth
non-convex domain contracts exponentially in $\mathcal W_2$ with a
multiplicative constant, and strictly over a sufficiently long fixed time
block. The proof uses spectral regularization, positivity of the smoothed
transition densities, and a Neumann transport construction. Projected
stochastic gradient Langevin dynamics inherits a perturbed block contraction
and a quantitative last-iterate $\mathcal W_2$ sampling guarantee. 
The projection
contribution uses a uniform $\mathcal W_1$ weak estimate followed by the
bounded-support comparison with $\mathcal W_2$; sharper direct quadratic
transport estimates could improve this step size exponent. Constants retain
their dependence on geometric and energetic bottlenecks.
We obtain $\widetilde{\mathcal O}(\epsilon^{-4})$ iteration 
and gradient complexities, 
where $\widetilde{\mathcal O}$ hides the dependence on the dimension $d$, 
which is implicit in the most general setting.
Under the additional quantitative geometric and drift assumptions, weighted coupling gives a dimension-independent
contraction rate and explicit dimension-dependent sampling bounds.
With dimension-independent oracle bounds $B,\sigma$,
We obtain
$\widetilde{\mathcal O}(d^2\epsilon^{-4})$ iteration and gradient complexities.
Gradient oracles with weaker
tail conditions provide another direction for further work.
We demonstrate the efficiency of P-SGLD for constrained sampling
on non-convex domains by conducting numerical experiments for constrained Bayesian linear regression, 
constrained Bayesian logistic regression and constrained Bayesian deep learning using real data.



\bibliographystyle{alpha}
\bibliography{bibtex}



\appendix

\section{Technical Proofs}\label{sec:proofs}

\subsection{Proofs for the main results} 

We present here the technical proofs for
the results in Section~\ref{sec:main}.

\subsubsection{A boundary function and extensions}
We first collect the geometric constructions that replace global
nonexpansiveness. The signed distance function also provides a Lyapunov
function for the sum of projection overshoots.
\begin{lemma}[Boundary geometry and extension]\label{lem:geometry}
Under Assumption~\ref{ass:geometry}, there exist $q\in C_b^3(\R^d)$ and a bounded
nonnegative function $\theta:[0,\infty)\to[0,\infty)$ such that
$q\ge0$ on $K$, $q=0$ and $\partial_nq=-1$ on $\partial D$,
$\theta(r)=r$ for $0\le r\le\rho/4$, and
\begin{equation}\label{eq:qprojection}
 q(\mathcal P_K(z))-q(z)=\theta(\dist(z,K)),\qquad z\in\R^d.
\end{equation}
In addition, $q(\mathcal P_K(z))=\max\{q(z),0\}$ and
$\theta(\dist(z,K))=\max\{-q(z),0\}$.
For $j\in\{1,2,3\}$ there are compatible linear extensions
$E:C^j(K)\to C_b^j(\R^d)$ with
\begin{equation}\label{eq:extension}
 Eu=u\text{ on }K,\qquad \|Eu\|_{C^j(\R^d)}\le C_{\rm ext}\|u\|_{C^j(K)}.
\end{equation}
If $u\in C^2(K)$ satisfies $\partial_nu=0$, then
\begin{equation}\label{eq:projectiontest}
 |u(\mathcal P_K(z))-Eu(z)|\le C_{\rm pr}\|u\|_{C^2(K)}\left(\dist(z,K)\right)^2,
 \qquad z\in\R^d.
\end{equation}
The constants $C_{\rm ext}$ and $C_{\rm pr}$ depend only on the boundary
charts and tubular radius $\rho$.
\end{lemma}

\begin{proof}
Let $s:\R^d\to\R$ be the signed distance to $\partial D$ defined in \eqref{eq:signeddistance}.
Thus, $s$ is positive in $D$. The normal coordinates in
Assumption~\ref{ass:geometry} give
\[
 s(p+rn(p))=-r,\qquad p\in\partial D,\quad |r|<\rho.
\]
Choose a smooth odd nondecreasing truncation $\Theta$
equal to the identity on $[-\rho/4,\rho/4]$ and constant on each of
$[\rho/2,\infty)$ and $(-\infty,-\rho/2]$. Define $q=\Theta\circ s$
in the tube and use the corresponding constants outside it. The derivatives
match where the truncation is constant, so $q\in C_b^3$.
For $z\notin K$, every nearest point is on $\partial D$ and
$q(z)=-\Theta(\dist(z,K))$. For $z\in K$, $\mathcal P_K(z)=z$.
Thus \eqref{eq:qprojection} holds with $\theta=\Theta|_{[0,\infty)}$.

An explicit extension is available in normal coordinates. For
$0<r<\rho/8$ define, before multiplication by an exterior cutoff,
\[
 Eu(p+rn(p))=10u(p-rn(p))-20u(p-2rn(p))
                    +15u(p-3rn(p))-4u(p-4rn(p)).
\]
The coefficients $(a_1,a_2,a_3,a_4)=(10,-20,15,-4)$ satisfy
$\sum_{j=1}^4a_j(-j)^m=1$, $m\in\{0,1,2,3\}$.
Hence the normal derivatives of orders zero through three match at $r=0$;
differentiating in the tangential coordinates gives the mixed derivatives.
Use a cutoff equal to one for $r\le\rho/16$ and zero near $r=\rho/8$,
and set the extension to zero farther outside. This construction, together
with $Eu=u$ inside, proves \eqref{eq:extension}.

For $z\in K$, \eqref{eq:projectiontest} follows from $Eu=u$ on $K$.
If $0<r=\dist(z,K)<\rho/16$, then $z=p+rn(p)$, $p=\mathcal P_K(z)$, and
Taylor's formula along this normal segment gives
\begin{equation}\label{eq:normal-extension-taylor}
 Eu(z)-u(p)=r\partial_nu(p)
       +\int_0^r(r-t)n(p)^{\top}D^2Eu(p+tn(p))n(p)\dd t.
\end{equation}
The Neumann condition gives $r\partial_nu(p)=0$ in
\eqref{eq:normal-extension-taylor}. Thus \eqref{eq:extension} implies
\[
 |Eu(z)-u(p)|
 \le\frac{r^2}{2}\left\|D^2Eu\right\|_\infty
 \le\frac{C_{\rm ext}}2\|u\|_{C^2(K)}r^2.
\]
For $r\ge\rho/16$, \eqref{eq:extension} gives
\[
 \left|u(\mathcal P_K(z))-Eu(z)\right|
 \le\|u\|_\infty+\|Eu\|_\infty
 \le\frac{256(1+C_{\rm ext})}{\rho^2}\|u\|_{C^2(K)}r^2.
\]
These estimates prove \eqref{eq:projectiontest}.
\end{proof}

\subsubsection{Neumann regularization and mixing}
The next lemma derives estimates for Lipschitz functions from the bounded-data
regularization estimate. This step makes the eventual error bound uniform
over the dual class defining $\mathcal W_1$.
\begin{lemma}[Regularization of Lipschitz functions]\label{lem:regularization}
There is a constant $C_R$, depending on $d,\beta,D,U$, such that, for every
$g:K\to\R$ with $\Lip(g)\le1$ and $g(x_*)=0$ at a fixed $x_*\in K$,
\begin{align}
 \|P_sg-g\|_\infty&\le C_R\sqrt s,&&0<s\le1,\label{eq:modulus}\\
 \|P_sg\|_{C^2}&\le C_R\left(1+s^{-1/2}\right),&&s>0,\label{eq:smooth2}\\
 \|P_sg\|_{C^3}&\le C_R\left(1+s^{-1}\right),&&s>0,\label{eq:smooth3}\\
 \left\|A^2P_sg\right\|_\infty&\le C_R\left(1+s^{-3/2}\right),&&s>0.\label{eq:smoothtime}
\end{align}
For positive $s$, $P_sg$ satisfies the Neumann boundary condition and belongs
to the domain of $A^2$.
\end{lemma}
\begin{proof}
We use the bounded-data regularization estimate of
Sato et al.~\cite[Lemma~12(i)]{sato2025}. For the fixed inverse temperature it reads
\begin{equation}\label{eq:boundedregularization}
 \|P_sf\|_{C^j}\le C s^{-j/2}\|f\|_\infty,
 \qquad 0<s\le1,\quad j\in\{1,2,3\}.
\end{equation}
Its geometric assumptions are exactly the bounded connected $C^5$ domain and
$C^5$ potential in Assumption~\ref{ass:geometry}. The estimate, stated there for smooth
$f$, extends to continuous $f$ by uniform approximation. More explicitly,
apply it to differences of smooth approximations. The resulting sequence is
Cauchy in each $C^j$ norm for fixed $s>0$, and its uniform limit is $P_sf$
by the Markov contraction property. The Neumann condition passes to this
limit. To identify the generator on $C(K)$, apply It\^o's formula to a
$C^2(K)$ function $u$ satisfying $\partial_nu=0$:
\begin{align*}
 P_hu(x)-u(x)
 =\E_x\left[\int_0^h Au(Y_r)\dd r\right]
   -\E_x\left[\int_0^h\partial_nu(Y_r)\dd\ell_r\right]
 =\int_0^hP_rAu(x)\dd r.
\end{align*}
The boundary integral is zero because its integrand is $\partial_nu$;
strong continuity of $P_r$ on $C(K)$ then gives
\[
 \lim_{h\downarrow0}\left\|\frac{P_hu-u}{h}-Au\right\|_\infty=0.
\]
Thus, $P_sf$ belongs to the generator domain for $s>0$,
$AP_sf=\partial_sP_sf$. By \eqref{eq:basicconstants} and
\eqref{eq:boundedregularization},
\[
 \|AP_sf\|_\infty
 \le(d/\beta+M)\|P_sf\|_{C^2}
 \le Cs^{-1}\|f\|_\infty,\qquad 0<s\le1.
\]
We will show that
\begin{equation}\label{eq:boundedA}
 \begin{aligned}
  \left\|AP_sf\right\|_\infty&\le Cs^{-1}\|f\|_\infty,\\
  \left\|A^2P_sf\right\|_\infty&\le Cs^{-2}\|f\|_\infty,
 \end{aligned}
 \qquad 0<s\le1.
\end{equation}
Let $\mathcal D(A)$ denote the generator domain in $C(K)$. For
$v\in\mathcal D(A)$ and $t>0$, the semigroup identity gives
\[
 \frac{P_\varepsilon P_tv-P_tv}{\varepsilon}
 =P_t\left(\frac{P_\varepsilon v-v}{\varepsilon}\right)
 \longrightarrow P_tAv\quad\text{in }C(K)
 \qquad(\varepsilon\downarrow0).
\]
Consequently, $P_tv\in\mathcal D(A)$ and $AP_tv=P_tAv$.
For $s>0$, let $h=s/2$ and $v=P_hf\in\mathcal D(A)$. Then
\begin{equation}\label{eq:A2factorization}
 AP_sf=AP_hv=P_hAv=P_h(AP_hf)\in\mathcal D(A),
 \qquad A^2P_sf=AP_h(AP_hf),
\end{equation}
because $AP_hf\in C(K)$ and $P_h$ maps $C(K)$ into $\mathcal D(A)$.
This proves $P_sf\in\mathcal D(A^2)$ for every $s>0$. For $0<s\le1$,
applying the bound for $AP_h$ twice in \eqref{eq:A2factorization} yields
\[
 \left\|A^2P_sf\right\|_\infty
 \le Ch^{-1}\left\|AP_hf\right\|_\infty
 \le C^2h^{-2}\|f\|_\infty
 =4C^2s^{-2}\|f\|_\infty.
\]
Increasing $C$ proves \eqref{eq:boundedA}.

To prove \eqref{eq:modulus}, let $q$ be given by Lemma~\ref{lem:geometry} and set
\[
 V_x(y)=e^{-q(y)/\rho}|y-x|^2,\qquad x,y\in K.
\]
At $y\in\partial D$, \eqref{eq:normal} and $\partial_nq=-1$ give
\[
 \partial_n V_x(y)=e^{-q(y)/\rho}
 \left(2\langle y-x,n(y)\rangle+\rho^{-1}|y-x|^2\right)\ge0.
\]
Let $C_V:=\sup_{x,y\in K}|AV_x(y)|<\infty$ and
$q_{\max}:=\sup_{x\in K}q(x)$. It\^o's formula for \eqref{eq:rsde} yields
\begin{align*}
 \E\left[V_x(Y_t^x)\right]
 =\E\left[\int_0^t AV_x(Y_s^x)\dd s\right]
       -\E\left[\int_0^t\partial_nV_x(Y_s^x)\dd\ell_s\right]
 \le C_Vt.
\end{align*}
One may first stop at $\ell_t\le m$ and then let $m\to\infty$;
the drift and stochastic integrands are bounded and the boundary integrand
is nonnegative. Consequently,
\begin{equation}\label{eq:diffusionincrement}
 \sup_{x\in K}\E\left[|Y_t^x-x|^2\right]\le e^{q_{\max}/\rho}C_Vt.
\end{equation}
The Cauchy--Schwarz inequality and $\Lip(g)\le1$ prove
\eqref{eq:modulus}.

Fix $0<s<1/2$, and choose $m$ so that $2^ms\in[1/2,1)$.
The semigroup identity gives the finite telescoping formula
\begin{equation}\label{eq:dyadic}
 P_sg=P_{2^ms}g-\sum_{j=0}^{m-1}
        P_{2^js}\left(P_{2^js}g-g\right),
\end{equation}
Apply \eqref{eq:boundedregularization} and \eqref{eq:modulus} to each
summand. For $k\in\{2,3\}$,
\[
 \|P_sg\|_{C^k}
 \le C L_D+C\sum_{j=0}^{m-1}(2^js)^{-(k-1)/2}
 \le C\left(1+s^{-(k-1)/2}\right).
\]
Here $\|g\|_\infty\le L_D$ by anchoring at $x_*$. Applying the second
estimate of \eqref{eq:boundedA} in the same telescoping formula gives
$\|A^2P_sg\|_\infty\le C(1+s^{-3/2})$.
For $s\ge1/2$, write $P_s=P_{1/2}P_{s-1/2}$ and use the Markov supremum
contraction and \eqref{eq:boundedregularization}--\eqref{eq:boundedA}.
This proves all the asserted bounds.
\end{proof}

The spectral gap and smoothing estimates will be used to compare transition
densities in the quadratic transport argument.
\begin{lemma}[Spectral gap and smoothing]\label{lem:mixing}
The measure \eqref{eq:target} is invariant for $P_t$. Define
\begin{equation}\label{eq:gap}
 \lambda:=\inf_{f\in H^1(D),\Var_\pi(f)>0}
 \frac{\beta^{-1}\int_D|\nabla f|^2\dd\pi}{\Var_\pi(f)}>0.
\end{equation}
There exists some $C<\infty$, depending on $d,\beta,D,U$, such that
\begin{equation}\label{eq:spectralC1}
 \|P_tf-\pi f\|_{C^1}\le Ce^{-\lambda t}\|f\|_{L^2(\pi)},
 \qquad f\in L^2(\pi),\quad t\ge1.
\end{equation}
If $\lambda_N(D)$ is the first positive
Neumann eigenvalue of $-\Delta$ on $D$, then
\begin{equation}\label{eq:gapcomparison}
 \lambda\ge\beta^{-1}e^{-\beta\osc_K U}\lambda_N(D).
\end{equation}
\end{lemma}

\begin{proof}
Write $w:=Z^{-1}e^{-\beta U}$, so that $\mathrm d\pi=w\dd x$ on $D$ and
$\nabla w=-\beta w\nabla U$. For $u,v\in C^2(K)$ with $\partial_nv=0$,
integration by parts applied to $A$ in \eqref{eq:basicconstants} gives
\begin{align}\label{eq:integrationbyparts}
 \int_DuAv\,w\dd x
 &=\beta^{-1}\int_Du\Delta v\,w\dd x
      -\int_Du\langle\nabla U,\nabla v\rangle w\dd x\nonumber\\
 &=\beta^{-1}\int_{\partial D}uw\partial_nv\dd S
      -\beta^{-1}\int_D\langle\nabla u,\nabla v\rangle w\dd x\nonumber\\
 &\quad-\int_Du\left\langle\beta^{-1}\nabla w+w\nabla U,\nabla v\right\rangle\dd x
 =-\beta^{-1}\int_D\langle\nabla u,\nabla v\rangle\dd\pi.
\end{align}
The boundary integral in \eqref{eq:integrationbyparts} vanishes because
$\partial_nv=0$, and the last interior integral vanishes because
$\beta^{-1}\nabla w+w\nabla U=0$.

For $v\in C(K)$ and $t>0$, the semigroup property and
\eqref{eq:boundedregularization}--\eqref{eq:boundedA}
give $P_tv\in C^2(K)$, $\partial_nP_tv=0$, and
$\partial_tP_tv=AP_tv$. Taking $u=1$ and replacing $v$ by $P_tv$ in
\eqref{eq:integrationbyparts} yields
\[
 \frac{\mathrm d}{\mathrm dt}\int_D P_tv\dd\pi
 =\int_D AP_tv\dd\pi
 =-\beta^{-1}\int_D\langle\nabla1,\nabla P_tv\rangle\dd\pi=0.
\]
Strong continuity on $C(K)$ gives
\[
 \left|\int_D P_tv\dd\pi-\int_Dv\dd\pi\right|
 \le\|P_tv-v\|_\infty\longrightarrow0\qquad(t\downarrow0).
\]
Consequently,
\begin{equation}\label{eq:invariance}
 \int_D P_tv\dd\pi=\int_Dv\dd\pi,
 \qquad v\in C(K),\quad t\ge0.
\end{equation}
Continuous functions determine probability measures on the compact set $K$,
so \eqref{eq:invariance} proves $\pi P_t=\pi$.

To prove reversibility, fix $t>0$ and $f,g\in C(K)$, and let
\begin{equation}\label{eq:semigroup-pairing}
 \Phi_t(s)=\int_D(P_sf)(P_{t-s}g)\dd\pi,\qquad 0\le s\le t.
\end{equation}
For $0<s<t$, differentiate \eqref{eq:semigroup-pairing} and apply
\eqref{eq:integrationbyparts} to both generator terms:
\begin{align*}
 \Phi_t'(s)
 &=\int_D(AP_sf)(P_{t-s}g)\dd\pi
       -\int_D(P_sf)(AP_{t-s}g)\dd\pi\\
 &=-\beta^{-1}\int_D\langle\nabla P_{t-s}g,\nabla P_sf\rangle\dd\pi
       +\beta^{-1}\int_D\langle\nabla P_sf,\nabla P_{t-s}g\rangle\dd\pi
 =0.
\end{align*}
The bounds in \eqref{eq:boundedregularization}--\eqref{eq:boundedA}
justify differentiation under the integral on compact subintervals of $(0,t)$.
Strong continuity at $s=0,t$ then gives
\begin{equation}\label{eq:reversibility}
 \int_DfP_tg\dd\pi=\Phi_t(0)=\Phi_t(t)=\int_DgP_tf\dd\pi.
\end{equation}
Jensen's inequality and \eqref{eq:invariance} imply, for $f\in C(K)$,
\[
 \|P_tf\|_{L^2(\pi)}^2
 \le\int_D P_t(|f|^2)\dd\pi
 =\int_D|f|^2\dd\pi=\|f\|_{L^2(\pi)}^2.
\]
Density of $C(K)$ in $L^2(\pi)$ therefore extends $P_t$ to a strongly
continuous contraction on $L^2(\pi)$, and \eqref{eq:reversibility} extends
to all $f,g\in L^2(\pi)$. Thus, $P_t$ is self-adjoint on $L^2(\pi)$.

For centered $f\in C(K)$, \eqref{eq:invariance} gives $\pi P_tf=0$.
Taking $u=v=P_tf$ in \eqref{eq:integrationbyparts} and using
\eqref{eq:gap}, we obtain, for $t>0$,
\begin{equation}\label{eq:L2dissipation}
 \frac{\mathrm d}{\mathrm dt}\|P_tf\|_{L^2(\pi)}^2
 =-2\beta^{-1}\int_D|\nabla P_tf|^2\dd\pi
 \le-2\lambda\|P_tf\|_{L^2(\pi)}^2.
\end{equation}
Multiplying \eqref{eq:L2dissipation} by $e^{2\lambda t}$ gives
$\frac{\mathrm d}{\mathrm dt}\left(e^{2\lambda t}\|P_tf\|_{L^2(\pi)}^2\right)\le0$.
Integration over $[s,t]$, followed by $s\downarrow0$ and strong continuity, gives
\begin{equation}\label{eq:L2decay}
 \|P_tf\|_{L^2(\pi)}\le e^{-\lambda t}\|f\|_{L^2(\pi)},\qquad \pi f=0.
\end{equation}
The $L^2(\pi)$ contraction and density extend \eqref{eq:L2decay} to every
centered $f\in L^2(\pi)$.
The bounded connected smooth domain has the Neumann Poincar\'e inequality
with $\lambda_N(D)>0$. If $\mu$ is normalized Lebesgue measure on $D$
and $w_0=\mathrm d\pi/\mathrm d\mu$, then
\[
 \Var_\pi(f)\le\left(\sup_{x\in K}w_0(x)\right)\Var_\mu(f)
 \le\frac{\sup_{x\in K}w_0(x)}{\lambda_N(D)\inf_{x\in K}w_0(x)}
                  \int_D|\nabla f|^2\dd\pi.
\]
Since $\sup w_0/\inf w_0=e^{\beta\osc_K U}$, this proves
\eqref{eq:gapcomparison} and the positivity in \eqref{eq:gap}.

We next obtain the bounded map $P_{1/2}:L^2(\pi)\to C(K)$ directly
from \eqref{eq:boundedregularization}. The boundary charts give constants
$r_*,v_*>0$ such that
$\pi(B(x,r)\cap K)\ge v_*r^d$ for $x\in K$ and $0<r\le r_*$.
For a Lipschitz $u$, integrate $|u|^2$ over a ball around a point where
$|u|$ attains its maximum, with radius
$\min\{r_*,\|u\|_\infty/(2\Lip(u))\}$. It follows that
\begin{equation}\label{eq:interpolation}
 \|u\|_\infty\le C\left(\|u\|_2+
        \Lip(u)^\vartheta\|u\|_2^{1-\vartheta}\right),
 \qquad \vartheta=\frac d{d+2},
\end{equation}
where $\|\cdot\|_2=\|\cdot\|_{L^2(\pi)}$.
The $C^1$ extension in \eqref{eq:extension} implies
$\Lip(u)\le C\|u\|_{C^1}$ even when $D$ is non-convex.
Thus \eqref{eq:boundedregularization}, \eqref{eq:interpolation}, and
$L^2$ contraction imply, for continuous $f$ and $0<s\le1$,
\[
 \|P_sf\|_\infty\le C\left(\|f\|_2+
       s^{-\vartheta/2}\|f\|_\infty^\vartheta\|f\|_2^{1-\vartheta}\right).
\]
For $f\ne0$, let $m(t):=\max\{1,\|P_tf\|_\infty/\|f\|_2\}$. Then
$m(t)\le C(t/2)^{-\vartheta/2}m(t/2)^\vartheta$.
Iteration yields
\[
 \log m(t)\le\sum_{j=1}^n\vartheta^{j-1}
  \left(\log C+\frac\vartheta2(j\log2-\log t)\right)
       +\vartheta^n\log m(t/2^n).
\]
The last term tends to zero by the Markov supremum contraction. The two
geometric series converge and show
\begin{equation}\label{eq:ultra}
 \|P_tf\|_\infty\le C t^{-d/4}\|f\|_2,\qquad 0<t\le1.
\end{equation}
Approximation extends this inequality to $L^2(\pi)$.

For $t\ge1$ and $f\in L^2(\pi)$, split the semigroup into intervals
$1/4,t-1/2,1/4$. Apply \eqref{eq:boundedregularization},
\eqref{eq:L2decay}, and \eqref{eq:ultra}, respectively, to obtain
\[
 \left\|P_tf-\pi f\right\|_{C^1}
 \le C\left\|P_{t-1/4}(f-\pi f)\right\|_\infty
 \le Ce^{-\lambda(t-1/2)}\|f-\pi f\|_2
 \le Ce^{-\lambda(t-1/2)}\|f\|_2.
\]
Absorbing $e^{\lambda/2}$ into $C$ proves \eqref{eq:spectralC1}.
\end{proof}

The following transport construction turns an $L^2$ density difference into
a $\mathcal W_2$ estimate. Its flux is extended by zero to $\R^d$, so the
estimate uses the Euclidean transport cost even when $D$ is non-convex.
\begin{lemma}[Transport between positive densities]\label{lem:transport}
Let $f,g\in L^\infty(\pi)$ satisfy $\pi f=\pi g=1$ and $f,g\ge m_0>0$.
Then
\begin{equation}\label{eq:transport}
 \mathcal W_2(f\pi,g\pi)
 \le\frac{\|f-g\|_{L^2(\pi)}}{\sqrt{m_0\beta\lambda}}.
\end{equation}
\end{lemma}
\begin{proof}
Let $r=f-g$. On the mean-zero subspace of $H^1(D)$ the gradient norm is
complete and controls the $L^2(\pi)$ norm by \eqref{eq:gap}. The Riesz
representation theorem therefore gives a mean-zero $\phi\in H^1(D)$ with
\begin{equation}\label{eq:transportpoisson}
 \int_D\langle\nabla\phi,\nabla v\rangle\dd\pi
       =\int_Drv\dd\pi,\qquad v\in H^1(D).
\end{equation}
Constants are also admissible because $\pi r=0$. Taking $v=\phi$ and using
the Cauchy--Schwarz inequality and \eqref{eq:gap} gives
\begin{equation}\label{eq:transportenergy}
 \int_D|\nabla\phi|^2\dd\pi
       \le(\beta\lambda)^{-1}\|r\|_{L^2(\pi)}^2.
\end{equation}
Write $w=Z^{-1}e^{-\beta U}$ on $D$. For $s\in[0,1]$, define densities
and currents on $\R^d$ by
\[
 \varrho_s=\{(1-s)f+sg\}w\1_D,
 \qquad J_s=-w\nabla\phi\1_D.
\]
For every $v\in C_c^\infty(\R^d)$, \eqref{eq:transportpoisson} implies
\[
 \frac{\mathrm d}{\mathrm ds}\int_{\R^d}v\varrho_s\dd x
   =-\int_Dvr\dd\pi
   =\int_{\R^d}\langle\nabla v,J_s\rangle\dd x.
\]
Thus the continuity equation holds on all of $\R^d$, including the zero
boundary flux encoded by \eqref{eq:transportpoisson}. Moreover,
\[
 \int_0^1\int_{\R^d}\frac{|J_s|^2}{\varrho_s}\dd x\dd s
 =\int_0^1\int_D\frac{|\nabla\phi|^2}{(1-s)f+sg}\dd\pi\dd s
 \le m_0^{-1}\int_D|\nabla\phi|^2\dd\pi.
\]
Let $\Omega$ be a closed Euclidean ball whose interior contains $K$.
The curve $s\mapsto\varrho_s\dd x$ is narrowly
continuous, its endpoints are $f\pi,g\pi$, and the zero-extended current
satisfies the weak continuity equation on $\Omega$ with finite action.
By the Benamou--Brenier formula~\cite{benamou2000} in the measure
formulation of Santambrogio~\cite[Theorem~5.28]{santambrogio2015},
the squared Wasserstein distance on the compact convex set $\Omega$ is the
minimum action over all such curves and currents. Evaluating the action at
$(\varrho_s,J_s)$ and using \eqref{eq:transportenergy} gives
\[
 \mathcal W_2^2(f\pi,g\pi)
 \le\int_0^1\int_{\R^d}\frac{|J_s|^2}{\varrho_s}\dd x\dd s
 \le\frac{\|f-g\|_{L^2(\pi)}^2}{m_0\beta\lambda}.
\]
Here the quotient is set to zero where both numerator and denominator
vanish. The transport cost on $\Omega$ is the same Euclidean cost as in
\eqref{eq:wasserstein}, which proves \eqref{eq:transport}.
\end{proof}

\subsubsection{Proof of the \texorpdfstring{$\mathcal W_2$}{W2} contraction}
\label{sec:W2contraction-proof}
\begin{proof}[Proof of Theorem~\ref{theorem:W2contraction}]
We first establish contraction for large times. By \eqref{eq:ultra},
evaluation of $P_{1/2}f$ at any $x\in K$ is a bounded linear functional on
$L^2(\pi)$. Its Riesz representative is a density $k_{1/2}(x,\cdot)$.
The representative is nonnegative and integrates to one because $P_t$ is
Markov. The $C^1$ estimate \eqref{eq:boundedregularization}, after splitting
the time interval into two equal pieces and applying \eqref{eq:ultra},
also gives
\[
 \left\|k_{1/2}(x,\cdot)-k_{1/2}(y,\cdot)\right\|_2\le C|x-y|.
\]
Here and below $\|\cdot\|_2$ denotes the $L^2(\pi)$ norm. Thus the densities
depend continuously on $x$ as $L^2$ vectors, including $x\in\partial D$.
Reversibility and \eqref{eq:L2decay} imply, for $s\ge1/2$,
\begin{equation}\label{eq:kerneldensitydecay}
 \|k_s(x,\cdot)-1\|_2\le C_0e^{-\lambda(s-1/2)},
 \qquad C_0=\max\left\{1,\sup_{x\in K}\left\|k_{1/2}(x,\cdot)-1\right\|_2\right\}.
\end{equation}
The semigroup identity provides a continuous version of the kernel for
$t\ge1$:
\[
 k_t(x,y)=\int_D k_{t/2}(x,z)k_{t/2}(y,z)\,\pi(\mathrm dz).
\]
Subtract one and apply the Cauchy--Schwarz inequality in this identity.
By \eqref{eq:kerneldensitydecay},
\begin{equation}\label{eq:kernellower}
 |k_t(x,y)-1|\le C_0^2e^{-\lambda(t-1)},\qquad t\ge1.
\end{equation}
In particular $k_t(x,y)\ge1/2$ for
$t\ge t_0:=1+\lambda^{-1}\log(2C_0^2)$.

The bounded-data estimate \eqref{eq:boundedregularization}, the extension
bound \eqref{eq:extension}, and \eqref{eq:ultra}, applied to
$P_{1/2}=P_{1/4}P_{1/4}$, show that the following constant is finite:
\begin{equation}\label{eq:kernellipschitzconstant}
 C_K:=e^{\lambda/2}
       \sup_{\|f\|_{L^2(\pi)}\le1}\Lip(P_{1/2}f).
\end{equation}
For $t\ge1$, the semigroup property and \eqref{eq:L2decay} imply
\[
 \Lip(P_tf)
 \le e^{-\lambda/2}C_K
           \left\|P_{t-1/2}(f-\pi f)\right\|_{L^2(\pi)}
 \le C_Ke^{-\lambda t}\|f\|_{L^2(\pi)}.
\]
By $L^2$ duality, this gives
\begin{equation}\label{eq:kernellipschitz}
 \left\|k_t(x,\cdot)-k_t(y,\cdot)\right\|_2
       \le C_Ke^{-\lambda t}|x-y|,\qquad t\ge1.
\end{equation}
Let $f_t,g_t$ be the densities of $\mu P_t,\nu P_t$ relative to $\pi$.
They are at least $1/2$ for $t\ge t_0$. For any coupling $\gamma$ of
$\mu,\nu$, \eqref{eq:kernellipschitz} and the triangle inequality for the
$L^2$ integral give
\[
 \left\|f_t-g_t\right\|_2
 \le\int_{K\times K}\|k_t(x,\cdot)-k_t(y,\cdot)\|_2\dd\gamma
 \le C_Ke^{-\lambda t}
       \left(\int_{K\times K}|x-y|^2\dd\gamma\right)^{1/2}.
\]
Taking the infimum over $\gamma$ and applying Lemma~\ref{lem:transport} with
$m_0=1/2$ proves
\begin{equation}\label{eq:largeW2}
 \mathcal W_2(\mu P_t,\nu P_t)
 \le C_K\sqrt{2/(\beta\lambda)}\,e^{-\lambda t}\mathcal W_2(\mu,\nu),
 \qquad t\ge t_0.
\end{equation}

To cover the remaining bounded time interval, couple two solutions of
\eqref{eq:rsde} with the same Brownian motion. Write these solutions as
$Y_t^x,Y_t^y$, their regulators as $\ell_t^x,\ell_t^y$, and set
\[
 V(x,y):=e^{-\kappa\{q(x)+q(y)\}}|x-y|^2,\qquad \kappa=1/\rho.
\]
For $x\in\partial D$, \eqref{eq:normal} implies
\[
 \partial_{n_x}V(x,y)=e^{-\kappa(q(x)+q(y))}
       \left\{2\langle x-y,n(x)\rangle+\kappa|x-y|^2\right\}\ge0.
\]
Interchanging $x,y$ gives $\partial_{n_y}V\ge0$ on the other boundary.
Let $L_a$ be a Euclidean Lipschitz constant for $a=-\nabla U$ on $K$.
Such a constant exists by the assumed extension of $U$ to a neighborhood.
For the common-noise interior generator $\mathscr A$, direct differentiation
gives
\begin{align*}
 \frac{\mathscr AV(x,y)}{e^{-\kappa(q(x)+q(y))}}
 &=2\langle x-y,a(x)-a(y)\rangle\\
 &\quad+|x-y|^2\left[-\kappa\{Aq(x)+Aq(y)\}
       +\frac{\kappa^2}{\beta}|\nabla q(x)+\nabla q(y)|^2\right]\\
 &\le C_S|x-y|^2,
\end{align*}
where $C_S$ is defined in \eqref{eq:contractionconstants}.
The common-noise directional derivatives of $|x-y|^2$ are zero; this
accounts for the absence of cross terms in this calculation.
It\^o's formula, retaining the boundary terms, yields
\begin{align*}
 \E\left[V(Y_t^x,Y_t^y)\right]
 &=V(x,y)+\E\left[\int_0^t\mathscr AV(Y_s^x,Y_s^y)\dd s\right]\\
 &\quad-\E\left[\int_0^t\partial_{n_x}V(Y_s^x,Y_s^y)\dd\ell_s^x\right]
       -\E\left[\int_0^t\partial_{n_y}V(Y_s^x,Y_s^y)\dd\ell_s^y\right]\\
 &\le V(x,y)+C_S\int_0^t\E\left[V(Y_s^x,Y_s^y)\right]\dd s.
\end{align*}
Localizing the regulators and then using boundedness of $V$ justifies the
expectations. Gr\"onwall's inequality and $0\le q\le q_{\max}$ give
\begin{equation}\label{eq:shortW2}
 \mathcal W_2(\mu P_t,\nu P_t)
 \le e^{\kappa q_{\max}+C_St/2}\mathcal W_2(\mu,\nu),\qquad t\ge0,
\end{equation}
after integrating over any initial coupling.
With the choice of $A_2$ in \eqref{eq:contractionconstants},
\eqref{eq:largeW2} and \eqref{eq:shortW2} prove
\eqref{eq:longcontraction} on $[t_0,\infty)$ and $[0,t_0]$, respectively.
The definition of $\tau$ proves \eqref{eq:strictblock}.
\end{proof}

\subsubsection{Projection overshoots and the one-step error}

The signed distance function turns the projection correction into a
one-dimensional reflection. This gives an occupation bound on every time
interval, including intervals whose length tends to zero with the step size.
\begin{lemma}[Squared overshoot occupation]\label{lem:overshoot}
For \eqref{eq:exactchain}, define
\[
 \delta_k:=\eta a(Z_k)+\sqrt{2\eta/\beta}\,\xi_{k+1},
 \qquad r_k:=\dist\left(Z_k+\delta_k,K\right).
\]
There is $C_O<\infty$, depending only on $q,\rho,M,d,\beta$, such that, for
$0<\eta\le1/2$, integers $l\ge0$, $n\ge1$, and $h=n\eta$,
\begin{align}
 \sum_{k=l}^{l+n-1}\E\left[\theta(r_k)\right]&\le C_O\left(\sqrt h+h\right),
       \label{eq:overshootfirst}\\
 \sum_{k=l}^{l+n-1}\E\left[r_k^2\right]&\le C_O\sqrt\eta\,\left(\sqrt h+h\right),
       \label{eq:overshootsecond}
\end{align}
where the expectations above are conditional on $Z_l$.
\end{lemma}

\begin{proof}
By time homogeneity it suffices to start at $l=0$. Let
$\mathcal F_k:=\sigma(Z_0,\xi_1,\ldots,\xi_k)$ and define
\[
 h_k:=q(Z_k+\delta_k)-q(Z_k),\quad
 d_k:=\E[h_k\mid\mathcal F_k],\quad
 \mathcal M_j:=\sum_{k=0}^{j-1}(h_k-d_k),\quad
 L_j=\sum_{k=0}^{j-1}\theta(r_k),
\]
with the convention that empty sums are zero. Taylor's formula and the global bounds on $\nabla q,D^2q$
give
\begin{align}\label{eq:qincrementmoments}
 |d_k|&\le\eta\|\nabla q\|_\infty M
   +\frac12\|D^2q\|_\infty\left(\eta^2M^2+2d\eta/\beta\right)\le C\eta,\\
 \E\left[(h_k-d_k)^2\mid\mathcal F_k\right]
 &\le\E\left[h_k^2\mid\mathcal F_k\right]
 \le\|\nabla q\|_\infty^2\left(\eta^2M^2+2d\eta/\beta\right)
 \le C\eta.\nonumber
\end{align}
Lemma~\ref{lem:geometry} gives the scalar recursion
$q(Z_{k+1})=\max\{q(Z_k)+h_k,0\}$.
Thus, by induction,
\begin{equation}\label{eq:scalarreflection}
 q(Z_j)=q(Z_0)+\mathcal M_j+\sum_{k=0}^{j-1}d_k+L_j,
 \qquad
 L_n=\max_{0\le j\le n}
       \left(-q(Z_0)-\mathcal M_j-\sum_{k=0}^{j-1}d_k\right)_+.
\end{equation}
Here $z_+=\max\{z,0\}$. Since $q(Z_0)\ge0$, Doob's $L^2$ maximal
inequality and \eqref{eq:qincrementmoments} imply
\[
 \E[L_n]\le\E\left[\max_{0\le j\le n}\left|\mathcal M_j\right|\right]+Ch
 \le2\left(\E\left[\left|\mathcal M_n\right|^2\right]\right)^{1/2}+Ch
 \le C\left(\sqrt h+h\right).
\]
This proves \eqref{eq:overshootfirst}, uniformly in the starting point.

We next compare the first two moments of a single overshoot. Let
$G\sim\mathcal N(0,1)$. For $t,u,v\ge0$, shifting the Gaussian density gives
\[
\Pp(G>t+u+v)\le e^{-v^2/2}\Pp(G>t+u).
\]
Integrating this inequality and using Tonelli's theorem yields
\begin{equation}\label{eq:gaussianexcess}
 \E\left[(G-t)_+^2\right]
 =2\int_0^\infty\int_0^\infty\Pp(G>t+u+v)\dd u\dd v
 \le\sqrt{2\pi}\,\E\left[(G-t)_+\right].
\end{equation}
Fix $x\in K$, and let
$\delta=\eta a(x)+\sqrt{2\eta/\beta}\,\xi$ and
$r=\dist(x+\delta,K)$. Taylor's formula gives
\begin{equation}\label{eq:qgaussianlinearization}
 \begin{aligned}
 q(x+\delta)&=H+R,\qquad
       |R|\le\frac12\left\|D^2q\right\|_\infty|\delta|^2,\\
 H&=q(x)+\eta\langle\nabla q(x),a(x)\rangle
      +\sqrt{2\eta/\beta}\langle\nabla q(x),\xi\rangle.
 \end{aligned}
\end{equation}
The Gaussian variable $H$ has mean $m\ge-C\eta$ and standard deviation
$s\le C\sqrt\eta$. Write $m=m_+-m_-$, where $m_\pm\ge0$ and
$m_-\le C\eta$. Applying \eqref{eq:gaussianexcess} to $(m_++sG)_-$,
with $z_-=\max\{-z,0\}$, gives
\begin{equation}\label{eq:linearnegativepart}
 \E\left[H_-^2\right]
 \le2\E\left[(m_++sG)_-^2\right]+2m_-^2
 \le C\sqrt\eta\,\E[H_-]+C\eta^2.
\end{equation}
For $s=0$ this follows directly from $H_-\le C\eta$.
Since $\theta(r)=q(x+\delta)_-$, \eqref{eq:qgaussianlinearization} implies
\[
 |\theta(r)-H_-|\le|R|,\qquad
 \E[|R|]\le C\eta,\qquad \E[R^2]\le C\eta^2,
\]
where we used $\E[|\delta|^2]\le C\eta$ and
$\E[|\delta|^4]\le C\eta^2$. Combining these bounds with
\eqref{eq:linearnegativepart} yields
\[
 \E\left[\left(\theta(r)\right)^2\right]\le2\E\left[H_-^2\right]+2\E\left[R^2\right]
 \le C\sqrt\eta\,\E\left[\theta(r)\right]+C\eta^{3/2}.
\]
If $r\le\rho/4$, then $\theta(r)=r$. If $r>\rho/4$, then
$r\le|\delta|$ and $r^2\le16\rho^{-2}|\delta|^4$. Consequently,
\begin{equation}\label{eq:overshootconditional}
 \E\left[r^2\right]\le\E\left[\left(\theta(r)\right)^2\right]+16\rho^{-2}\E\left[|\delta|^4\right]
       \le C\sqrt\eta\,\E\left[\theta(r)\right]+C\eta^{3/2}.
\end{equation}
Apply \eqref{eq:overshootconditional} conditionally at each step and sum.
Together with \eqref{eq:overshootfirst}, this gives
\[
 \sum_{k=0}^{n-1}\E\left[r_k^2\right]
 \le C\sqrt\eta\sum_{k=0}^{n-1}\E\left[\theta(r_k)\right]+Cn\eta^{3/2}
 \le C\sqrt\eta\left(\sqrt h+h\right),
\]
which proves \eqref{eq:overshootsecond} and its conditional version.
\end{proof}

Neumann test functions eliminate the linear term of the projection
correction. The remaining quadratic correction is precisely the quantity
estimated in Lemma~\ref{lem:overshoot}.
\begin{lemma}[Local weak comparison]\label{lem:local}
If $u\in C^3(K)$ satisfies $\partial_nu=0$, then, for $x\in K$ and
$0<\eta\le \eta_0$,
\begin{align}
 &\left|Q_\eta u(x)-u(x)-\eta Au(x)\right|
 \nonumber
 \\
 &\le C_L\eta^{3/2}\|u\|_{C^3}
    +C_{\rm pr}\|u\|_{C^2}\E\left[\left(\dist\left(x+\eta a(x)+\sqrt{2\eta/\beta}\,\xi,K\right)\right)^2\right].\label{eq:localQ}
\end{align}
If also $u$ belongs to the domain of $A^2$, then
\begin{equation}\label{eq:localP}
 \left\|P_\eta u-u-\eta Au\right\|_\infty\le\frac12\eta^2\left\|A^2u\right\|_\infty.
\end{equation}
One may take
\begin{equation}\label{eq:localconstant}
 \begin{aligned}
 C_L&:=\frac12M^2+4C_{\rm ext}
               \left\{M^3+(2/\beta)^{3/2}m_{3,d}\right\},\\
 m_{3,d}&:=\E[|\xi|^3]
       =2^{3/2}\frac{\Gamma((d+3)/2)}{\Gamma(d/2)},
       \qquad \xi\sim\mathcal N(0,I_d).
 \end{aligned}
\end{equation}
Here $C_{\rm ext}$ and $C_{\rm pr}$ are from Lemma~\ref{lem:geometry}.
\end{lemma}

\begin{proof}
Let $\delta=\eta a(x)+\sqrt{2\eta/\beta}\,\xi$. The norm convention and
\eqref{eq:extension} give
\[
 \sup_{z\in\R^d,|v|\le1}
       \left|D^3Eu(z)[v,v,v]\right|
 \le6\|Eu\|_{C^3}\le6C_{\rm ext}\|u\|_{C^3}.
\]
Taylor's formula for $Eu$ therefore gives
\[
 Eu(x+\delta)=u(x)+\langle\nabla u(x),\delta\rangle
       +\frac12\delta^{\top}D^2u(x)\delta+\mathcal R,
 \qquad |\mathcal R|\le C_{\rm ext}\|u\|_{C^3}|\delta|^3.
\]
For $0<\eta\le1$, the inequality $(r+s)^3\le4(r^3+s^3)$ for $r,s\ge0$ gives
\begin{equation}\label{eq:gaussianthirdmoment}
 \E[|\delta|^3]
 \le4\eta^{3/2}\left\{M^3+(2/\beta)^{3/2}m_{3,d}\right\}.
\end{equation}
The identities $\E[\delta]=\eta a(x)$ and
$\E\left[\delta\delta^{\top}\right]=2\eta\beta^{-1}I_d+\eta^2a(x)a(x)^{\top}$,
where $I_d$ is the $d\times d$ identity matrix, imply
\[
 |\E\left[Eu(x+\delta)\right]-u(x)-\eta Au(x)|
 \le\frac12\eta^2M^2\left\|D^2u\right\|_\infty
       +C_{\rm ext}\|u\|_{C^3}\E\left[|\delta|^3\right]
 \le C_L\eta^{3/2}\|u\|_{C^3}.
\]
The last inequality uses \eqref{eq:gaussianthirdmoment},
\eqref{eq:localconstant}, and $\eta^2\le\eta^{3/2}$.
Apply \eqref{eq:projectiontest} to bound the difference between
$u(\mathcal P_K(x+\delta))$ and $Eu(x+\delta)$; this proves \eqref{eq:localQ}.
For \eqref{eq:localP}, let $u$ belong to the domain of $A^2$.
Integrating $\frac{\mathrm d}{\mathrm ds}P_su=P_sAu$ and
$\frac{\mathrm d}{\mathrm dt}P_tAu=P_tA^2u$ gives
\begin{equation}\label{eq:localP-integral}
 P_\eta u-u-\eta Au
 =\int_0^\eta(P_sAu-Au)\dd s
 =\int_0^\eta\int_0^s P_tA^2u\dd t\dd s.
\end{equation}
Since $P_t(x,\cdot)$ is a probability measure on $K$ for each $x\in K$,
\[
 \left|P_tA^2u(x)\right|
 \le \int_K \left|A^2u(y)\right|\,P_t(x,\mathrm dy)
 \le \left\|A^2u\right\|_\infty .
\]
Taking the supremum over $x\in K$ in \eqref{eq:localP-integral} therefore yields
\[
 \left\|P_\eta u-u-\eta Au\right\|_\infty
 \le \int_0^\eta\int_0^s \left\|A^2u\right\|_\infty\dd t\dd s
 =\frac{\eta^2}{2}\left\|A^2u\right\|_\infty .
\]
This completes the proof.
\end{proof}

\subsubsection{Proof of the projection approximation}
\label{sec:projection-proof}

\begin{proof}[Proof of Theorem~\ref{theorem:projection}]
Fix a Lipschitz test function $g$ anchored as in Lemma~\ref{lem:regularization}.
Smooth it for one time step. By \eqref{eq:modulus},
\begin{equation}\label{eq:smoothingerror}
 \left|\nu Q_\eta^Ng-\nu P_Tg\right|
 \le2C_R\sqrt\eta
       +\left|\nu Q_\eta^NP_\eta g-\nu P_TP_\eta g\right|.
\end{equation}
Let $u_k=P_{(N-k)\eta}g$. Telescoping the two transition operators gives
\begin{equation}\label{eq:weaktelescope}
 \nu Q_\eta^NP_\eta g-\nu P_TP_\eta g
       =\sum_{k=0}^{N-1}\E[(Q_\eta-P_\eta)u_k(Z_k)].
\end{equation}
Apply Lemma~\ref{lem:local} and \eqref{eq:smooth2}--\eqref{eq:smoothtime} to
\eqref{eq:weaktelescope}. Reversing the time index gives
\begin{align}\label{eq:weakraw}
 \left|\nu Q_\eta^NP_\eta g-\nu P_TP_\eta g\right|
 &\le C_RC_L\eta^{3/2}\sum_{j=1}^N\left\{1+(j\eta)^{-1}\right\}\\
 &\quad+\frac12C_R\eta^2\sum_{j=1}^N\left\{1+(j\eta)^{-3/2}\right\}
 +C_RC_{\rm pr}\sum_{j=1}^N
                \left\{1+(j\eta)^{-1/2}\right\}\E[r_{N-j}^2].\nonumber
\end{align}
Let $H_N:=\sum_{j=1}^Nj^{-1}\le1+\log N$. The first two sums satisfy
\begin{align}\label{eq:deterministicsums}
 \eta^{3/2}\sum_{j=1}^N\left\{1+(j\eta)^{-1}\right\}
 &\le\sqrt\eta\,(T+H_N),\\
 \eta^2\sum_{j=1}^N\left\{1+(j\eta)^{-3/2}\right\}
 &\le\eta T+3\sqrt\eta.\nonumber
\end{align}
To retain the time dependence of the boundary correction, let
$B_j:=\sum_{i=1}^j\E\left[r_{N-i}^2\right]$. Applying
\eqref{eq:overshootsecond} to the last $j$ steps gives
\begin{equation}\label{eq:terminaloccupation}
 B_j\le C_O\sqrt\eta\,\left(\sqrt{j\eta}+j\eta\right),\qquad 1\le j\le N.
\end{equation}
Summation by parts, followed by
$(j\eta)^{-1/2}-((j+1)\eta)^{-1/2}
\le\frac12\eta(j\eta)^{-3/2}$, yields
\begin{align}\label{eq:weightedovershoot}
 \sum_{j=1}^N\frac{\E[r_{N-j}^2]}{\sqrt{j\eta}}
 &=\frac{B_N}{\sqrt{N\eta}}
   +\sum_{j=1}^{N-1}B_j
       \left\{(j\eta)^{-1/2}-((j+1)\eta)^{-1/2}\right\}\\
 &\le C_O\sqrt\eta\left\{1+\sqrt T
       +\frac\eta2\sum_{j=1}^{N-1}\left((j\eta)^{-1}+(j\eta)^{-1/2}\right)\right\}
       \nonumber\\
 &\le C_O\sqrt\eta\left(1+2\sqrt T+H_N/2\right).\nonumber
\end{align}
Here the sums are empty when $N=1$. Combine
\eqref{eq:smoothingerror}, \eqref{eq:weakraw},
\eqref{eq:deterministicsums}, \eqref{eq:terminaloccupation}, and
\eqref{eq:weightedovershoot} to obtain
\begin{align}\label{eq:weakoptimized}
 \left|\nu Q_\eta^Ng-\nu P_Tg\right|
 &\le C_R\sqrt\eta\left\{\frac72+\frac T2+C_L(T+H_N)+C_{\rm pr}C_O
                    \left(T+3\sqrt T+1+H_N/2\right)\right\}.
\end{align}
For $0<\eta\le1/2$, let $F_{T,\eta}:=(1+T)(1-\log\eta)$. Since $N=T/\eta$,
\[
 H_N\le1+\log N
       \le1+T-\log\eta\le F_{T,\eta},
 \qquad \sqrt T\le\frac{1+T}{2}.
\]
Consequently,
\[
 \frac72+\frac T2\le4F_{T,\eta},\qquad
 T+H_N\le2F_{T,\eta},\qquad
 T+3\sqrt T+1+H_N/2\le4F_{T,\eta}.
\]
Substituting these bounds into \eqref{eq:weakoptimized} and using
\eqref{eq:projectionconstant} gives
\[
 \left|\nu Q_\eta^Ng-\nu P_Tg\right|
 \le C_E(1+T)\sqrt\eta(1-\log\eta),
\]
uniformly in $g$ and the initial law.
Taking the supremum over $\Lip(g)\le1$ proves \eqref{eq:projectionrate}.
The second comparison in \eqref{eq:metriccomparisons} proves
\eqref{eq:projectionrate2}, with $\eta_0=1/2$ as stated.
\end{proof}

\subsubsection{Proof of the Gaussian mixture comparison}
\label{sec:oracle-proof}
\begin{proof}[Proof of Proposition~\ref{proposition:oracle}]
Fix $x\in K$, and compare the two unprojected proposals at that same state.
Let $p_x$ be the density of
$\mathcal N\left(x-\eta\nabla U(x),2\eta\beta^{-1}I_{d}\right)$ and let $\widehat p_x$ be
the mixture obtained by adding the independent shift $-\eta\zeta_b(x,\omega)$.
For independent copies $\zeta,\zeta'$ of $\zeta_b(x,\omega)$, direct integration
of Gaussian densities gives
\begin{equation}\label{eq:chisquare}
 \chi^2(\widehat p_x\Vert p_x)
 =\int_{\R^d}\frac{\widehat p_x(y)^2}{p_x(y)}\dd y-1
 =\E\left[\exp\left(\frac{\beta \eta}{2}\langle\zeta,\zeta'\rangle\right)\right]-1.
\end{equation}
To show \eqref{eq:chisquare}, note that a shift $a$ relative to a Gaussian with covariance
$s^2I_{d}$ has density ratio
$\exp(\langle a,y-m\rangle/s^2-|a|^2/(2s^2))$.
The integral of the product of ratios for shifts $a,a'$ is
$\exp(\langle a,a'\rangle/s^2)$. Taking
$a=-\eta\zeta$, $a'=-\eta\zeta'$, $s^2=2\eta/\beta$ proves
\eqref{eq:chisquare} by Tonelli's theorem.

Independence and centering give $\E\left[\langle\zeta,\zeta'\rangle\right]=0$.
Using $e^z-1-z\le\frac12z^2e^{|z|}$ and \eqref{eq:oracle},
\begin{align}\label{eq:oneKL}
 \KL(\widehat p_x\Vert p_x)
 \le\chi^2(\widehat p_x\Vert p_x)
 \le\frac{\beta^2\eta^2}{8}e^{\beta \eta B^2/2}
                 \E\left[\langle\zeta,\zeta'\rangle^2\right]
 \le\frac{\beta^2\eta^2v_b^2}{8}e^{\beta \eta B^2/2}.
\end{align}
The first inequality follows from Jensen's inequality applied to the
logarithm under $\widehat p_x$. The last inequality uses
$\langle\zeta,\zeta'\rangle^2\le|\zeta|^2|\zeta'|^2$.
Relative entropy decreases under a measurable map, so the same bound holds
after applying $\mathcal P_K$:
\begin{equation}\label{eq:projectedoneKL}
 \KL(Q_{\eta,b}(x,\cdot)\Vert Q_\eta(x,\cdot))
 \le\frac{\beta^2\eta^2v_b^2}{8}e^{\beta\eta B^2/2},\qquad x\in K.
\end{equation}
This data processing inequality follows by conditional Jensen's inequality
for the convex function $r\mapsto r\log r$ and the density ratio.

The relative entropy chain rule in
Polyanskiy and Wu~\cite[Theorem~2.16(c)]{polyanskiy2025} applies to the two
state paths on the compact metric space $K$. Since their initial laws both
equal $\nu$, the initial contribution is $\KL(\nu\Vert\nu)=0$, and the
Markov property and \eqref{eq:projectedoneKL} give
\begin{align}\label{eq:pathKL}
 \KL\left(\Law(X_0,\ldots,X_N)\Vert\Law(Z_0,\ldots,Z_N)\right)
 &=\sum_{k=0}^{N-1}\int_K
       \KL\left(Q_{\eta,b}(x,\cdot)\Vert Q_\eta(x,\cdot)\right)
       \left(\nu Q_{\eta,b}^k\right)(\mathrm dx)\nonumber\\
 &\le\frac{N\beta^2\eta^2v_b^2}{8}e^{\beta\eta B^2/2}.
\end{align}
Projecting \eqref{eq:pathKL} to the last coordinate and applying
Pinsker's inequality yields
\[
 \TV\left(\nu Q_{\eta,b}^N,\nu Q_\eta^N\right)
 \le\frac{\beta v_b}{4}\sqrt{T\eta}\,e^{\beta \eta B^2/4}.
\]
A maximal coupling gives $\mathcal W_1\le L_D\TV$, proving
\eqref{eq:oraclecomparison1}. The last inequality in
\eqref{eq:metriccomparisons} proves \eqref{eq:oraclecomparison}.
\end{proof}

\subsubsection{Block contraction and the remaining proofs}
\label{sec:block-proofs}

\begin{proof}[Proof of Theorem~\ref{theorem:main}]
Let $m=\lceil\tau/\eta\rceil$ and $t_\eta=m\eta\in[\tau,\tau+\eta]$.
For every probability measure $\mu$ on $K$,
Theorem~\ref{theorem:projection}, \eqref{eq:oraclecomparison1}, and
\eqref{eq:metriccomparisons} imply
\begin{align}\label{eq:blockerror}
 \mathcal W_2^2\left(\mu Q_{\eta,b}^m,\mu P_{t_\eta}\right)
 &\le L_D\left\{\mathcal W_1\left(\mu Q_{\eta,b}^m,\mu Q_\eta^m\right)
                  +\mathcal W_1\left(\mu Q_\eta^m,\mu P_{t_\eta}\right)\right\}\\
 &\le L_DC_E(1+t_\eta)\psi(\eta)
       +\frac{L_D^2\beta v_b}{4}\sqrt{t_\eta\eta}\,
                  e^{\beta\eta B^2/4}
 \le\Delta_{\eta,b}^2.\nonumber
\end{align}
By \eqref{eq:strictblock},
\begin{align}\label{eq:blockrecursion}
 \mathcal W_2\left(\mu Q_{\eta,b}^m,\pi\right)
 \le\Delta_{\eta,b}+\mathcal W_2\left(\mu P_{t_\eta},\pi P_{t_\eta}\right)
 \le\Delta_{\eta,b}+\frac12\mathcal W_2(\mu,\pi).
\end{align}
Write $N=jm+r$, $0\le r<m$, and start this recursion from
$\mu=\nu Q_{\eta,b}^r$. Since $\mathcal W_2(\mu,\pi)\le L_D$,
\[
 \mathcal W_2\left(\nu Q_{\eta,b}^N,\pi\right)
 \le2^{-j}L_D+\Delta_{\eta,b}\sum_{i=0}^{j-1}2^{-i}
 \le2^{-j}L_D+2\Delta_{\eta,b}.
\]
The equality of the two orderings of the steps uses time homogeneity.
As $j\ge N\eta/(\tau+1)-1$, $2^{-j}\le2e^{-cN\eta}$.
The one-block inequality \eqref{eq:blockrecursion} is
\eqref{eq:biasedcontraction}, and the last estimate proves
\eqref{eq:mainrate}, including $N=0$.
\end{proof}

\begin{proof}[Proof of Proposition~\ref{proposition:invariant}]
For $x,y\in K$ and every realization of the oracle,
\[
\left|y-x+\eta G_b(x,\omega)\right|\le L_D+\eta(M+B).
\]
Therefore the unprojected proposal
density at $y\in D$ is at least $\alpha_\eta/|D|$, with $\alpha_\eta$ in
\eqref{eq:doeblin}. Projection fixes proposals in $D$, and hence
\[
 Q_{\eta,b}(x,A)\ge\alpha_\eta\,\frac{|A\cap D|}{|D|}
 \quad\text{for every Borel }A\subset K.
\]
Every Gaussian proposal has positive probability to fall in the nonempty
open set $\R^d\setminus K$, and every such proposal projects to $\partial D$.
Thus $Q_{\eta,b}(x,\partial D)>0$ for every $x\in K$, and
$0<\alpha_\eta\le Q_{\eta,b}(x,D)<1$. Write
$Q_{\eta,b}:=\alpha_\eta\mu_D+(1-\alpha_\eta)R_\eta^*$, where $\mu_D$ is normalized
Lebesgue measure and $R_\eta^*$ is a Markov kernel. The convergent probability
series
\[
 \pi_{\eta,b}=\alpha_\eta\sum_{j=0}^{\infty}
                         (1-\alpha_\eta)^j\mu_D(R_\eta^*)^j
\]
is invariant. The decomposition gives total variation contraction by
$1-\alpha_\eta$, proving uniqueness and \eqref{eq:doeblin}.
Invariance and the same strict positivity give
\[
 \pi_{\eta,b}(\partial D)
 =\int_K Q_{\eta,b}(x,\partial D)\,\pi_{\eta,b}(\mathrm dx)>0.
\]
The smooth boundary has zero Lebesgue measure, so $\pi(\partial D)=0$.
Finally, for $\eta\le\eta_0$, apply \eqref{eq:biasedcontraction} to
$\pi_{\eta,b}$:
\[
 \mathcal W_2(\pi_{\eta,b},\pi)
 \le\frac12\mathcal W_2(\pi_{\eta,b},\pi)+\Delta_{\eta,b}.
\]
Rearranging proves \eqref{eq:invariantbias}.
\end{proof}

\begin{proof}[Proof of Corollary~\ref{corollary:complexity}]
For $\eta\le\eta_0\le1/2$, $\sqrt\eta\le\psi(\eta)$ and
$e^{\beta\eta B^2/4}\le e^{\beta B^2/4}$.
Since $v_b\le\sigma^2$ for $b\ge1$, \eqref{eq:blockconstants} and
\eqref{eq:mainrate} give
\begin{align*}
 \mathcal W_2(\Law(X_N),\pi)&\le2L_De^{-cN\eta}+K_*\left(\psi(\eta)\right)^{1/2},
\end{align*}
where
\begin{align*}
K_*=2\left\{L_DC_E(\tau+2)
       +\frac{L_D^2\beta\sigma^2}{4}\sqrt{\tau+1}\,
                         e^{\beta B^2/4}\right\}^{1/2}.
\end{align*}
Choose $0<c_*\le\min\{\eta_0,1\}$ so small that
$K_*^4c_*\{7-\log c_*\}^2\le2^{-4}$.
Such a choice exists because $c_*(7-\log c_*)^2\to0$ as $c_*\downarrow0$.
Let $L_\epsilon=1-\log\epsilon\ge1$. The step size in \eqref{eq:tuning}
satisfies
\[
 1-\log\eta=1-\log c_*+4\log(1/\epsilon)+2\log L_\epsilon
 \le\{7-\log c_*\}L_\epsilon.
\]
Consequently,
\[
 \left\{K_*(\psi(\eta))^{1/2}\right\}^4
 =K_*^4\eta(1-\log\eta)^2
 \le K_*^4c_*\{7-\log c_*\}^2\epsilon^4
 \le(\epsilon/2)^4.
\]
The choice of $N$ gives
\[
 2L_De^{-cN\eta}
 \le2L_D\exp\left(-\max\{1,\log(4L_D/\epsilon)\}\right)
 \le\epsilon/2.
\]
Substitution of $\eta$ into $N$ gives the iteration and gradient evaluation
counts in the statement.
\end{proof}

\subsection{Proofs for the dimension dependence results}\label{app:proof:dimension}

We present here the proofs of the results in Section~\ref{sec:dimension}.

\subsubsection{Extension of the localized perturbation}

The compact support of $F$ from Assumption~\ref{ass:dim-potential} 
provides a smooth extension with the same
derivative bounds. This extension defines the drift at the unprojected
Euler interpolation used in Proposition~\ref{dim:prop:strong}.

\begin{lemma}[Extension of the localized perturbation]\label{dim:lem:extension}
Under Assumption~\ref{ass:dim-potential}, let
\begin{equation}\label{dim:eq:extension}
 \widetilde F(x)=
 \begin{cases}
  F(x),&x\in D,\\
  0,&x\in\R^d\setminus D,
 \end{cases}
 \qquad
 \widetilde U(x)=U_0(x)+\widetilde F(x).
\end{equation}
Then $\widetilde F\in C_c^5(\R^d)$, $\widetilde U|_K=U$, and
\begin{equation}\label{dim:eq:extension-bounds}
 \left\|\nabla\widetilde F\right\|_\infty\le G\sqrt d,\qquad
 \left\|D^2\widetilde F\right\|_{\mathrm{op},\infty}\le L_F,\qquad
 \Lip\left(\nabla\widetilde F\right)\le L_F.
\end{equation}
Moreover, $\nabla\widetilde F=0$ on $\R^d\setminus S$.
\end{lemma}

\begin{proof}
Since $S$ is a compact subset of $D$, $F$ vanishes on an interior
neighborhood of $\partial D$. The zero extension in
\eqref{dim:eq:extension} is therefore $C^5$ and has support $S$.
Its derivatives agree with those of $F$ in $D$ and vanish outside $D$,
so \eqref{dim:eq:pertbounds} gives the first two bounds in
\eqref{dim:eq:extension-bounds}. For $x,y\in\R^d$,
\[
 \nabla\widetilde F(x)-\nabla\widetilde F(y)
 =\int_0^1D^2\widetilde F(y+t(x-y))(x-y)\dd t.
\]
Taking norms gives
$\left|\nabla\widetilde F(x)-\nabla\widetilde F(y)\right|\le L_F|x-y|$.
\end{proof}

\subsubsection{Geometry and a weighted coupling}

We first construct the function used both for reflection and for the
projection occupation estimate.

\begin{lemma}[Truncated distance]\label{dim:lem:q}
There is a global $q_d\in C_b^3(\R^d)$ such that
\begin{align}
 &q_d\ge0\text{ on }K,
 \qquad q_d=0,\quad\partial_nq_d=-1\text{ on }\partial D,\label{dim:eq:qboundary}\\
 &\|q_d\|_\infty\le Q_0\sqrt d,
 \qquad\|\nabla q_d\|_\infty\le1,\qquad
 \left\|D^2q_d\right\|_{\mathrm{op},\infty}\le Q_2/\sqrt d,\label{dim:eq:qnorms}\\
 &x\cdot\nabla q_d(x)\le0,
 \quad x\in\R^d.\label{dim:eq:qradial}
\end{align}
For $r\ge0$, let $\theta_d(r):=\sqrt d\,\Theta\left(r/\sqrt d\right)$. Then
\begin{equation}\label{dim:eq:qprojection}
 q_d(\mathcal P_Kz)=\max\{q_d(z),0\},\qquad
 \theta_d(\dist(z,K))=(-q_d(z))_+,
\end{equation}
and $\theta_d(r)=r$ for $0\le r\le\rho\sqrt d/4$.
On the support $S$ in \eqref{dim:eq:support},
\begin{equation}\label{dim:eq:radial-collar}
 -x\cdot\nabla q_d(x)\ge c_*\sqrt d.
\end{equation}
\end{lemma}

\begin{proof}
The definition \eqref{dim:eq:qdefinition} uses the corresponding constants
on the interior and exterior regions beyond the tube.
Flatness of $\Theta$ near its plateaus makes $q_d$ a $C_b^3$ function.
The normal-coordinate formula is $x=p-s(x)n(p)$ and
$\nabla s(x)=-n(p)$. Let $S_p=Dn(p)$ on the tangent space at $p$.
Differentiating the normal coordinates in tangential directions gives
\[
 D^2s=-S_p\left(I_{d}-sS_p\right)^{-1}
 \quad\text{on the tangent space},\qquad D^2s\,n(p)=0.
\]
The tubular radius bounds each eigenvalue $\kappa_i$ of $S_p$ by
$|\kappa_i|\le1/(\rho\sqrt d)$. Hence
$\|D^2s\|_{\mathrm{op}}\le2/(\rho\sqrt d)$ for $|s|\le\rho\sqrt d/2$.
Differentiating the definition of $q_d$ yields \eqref{dim:eq:qboundary}
and \eqref{dim:eq:qnorms}. Wherever $\nabla q_d\ne0$,
\[
 x\cdot\nabla q_d(x)
 =-\chi\left(s(x)/\sqrt d\right)
       \{p\cdot n(p)-s(x)\}\le0,
\]
because $|s(x)|\le\rho\sqrt d/2\le r_*\sqrt d/2$.
On $S$, $\chi=1$ and $s<\rho\sqrt d/4$, which gives
\eqref{dim:eq:radial-collar}. Outside $K$, every nearest point is on the
boundary; hence $q_d(z)=-\theta_d(\dist(z,K))$. Inside $K$ the
projection fixes $z$, proving \eqref{dim:eq:qprojection}.
\end{proof}

The geometric scale in Assumption~\ref{ass:dim-geometry} gives uniform
bounds for the coefficients of the weighted coupling. Let
$\kappa_d=(\rho\sqrt d)^{-1}$. By \eqref{dim:eq:qnorms}, for
$x,y\in\R^d$,
\begin{align}
 \kappa_d|\Delta q_d(x)|
 &\le\kappa_d d\left\|D^2q_d(x)\right\|_{\mathrm{op}}
 \le\frac{Q_2}{\rho},\label{dim:eq:trace-scaling}\\
 \kappa_d\|q_d\|_\infty&\le Q_0/\rho,\qquad
 \frac{\kappa_d^2}{\beta}
       |\nabla q_d(x)+\nabla q_d(y)|^2
 \le\frac4{\beta\rho^2d}.\label{dim:eq:weight-scaling}
\end{align}
Equations \eqref{dim:eq:trace-scaling}--\eqref{dim:eq:weight-scaling}
bound the weight in \eqref{dim:eq:V} and the diffusion terms in
\eqref{dim:eq:generator-identity} uniformly in $d$.

The potential conditions give two separate generator bounds.
Equation~\eqref{dim:eq:baseboundary} and the perturbation bound
\eqref{dim:eq:pertbounds} control $a\cdot\nabla q_d$, including on $S$,
where the Hessian of $F$ may have negative eigenvalues.

\begin{lemma}[Drift bounds]\label{dim:lem:drift}
Let $B_q=Q_2/(\beta\rho)$, with $\kappa_d$ as in
\eqref{dim:eq:trace-scaling}.
Then
\begin{align}
 &\Lip(a)\le L:=L_0+L_F,
 \quad\sup_{x\in K}|a(x)|\le M_0\sqrt d,
       \quad M_0=L_0R+G,\label{dim:eq:driftgrowth}\\
 &a(x)\cdot\nabla q_d(x)\ge0,
 \quad|Aq_d(x)|\le C_q\sqrt d,\qquad x\in\R^d,\label{dim:eq:Aqabs}\\
 &\kappa_d Aq_d(x)\ge-B_q,
 \quad\kappa_d Aq_d(x)\ge2L_F\quad\text{for }x\in S.
       \label{dim:eq:Aqlower}
\end{align}
Here $C_q$ is independent of $d$.
\end{lemma}

\begin{proof}
For $x,y\in\R^d$, \eqref{dim:eq:basepotential} gives
\begin{align*}
 |\nabla U_0(x)-\nabla U_0(y)|
 &\le\int_0^1\left\|D^2U_0(y+t(x-y))\right\|_{\mathrm{op}}|x-y|\dd t
 \le L_0|x-y|,\\
 |\nabla U_0(x)|&\le L_0|x|.
\end{align*}
Together with \eqref{dim:eq:extension-bounds},
\eqref{dim:eq:extended-drift}, and \eqref{dim:eq:radius}, these inequalities
prove \eqref{dim:eq:driftgrowth}.
Outside $S$, $a=-\nabla U_0$, so
$a\cdot\nabla q_d\ge0$ by \eqref{dim:eq:baseboundary}.
On $S$, \eqref{dim:eq:baseboundary} and \eqref{dim:eq:pertbounds} give
\[
 a\cdot\nabla q_d
 =-\nabla U_0\cdot\nabla q_d-\nabla F\cdot\nabla q_d
 \ge(\gamma_*-G)\sqrt d\ge0.
\]
Moreover, 
\[
|\Delta q_d|\le d\left\|D^2q_d\right\|_{\mathrm{op}}\le Q_2\sqrt d.
\]
These inequalities imply the first bound in \eqref{dim:eq:Aqlower} globally.
On $S$ they give the sharper estimate
\[
 \kappa_d Aq_d
 \ge\frac{\gamma_*-G-Q_2/\beta}{\rho}\ge2L_F.
\]
For \eqref{dim:eq:Aqabs}, $\nabla q_d$ is supported in the half-radius tube,
where $|x|\le(R+\rho/2)\sqrt d$. Thus
\[
|a(x)|\le\left\{L_0(R+\rho/2)+G\right\}\sqrt d, 
\]
on this support, and
\eqref{dim:eq:qnorms} completes the bound.
\end{proof}

The weighted distance has favorable normal derivatives and a negative
common-noise generator on the whole ambient space.

\begin{lemma}[Weighted contraction]\label{dim:lem:contraction}
Let
\begin{equation}\label{dim:eq:V}
 V_d(x,y):=e^{-\kappa_d(q_d(x)+q_d(y))}|x-y|^2.
\end{equation}
Let $\mathscr A$ be the interior generator of the coupling driven by
one common Brownian motion, with drift $a$ in each coordinate. Then
\begin{equation}\label{dim:eq:generator-V}
 \mathscr A V_d(x,y)\le-2V_d(x,y),\qquad x,y\in\R^d.
\end{equation}
For $p\in\partial D$ and $y\in K$, $\partial_{n_p}V_d(p,y)\ge0$.
Consequently, \eqref{dim:eq:contraction-main} holds, and the diffusion is
strictly $1/2$-contractive for every $t\ge2$.
\end{lemma}

\begin{proof}
Let $h=\nabla\widetilde F$. Lemma~\ref{dim:lem:extension} gives
$h=0$ outside $S$ and $\Lip(h)\le L_F$.
For $x,y\in\R^d$, \eqref{dim:eq:basepotential} gives
\begin{equation}\label{dim:eq:base-monotonicity}
 \begin{aligned}
 \langle x-y,\nabla U_0(x)-\nabla U_0(y)\rangle
 &=\int_0^1(x-y)^\top D^2U_0(y+t(x-y))(x-y)\dd t\\
 &\ge m|x-y|^2.
 \end{aligned}
\end{equation}
Since $a=-\nabla U_0-h$, \eqref{dim:eq:base-monotonicity} implies
\begin{equation}\label{dim:eq:localized-drift}
 2\langle x-y,a(x)-a(y)\rangle
 \le\left[-2m+2L_F\left\{\1_{S}(x)+\1_{S}(y)\right\}\right]|x-y|^2.
\end{equation}
Indeed, if both endpoints are outside $S$, the perturbation vanishes at
both endpoints. Otherwise $|h(x)-h(y)|\le L_F|x-y|$.
The common Brownian increment cancels in $x-y$, and differentiation gives
\begin{align}\label{dim:eq:generator-identity}
 \frac{\mathscr A V_d(x,y)}{e^{-\kappa_d(q_d(x)+q_d(y))}}
 &=2\langle x-y,a(x)-a(y)\rangle\nonumber\\
 &\quad+|x-y|^2\left[-\kappa_d\{Aq_d(x)+Aq_d(y)\}
       +\frac{\kappa_d^2}{\beta}
                   \left|\nabla q_d(x)+\nabla q_d(y)\right|^2\right].
\end{align}
By \eqref{dim:eq:Aqlower}, for each endpoint $z$,
\[
 2L_F\1_{S}(z)-\kappa_d Aq_d(z)\le B_q.
\]
Substituting this bound and \eqref{dim:eq:localized-drift} into
\eqref{dim:eq:generator-identity}, and using
\eqref{dim:eq:weight-scaling}, gives
\begin{align*}
 \mathscr A V_d
 \le\left[-2m+\frac{2Q_2}{\beta\rho}
                      +\frac4{\beta\rho^2d}\right]V_d
 \le-2V_d,
\end{align*}
where the last step uses $d\ge2$, $\beta\ge1$, and
\eqref{dim:eq:compat}. At a boundary point,
\[
 \partial_{n_p}V_d(p,y)
 =e^{-\kappa_d(q_d(p)+q_d(y))}
       \left\{2\langle p-y,n(p)\rangle+\kappa_d|p-y|^2\right\}\ge0
\]
by \eqref{dim:eq:normal}. Couple two reflected solutions with the same Brownian
motion. It\^o's formula, localization of the regulators, and the last two
bounds imply
\[
 \E\left[V_d\left(Y_t^x,Y_t^y\right)\right]\le e^{-2t}V_d(x,y).
\]
On $K\times K$, $e^{-2Q_0/\rho}|x-y|^2\le V_d(x,y)\le|x-y|^2$.
Integrating over an initial coupling proves \eqref{dim:eq:contraction-main}.
Finally $Q_0/\rho\le1/2$, so $e^{Q_0/\rho-2}<1/2$.
\end{proof}

The Lipschitz decay from the weighted coupling gives a lower bound for
the Neumann spectral gap.

\begin{corollary}[Spectral gap]\label{dim:cor:gap}
With the variational convention
\[
 \lambda_d=\inf_{f\in H^1(D),\operatorname{Var}_{\pi}f>0}
 \frac{\beta^{-1}\int_{D}|\nabla f|^2\dd\pi}
      {\operatorname{Var}_{\pi}f},
\]
one has $\lambda_d\ge1$.
\end{corollary}

\begin{proof}
For every Euclidean Lipschitz function $f$ with $\pi f=0$,
Lemma~\ref{dim:lem:contraction} and $\mathcal W_1\le\mathcal W_2$ give
$\Lip(P_tf)\le e^{Q_0/\rho}e^{-t}\Lip(f)$. Therefore
\begin{align*}
 \|P_tf\|_{L^2(\pi)}^2
 =\frac12\int_{K}\int_{K}
       |P_tf(x)-P_tf(y)|^2\pi(\mathrm dx)\pi(\mathrm dy)
 \le\frac12 e^{2Q_0/\rho}L_D^2\left(\Lip(f)\right)^2e^{-2t}.
\end{align*}
Let $E_d$ be the spectral resolution of the nonnegative self-adjoint
operator $-A$ on the mean-zero subspace of $L^2(\pi)$. For any
$0\le a<1$, the spectral theorem for self-adjoint operators gives
\[
 \left\|E_d([0,a])f\right\|_2^2
 \le e^{2at}\|P_tf\|_2^2\longrightarrow0\qquad(t\to\infty).
\]
Euclidean Lipschitz functions are dense in $L^2(\pi)$: continuous
functions on compact $K$ are dense for this finite Borel measure, and for
continuous $f$ the Lipschitz functions
$f_j(x)=\inf_{y\in K}\{f(y)+j|x-y|\}$ converge uniformly to $f$.
Subtracting their means preserves density in the mean-zero subspace.
Thus $E_d([0,a])$ vanishes on that subspace for every $a<1$, proving
$\lambda_d\ge1$.
\end{proof}

\subsubsection{Gaussian moments, overshoots, and local time}

The signed-distance Hessian bound in \eqref{dim:eq:qnorms} and the Gaussian
moments determine the dimension factors in the occupation estimates.

\begin{lemma}[Projection occupation]\label{dim:lem:occupation}
For \eqref{eq:exactchain}, let
$\delta_k=\eta a(Z_k)+\sqrt{2\eta/\beta}\,\xi_{k+1}$ and
$r_k=\dist(Z_k+\delta_k,K)$. For $0<\eta\le1/d$ and $T=n\eta$,
\begin{align}
 \sum_{k=0}^{n-1}\E\left[\theta_d(r_k)\right]
   &\le C\sqrt d\,(\sqrt T+T),\label{dim:eq:first-occupation}\\
 \sum_{k=0}^{n-1}\E[r_k^2]
   &\le C\sqrt{d\eta}\,(\sqrt T+T).\label{dim:eq:second-occupation}
\end{align}
The bounds are uniform in the initial state and hold conditionally at the
start of any interval of steps.
\end{lemma}

\begin{proof}
Let $\mathcal F_k=\sigma(Z_0,\xi_1,\ldots,\xi_k)$. For fixed $x\in K$,
let $\delta=\eta a(x)+\sqrt{2\eta/\beta}\,\xi$ and
$r=\dist(x+\delta,K)$. By \eqref{dim:eq:driftgrowth}, Gaussian moments give
\begin{align}
 \E\left[|\delta|^2\right]
 &=\eta^2|a(x)|^2+2d\eta/\beta\le C d\eta,\label{dim:eq:delta2}\\
 \E\left[|\delta|^4\right]
 &=\eta^4|a(x)|^4+
       \frac{4\eta^3}{\beta}(d+2)|a(x)|^2
       +\frac{4\eta^2}{\beta^2}d(d+2)
 \le C d^2\eta^2.\label{dim:eq:delta4}
\end{align}
Let $h_k:=q_d(Z_k+\delta_k)-q_d(Z_k)$ and
$e_k:=\E[h_k\mid\mathcal F_k]$. Taylor's formula,
\eqref{dim:eq:driftgrowth}, \eqref{dim:eq:qnorms}, and
\eqref{dim:eq:delta2} imply
\[
 |e_k|\le C\sqrt d\,\eta,\qquad
 \E[(h_k-e_k)^2\mid\mathcal F_k]\le C d\eta.
\]
Let $\mathcal M_j:=\sum_{k=0}^{j-1}(h_k-e_k)$ and
$L_j:=\sum_{k=0}^{j-1}\theta_d(r_k)$. By \eqref{dim:eq:qprojection},
$q_d(Z_{k+1})=\max\{q_d(Z_k)+h_k,0\}$. The induction in
\eqref{eq:scalarreflection} gives
\[
 L_n=\max_{0\le j\le n}
    \left(-q_d(Z_0)-\mathcal M_j-\sum_{k=0}^{j-1}e_k\right)_+.
\]
Doob's $L^2$ maximal inequality therefore gives
\[
 \E[L_n]\le2\|\mathcal M_n\|_2+C\sqrt d\,T
       \le C\sqrt d\left(\sqrt T+T\right),
\]
proving \eqref{dim:eq:first-occupation}.

For the second moment, write $q_d(x+\delta)=H+R_1$, where
\[
 H=q_d(x)+\eta\nabla q_d(x)\cdot a(x)
       +\sqrt{2\eta/\beta}\,\nabla q_d(x)\cdot\xi,
 \qquad |R_1|\le\frac{Q_2}{2\sqrt d}|\delta|^2.
\]
The mean of $H$ is nonnegative by \eqref{dim:eq:Aqabs}, and its standard
deviation is at most $\sqrt{2\eta/\beta}$. Applying the Gaussian excess
inequality \eqref{eq:gaussianexcess} gives
$\E[H_-^2]\le C\sqrt\eta\,\E[H_-]$; if the variance is zero, both negative
parts vanish. By \eqref{dim:eq:delta2}--\eqref{dim:eq:delta4},
\[
 \E[|R_1|]\le C\sqrt d\,\eta,\qquad
 \E\left[R_1^2\right]\le C d\eta^2.
\]
Since $\theta_d(r)=q_d(x+\delta)_-$,
\begin{align*}
\E\left[\left(\theta_d(r)\right)^2\right]
 \le2\E\left[H_-^2\right]+2\E\left[R_1^2\right]
 \le C\sqrt\eta\,\E[\theta_d(r)]
       +C\sqrt d\,\eta^{3/2}+Cd\eta^2.
\end{align*}
For $r>\rho\sqrt d/4$, the inequality $r\le|\delta|$ gives
$r^2\le16|\delta|^4/(\rho^2d)$. Thus
\begin{align}\label{dim:eq:single-overshoot}
 \E[r^2]
 \le C\sqrt\eta\,\E[\theta_d(r)]
       +C\sqrt d\,\eta^{3/2}+Cd\eta^2
       \le C\sqrt\eta\,\E[\theta_d(r)]+C\sqrt d\,\eta^{3/2},
\end{align}
because $d\eta\le1$. Apply \eqref{dim:eq:single-overshoot} conditionally at
each step, sum, and use \eqref{dim:eq:first-occupation}. This gives
\eqref{dim:eq:second-occupation}. Time homogeneity proves the conditional
version on every interval of steps.
\end{proof}

We also need a uniform second moment of the continuous boundary regulator.

\begin{lemma}[Boundary local time]\label{dim:lem:localtime}
For $T\le3$ and every initial law on $K$, the regulator of the reflected
diffusion satisfies
\begin{equation}\label{dim:eq:localtime2}
 \|\ell_T\|_{L^2}\le C\sqrt d.
\end{equation}
\end{lemma}

\begin{proof}
By \eqref{dim:eq:qboundary} and It\^o's formula,
\[
 \ell_T=q_d(Y_T)-q_d(Y_0)-\int_0^T Aq_d(Y_s)\dd s
       -\sqrt{2/\beta}\int_0^T\nabla q_d(Y_s)\cdot\mathrm dW_s.
\]
Equations \eqref{dim:eq:qnorms} and \eqref{dim:eq:Aqabs}, followed by
It\^o's isometry, give
\[
 \|\ell_T\|_2
 \le2Q_0\sqrt d+C_q\sqrt d\,T+\sqrt{2T/\beta}
 \le C\sqrt d.
\]
Stopping at $\ell_T\le j$ first and passing to the limit justifies the
identity and the estimate without an initial moment assumption on $\ell_T$.
\end{proof}

\subsubsection{Direct finite-horizon comparison}

The next estimates quantify the excursions of the unprojected Euler
interpolation between successive grid times.

\begin{lemma}[Maximum proposal increment]\label{dim:lem:increments}
For $0<\eta\le1/d$ and an integer $n\ge1$ with $n\eta=T\le3$,
define the unprojected interpolation on each step by
\[
 \bar Z_{k\eta+u}=Z_k+u a(Z_k)
        +\sqrt{2/\beta}\left(W_{k\eta+u}-W_{k\eta}\right),\qquad 0\le u<\eta,
\]
and reset it to $Z_{k+1}$ at $(k+1)\eta$. Let
\begin{equation}\label{dim:eq:Hdef}
 H=\max_{0\le k<n}\sup_{0\le u\le\eta}
   \left|u a(Z_k)+\sqrt{2/\beta}\left(W_{k\eta+u}-W_{k\eta}\right)\right|,
 \qquad \Lambda=d+\log(4/\eta).
\end{equation}
For $p\in\{1,2,3\}$,
\begin{equation}\label{dim:eq:Hmoments}
 \E\left[H^{2p}\right]\le C_p(\eta\Lambda)^p.
\end{equation}
Moreover $\eta\Lambda/d\le C$, with a universal constant $C$.
\end{lemma}

\begin{proof}
For a $d$-dimensional Brownian motion $B$, $e^{|B_u|^2/(4\eta)}$ is a
nonnegative submartingale on $[0,\eta]$ and its expectation at $\eta$ is
$2^{d/2}$. Doob's maximal inequality and a union bound over the $n$ steps
imply, for $v\ge0$,
\begin{equation}\label{dim:eq:brownian-maximum-tail}
 \Pp\left(\max_{0\le k<n}\sup_{0\le u\le\eta}
       \left|W_{k\eta+u}-W_{k\eta}\right|^2
       \ge4\eta\left\{\frac d2\log2+\log n+v\right\}\right)\le e^{-v}.
\end{equation}
Let
\[
 H_W:=\max_{0\le k<n}\sup_{0\le u\le\eta}
       \left|W_{k\eta+u}-W_{k\eta}\right|,\quad
 \alpha_n:=\frac d2\log2+\log n,\quad
 R_n:=\left(\frac{H_W^2}{4\eta}-\alpha_n\right)_+.
\]
By \eqref{dim:eq:brownian-maximum-tail}, $\Pp(R_n>v)\le e^{-v}$ for
$v\ge0$. For $p\in\{1,2,3\}$, Tonelli's theorem therefore gives
\begin{align*}
 \E\left[R_n^p\right]
 &=p\int_0^\infty v^{p-1}\Pp(R_n>v)\dd v
 \le p\int_0^\infty v^{p-1}e^{-v}\dd v=p!,\\
 \E\left[H_W^{2p}\right]
 &\le(4\eta)^p\E\left[(\alpha_n+R_n)^p\right]
 \le(4\eta)^p2^{p-1}\left(\alpha_n^p+p!\right)\le C_p\eta^p\left\{d+\log(n+1)\right\}^p.
\end{align*}
The definition \eqref{dim:eq:Hdef} and \eqref{dim:eq:driftgrowth} imply
$H\le\eta M_0\sqrt d+\sqrt{2/\beta}\,H_W$. Hence
\begin{align*}
 \E\left[H^{2p}\right]
 &\le2^{2p-1}\left\{\left(\eta M_0\sqrt d\right)^{2p}
                      +(2/\beta)^p\E\left[H_W^{2p}\right]\right\}\\
 &\le C_p\left\{\eta^{2p}d^p
                   +\eta^p\{d+\log(n+1)\}^p\right\}
 \le C_p(\eta\Lambda)^p,
\end{align*}
where $n\le3/\eta$, $n+1\le4/\eta$, $\eta\le1$, and $\Lambda\ge d$.
This proves \eqref{dim:eq:Hmoments}.
Finally, $\eta\log(1/\eta)\le e^{-1}$ for $0<\eta\le1$, so that
\[
 \frac{\eta\Lambda}{d}
 =\eta+\frac{\eta\log4}{d}+\frac{\eta\log(1/\eta)}{d}
 \le1+\frac{\log4+e^{-1}}2,\qquad d\ge2.
\]
This completes the proof.
\end{proof}

The weighted function also controls the change caused by projection and
the unfavorable boundary derivative when its first argument is outside
the domain.
\begin{lemma}[Projection and boundary derivatives]\label{dim:lem:Vgeometry}
For all $z\in\R^d$ and $y\in K$, writing $r=\dist(z,K)$,
\begin{align}
 V_d(\mathcal P_Kz,y)-V_d(z,y)&\le C_Jr^2,\label{dim:eq:Vprojection}\\
 |\nabla_zV_d(z,y)|
   &\le C\left(\sqrt d+r+r^2/\sqrt d\right).\label{dim:eq:Vgradient}
\end{align}
For $y\in\partial D$,
\begin{equation}\label{dim:eq:Vboundary}
 (-\partial_{n_y}V_d(z,y))_+
 \le Cr\left(1+r/\sqrt d+r^2/d\right).
\end{equation}
All constants here are independent of $d$ and of the selected projection.
\end{lemma}
\begin{proof}
Let $v=z-y$ and $w=e^{-\kappa_d(q_d(z)+q_d(y))}$. The global bounds on $q_d$
give $e^{-2Q_0/\rho}\le w\le e^{2Q_0/\rho}$, and
\begin{align*}
 \nabla_zV_d&=w\left\{2v-\kappa_d|v|^2\nabla q_d(z)\right\},\\
 D^2_{zz}V_d&=w\Big[2I-2\kappa_d
     \left\{\nabla q_d(z)\otimes v+v\otimes\nabla q_d(z)\right\}\\
 &\hspace{5em}+|v|^2\left\{\kappa_d^2\nabla q_d(z)\otimes\nabla q_d(z)
                         -\kappa_d D^2q_d(z)\right\}\Big].
\end{align*}
Thus,
\begin{equation}\label{dim:eq:Vhessian}
 \left\|D^2_{zz}V_d(z,y)\right\|_{\mathrm{op}}
 \le C\left(1+|v|/\sqrt d+|v|^2/d\right).
\end{equation}
Since $|v|\le2R\sqrt d+r$, \eqref{dim:eq:Vgradient} follows.

For $0<r<\rho\sqrt d/4$, let $p=\mathcal P_Kz$. Then
$z=p+rn(p)$ and $\partial_{n_p}V_d(p,y)\ge0$ by
Lemma~\ref{dim:lem:contraction}. Taylor's formula along this segment and
\eqref{dim:eq:Vhessian} imply
$V_d(p,y)-V_d(z,y)\le Cr^2$. If $r\ge\rho\sqrt d/4$, use
\[
 V_d(p,y)-V_d(z,y)\le V_d(p,y)\le4R^2d
                       \le64R^2\rho^{-2}r^2.
\]
The case $r=0$ is immediate. This proves \eqref{dim:eq:Vprojection} globally.

When $y\in\partial D$, the outward derivative is
\begin{equation}\label{dim:eq:normal-derivative}
 \partial_{n_y}V_d(z,y)
 =e^{-\kappa_dq_d(z)}
       \left\{2\langle y-z,n(y)\rangle+\kappa_d|z-y|^2\right\}.
\end{equation}
Differentiating \eqref{dim:eq:normal-derivative} in $z$ gives
\begin{align*}
 \nabla_z\big(\partial_{n_y}V_d(z,y)\big)
 &=e^{-\kappa_dq_d(z)}\Big[-2n(y)+2\kappa_d(z-y)\\
 &\qquad-\kappa_d\nabla q_d(z)
       \left\{2\langle y-z,n(y)\rangle+\kappa_d|z-y|^2\right\}\Big].
\end{align*}
Since $|n(y)|=1$, \eqref{dim:eq:qnorms} and
$\kappa_d=(\rho\sqrt d)^{-1}$ imply
\begin{align}\label{dim:eq:normal-derivative-gradient}
 \left|\nabla_z\big(\partial_{n_y}V_d(z,y)\big)\right|
 &\le e^{Q_0/\rho}
       \left\{2+4\kappa_d|z-y|+\kappa_d^2|z-y|^2\right\}\nonumber\\
 &\le C\left(1+|z-y|/\sqrt d+|z-y|^2/d\right).
\end{align}
Let $p=\mathcal P_Kz$. By the symmetry of $V_d$ and
Lemma~\ref{dim:lem:contraction}, $\partial_{n_y}V_d(p,y)\ge0$.
For $z_t=p+t(z-p)$, $0\le t\le1$, \eqref{dim:eq:radius} gives
$|z_t-y|\le2R\sqrt d+r$. The mean value formula and
\eqref{dim:eq:normal-derivative-gradient} yield
\begin{align*}
 \left(-\partial_{n_y}V_d(z,y)\right)_+
 &\le\left|\partial_{n_y}V_d(z,y)-\partial_{n_y}V_d(p,y)\right|\\
 &\le r\int_0^1
       \left|\nabla_z\big(\partial_{n_y}V_d(z_t,y)\big)\right|\dd t
       \le Cr\left(1+r/\sqrt d+r^2/d\right),
\end{align*}
which proves \eqref{dim:eq:Vboundary}.
\end{proof}

We can now compare the two processes directly. Only the second derivatives
of the explicit function $V_d$ enter this calculation.
\begin{proposition}[Finite-horizon strong comparison]\label{dim:prop:strong}
For $0<\eta\le1/d$, $T=n\eta\le3$, and every initial law $\nu$,
there is a coupling such that
\begin{equation}\label{dim:eq:strong}
 \E\left[|Z_n-Y_T|^2\right]\le C\sqrt{d\eta\{d+\log(4/\eta)\}}.
\end{equation}
In particular, \eqref{dim:eq:approx-main} holds.
\end{proposition}
\begin{proof}
Start $Z_0=Y_0$ with law $\nu$, use the same Brownian motion, and let
$\bar Z$ be the interpolation in Lemma~\ref{dim:lem:increments}. At each grid
time $\bar Z$ is reset by nearest-point projection. The drift
$a=-\nabla\widetilde U$ in \eqref{dim:eq:extended-drift} satisfies the
global Lipschitz bound in \eqref{dim:eq:driftgrowth}, so $a(\bar Z_t)$ is
defined throughout each interpolation interval. It\^o's formula for
$V_d(\bar Z_t,Y_t)$, including these finitely many jumps, gives
\begin{align}\label{dim:eq:coupling-ito}
 \E\left[V_d(Z_n,Y_T)\right]
 &=\E\left[\int_0^T\mathscr A V_d(\bar Z_s,Y_s)\dd s\right]\nonumber\\
 &\quad+\E\left[\int_0^T\nabla_zV_d(\bar Z_s,Y_s)\cdot
       \left(a(Z_{\lfloor s/\eta\rfloor})-a(\bar Z_s)\right)\dd s\right]\nonumber\\
 &\quad\quad-\E\left[\int_0^T\partial_{n_y}V_d(\bar Z_s,Y_s)\dd\ell_s\right]\nonumber\\
 &\quad\quad\quad+\sum_{k=0}^{n-1}\E\left[
       V_d\left(Z_{k+1},Y_{(k+1)\eta}\right)
       -V_d\left(\bar Z_{(k+1)\eta-},Y_{(k+1)\eta}\right)\right].
\end{align}
Here the initial term is zero. The Brownian stochastic integral has zero
expectation: its integrand is bounded by a constant times a polynomial in
$|\bar Z_s-Y_s|$, and the Gaussian increment bounds give its square
integrability. Localization of $\ell$ and then
\eqref{dim:eq:localtime2} justify the boundary integral.

For the generator integral in \eqref{dim:eq:coupling-ito},
\eqref{dim:eq:generator-V} gives
\[
 \E\left[\int_0^T\mathscr A V_d(\bar Z_s,Y_s)\dd s\right]
 \le-2\int_0^T\E\left[V_d(\bar Z_s,Y_s)\right]\dd s\le0.
\]
For $0\le s<T$, let $k_s=\lfloor s/\eta\rfloor$,
$u_s=s-k_s\eta\in[0,\eta)$, and $h_s=|\bar Z_s-Z_{k_s}|$.
Since $Z_{k_s}\in K$, $\dist(\bar Z_s,K)\le h_s$.
Equations \eqref{dim:eq:driftgrowth} and \eqref{dim:eq:Vgradient} imply
\begin{align}\label{dim:eq:drift-integrand}
 \left|\nabla_zV_d(\bar Z_s,Y_s)\cdot
           \left(a(Z_{k_s})-a(\bar Z_s)\right)\right|
\le Lh_s\left|\nabla_zV_d(\bar Z_s,Y_s)\right|
 \le CL\left\{\sqrt d\,h_s+h_s^2+h_s^3/\sqrt d\right\}.
\end{align}
Let $\mathcal F_t=\sigma(Z_0,W_r:0\le r\le t)$. The independence of
Brownian increments gives
\[
 \Law\left(\bar Z_s-Z_{k_s}\mid\mathcal F_{k_s\eta}\right)
 =\mathcal N\left(u_sa(Z_{k_s}),2u_s\beta^{-1}I_d\right).
\]
Applying
\eqref{dim:eq:delta2}--\eqref{dim:eq:delta4} with step length $u_s$ gives
\begin{align*}
 \E\left[h_s^2\right]
 &=u_s^2\E\left[\left|a(Z_{k_s})\right|^2\right]+2du_s/\beta\le Cdu_s,\\
 \E\left[h_s^4\right]&\le Cd^2u_s^2.
\end{align*}
The Cauchy--Schwarz inequality and H\"older's inequality give, respectively,
\[
 \E[h_s]\le\left(\E\left[h_s^2\right]\right)^{1/2}\le C(d\eta)^{1/2},\qquad
 \E\left[h_s^3\right]\le\left(\E\left[h_s^4\right]\right)^{3/4}\le C(d\eta)^{3/2}.
\]
Integrating \eqref{dim:eq:drift-integrand} and using these moment bounds yields
\begin{align}\label{dim:eq:drift-error}
 &\left|\E\left[\int_0^T\nabla_zV_d(\bar Z_s,Y_s)\cdot
              \left(a(Z_{k_s})-a(\bar Z_s)\right)\dd s\right]\right|\nonumber\\
 &\quad\le\int_0^T\E\left[
       \left|\nabla_zV_d(\bar Z_s,Y_s)\cdot
              \left(a(Z_{k_s})-a(\bar Z_s)\right)\right|\right]\dd s\nonumber\\
 &\quad\le CL\int_0^T\left(\sqrt d\,\E[h_s]
                  +\E\left[h_s^2\right]+\frac{\E\left[h_s^3\right]}{\sqrt d}\right)\dd s\nonumber\\
 &\quad\le CT\left(d\sqrt\eta+d\eta+d\eta^{3/2}\right)
 \le Cd\sqrt\eta,
\end{align}
where $T\le3$ and $\eta\le1$.
The measure $\mathrm d\ell_s$ is supported on $Y_s\in\partial D$ and has
no atoms at grid times. Since $\dist(\bar Z_s,K)\le h_s\le H$ between
grid times, \eqref{dim:eq:Vboundary} gives
\begin{align}\label{dim:eq:boundary-integral-bound}
 -\E\left[\int_0^T\partial_{n_y}V_d(\bar Z_s,Y_s)\dd\ell_s\right]
 &\le\E\left[\int_0^T
       \big(-\partial_{n_y}V_d(\bar Z_s,Y_s)\big)_+\dd\ell_s\right]\nonumber\\
 &\le C\E\left[\left(H+\frac{H^2}{\sqrt d}
                                +\frac{H^3}{d}\right)\ell_T\right].
\end{align}
Applying the Cauchy--Schwarz inequality to the last expectation in
\eqref{dim:eq:boundary-integral-bound}, and using
\eqref{dim:eq:localtime2} and \eqref{dim:eq:Hmoments}, yields
\begin{align}\label{dim:eq:boundary-error}
 -\E\left[\int_0^T\partial_{n_y}V_d(\bar Z_s,Y_s)\dd\ell_s\right]
 &\le C\|\ell_T\|_{L^2}
       \left\{(\E[H^2])^{1/2}
          +\frac{(\E[H^4])^{1/2}}{\sqrt d}
          +\frac{(\E[H^6])^{1/2}}{d}\right\}\nonumber\\
 &\le C\sqrt d\left\{(\eta\Lambda)^{1/2}
          +\frac{\eta\Lambda}{\sqrt d}
          +\frac{(\eta\Lambda)^{3/2}}{d}\right\}\nonumber\\
 &=C\sqrt{d\eta\Lambda}
       \left\{1+\sqrt{\frac{\eta\Lambda}{d}}+\frac{\eta\Lambda}{d}\right\}
 \le C\sqrt{d\eta\Lambda}.
\end{align}
The last inequality uses the uniform bound on $\eta\Lambda/d$ in
Lemma~\ref{dim:lem:increments}.
Finally, \eqref{dim:eq:Vprojection} and \eqref{dim:eq:second-occupation} give
\begin{align}\label{dim:eq:jump-error}
 \sum_{k=0}^{n-1}\E\left[
       V_d\left(Z_{k+1},Y_{(k+1)\eta}\right)
       -V_d\left(\bar Z_{(k+1)\eta-},Y_{(k+1)\eta}\right)\right]
\le C_J\sum_{k=0}^{n-1}\E[r_k^2]\le C\sqrt{d\eta},
\end{align}
where $r_k=\dist(\bar Z_{(k+1)\eta-},K)$ and $T\le3$.
Since $\Lambda\ge d$, substituting
\eqref{dim:eq:drift-error}--\eqref{dim:eq:jump-error} into
\eqref{dim:eq:coupling-ito} gives
$\E\left[V_d(Z_n,Y_T)\right]\le C\sqrt{d\eta\Lambda}$. Both endpoints belong to
$K$, so $|Z_n-Y_T|^2\le e^{2Q_0/\rho}V_d(Z_n,Y_T)$.
This proves \eqref{dim:eq:strong}.
\end{proof}

\subsubsection{Oracle error and block iteration}

Apply Proposition~\ref{proposition:oracle} with the second-moment bound
$v_b=\sigma^2/b$ in \eqref{dim:eq:oracle}. Squaring
\eqref{eq:oraclecomparison} gives, for $T=n\eta$ and every initial law $\nu$,
\begin{equation}\label{dim:eq:oracle-cost}
 \mathcal W_2^2\left(\nu Q_{\eta,b}^n,\nu Q_\eta^n\right)
 \le\frac{L_D^2\beta v_b}4\sqrt{T\eta}
                       e^{\beta\eta B^2/4}.
\end{equation}

The strict contraction time is the fixed number $2$, independent of $d$.
This makes the finite-horizon estimate sufficient for arbitrary iteration
counts.

\begin{proof}[Proof of the last-iterate bound in Theorem~\ref{theorem:dimension}]
Let $k_\eta=\lceil2/\eta\rceil$ and
$t_\eta=k_\eta\eta\in[2,2+\eta]\subset[2,3]$. By
\eqref{dim:eq:stepsize-cap}, $e^{\beta\eta B^2/4}\le e$. Applying
\eqref{dim:eq:oracle-cost} with $T=t_\eta$ and $L_D^2\le4R^2d$ gives
\begin{equation}\label{dim:eq:oracle-block}
 \mathcal W_2^2\left(\mu Q_{\eta,b}^{k_\eta},\mu Q_\eta^{k_\eta}\right)
 \le eR^2\beta\sqrt3\,d v_b\sqrt\eta.
\end{equation}
Combining \eqref{dim:eq:oracle-block} and \eqref{dim:eq:approx-main}
by the squared triangle inequality yields
\begin{align*}
 \mathcal W_2^2\left(\mu Q_{\eta,b}^{k_\eta},\mu P_{t_\eta}\right)
 &\le2\mathcal W_2^2\left(\mu Q_{\eta,b}^{k_\eta},\mu Q_\eta^{k_\eta}\right)
       +2\mathcal W_2^2\left(\mu Q_\eta^{k_\eta},\mu P_{t_\eta}\right)\\
 &\le C\sqrt\eta\left[\sqrt{d\{d+\log(4/\eta)\}}+d v_b\right]
 \le D_{\eta,d,b}^2,
\end{align*}
after choosing $C_A$ in \eqref{dim:eq:error-def} large enough.
Invariance of $\pi$ and Lemma~\ref{dim:lem:contraction} imply
\begin{equation}\label{dim:eq:block}
 \mathcal W_2\left(\mu Q_{\eta,b}^{k_\eta},\pi\right)
 \le\frac12\mathcal W_2(\mu,\pi)+D_{\eta,d,b}.
\end{equation}
Write $N=jk_\eta+r$, $0\le r<k_\eta$, and start the recursion from
$\nu Q_{\eta,b}^r$. Since every pair of laws on $K$ is within $L_D$,
\[
 \mathcal W_2\left(\nu Q_{\eta,b}^N,\pi\right)
 \le2^{-j}L_D+2D_{\eta,d,b}.
\]
Because $k_\eta\eta\le3$ and $j\ge N\eta/3-1$, this proves
\eqref{dim:eq:lastiterate-main} with $c=\log(2)/3$.
\end{proof}

\subsubsection{Step size and complexity}

The following step size makes each of the two terms in
\eqref{dim:eq:lastiterate-main} at most $\epsilon/2$.
\begin{proof}[Proof of \eqref{dim:eq:general-complexity}]
Let $A_*\ge\max\{1,1024C_A^2,\beta B^2/4\}$. With
$v_b=\sigma^2/b$ from \eqref{dim:eq:oracle}, let
\begin{equation}\label{dim:eq:tuning}
 \begin{aligned}
 H_{d,b}&=d^2(1+v_b^2),\qquad
 L_\epsilon=1+\log\frac{A_*H_{d,b}}{\epsilon^4},\\
 \eta&=\frac{\epsilon^4}{A_*H_{d,b}L_\epsilon}.
 \end{aligned}
\end{equation}
Since $H_{d,b}\ge d^2$, $L_\epsilon\ge1$, and $\epsilon\in(0,1)$,
\[
 \eta\le\frac1{A_*d^2}\le\frac1d,\qquad
 \frac{\beta B^2\eta}{4}
 \le\frac{\beta B^2}{4A_*d^2}\le\frac1{d^2}\le1.
\]
Thus \eqref{dim:eq:stepsize-cap} holds. Moreover, \eqref{dim:eq:tuning}
and $\log L_\epsilon\le L_\epsilon-1$ give
\[
 \log(4/\eta)
 =\log4+L_\epsilon-1+\log L_\epsilon\le2L_\epsilon.
\]
Since $d\ge2$ and $L_\epsilon\ge1$,
\begin{align*}
 \left[\sqrt{d\{d+\log(4/\eta)\}}+dv_b\right]^2
 \le2\left[d\{d+\log(4/\eta)\}+d^2v_b^2\right]
 \le4H_{d,b}L_\epsilon.
\end{align*}
Using \eqref{dim:eq:error-def} and \eqref{dim:eq:tuning}, we obtain
\[
 D_{\eta,d,b}^4
 \le4C_A^2\eta H_{d,b}L_\epsilon
 =\frac{4C_A^2}{A_*}\epsilon^4\le(\epsilon/4)^4.
\]
Hence $2D_{\eta,d,b}\le\epsilon/2$. Choose
\begin{equation}\label{dim:eq:explicit-N}
 N=\left\lceil\frac3{\eta\log2}
         \max\left\{1,\log\left(8R\sqrt d/\epsilon\right)\right\}\right\rceil.
\end{equation}
Since $L_D\le2R\sqrt d$, \eqref{dim:eq:explicit-N} gives
\[
 2L_De^{-cN\eta}
 \le4R\sqrt d\,\exp\left(-\max\left\{1,\log\left(8R\sqrt d/\epsilon\right)\right\}\right)
 \le\epsilon/2.
\]
Thus \eqref{dim:eq:lastiterate-main} gives
$\mathcal W_2(\nu Q_{\eta,b}^N,\pi)\le\epsilon$. Substituting
\eqref{dim:eq:tuning} into \eqref{dim:eq:explicit-N} yields
\begin{align}\label{dim:eq:expanded-N}
 N\le1+\frac{3A_*H_{d,b}L_\epsilon}{\epsilon^4\log2}
       \max\left\{1,\log\left(8R\sqrt d/\epsilon\right)\right\}.
\end{align}
Because $A_*$ is independent of $d,b,\epsilon$ and
$H_{d,b}=d^2(1+\sigma^4/b^2)$, \eqref{dim:eq:expanded-N} proves
\eqref{dim:eq:general-complexity}.
\end{proof}


\begin{proof}[Proof of Corollary~\ref{corollary:dimension}]
For $b\ge1$, the fixed variance bound in \eqref{dim:eq:oracle} gives
\[
 1+\frac{\sigma^4}{b^2}\le1+\sigma^4.
\]
Thus \eqref{dim:eq:general-complexity} gives the iteration count in
\eqref{dim:eq:natural-complexity}, with a constant independent of $d,b$.
Multiplication by $b$ gives the gradient count. Exact gradients correspond
to $B=\sigma=0$.
\end{proof}

\end{document}